\documentclass[lettersize,journal]{IEEEtran}

\usepackage[T1]{fontenc}
\usepackage{amsmath,amssymb,mathtools,amsthm,bm}
\usepackage{graphicx}
\usepackage{booktabs,multirow,array}
\usepackage[table]{xcolor}
\usepackage{enumitem}
\usepackage{float}
\usepackage{placeins}
\usepackage{needspace}
\usepackage{cite}
\usepackage[hidelinks]{hyperref}
\usepackage[capitalize,noabbrev]{cleveref}
\definecolor{oursblue}{RGB}{225,235,245}
\definecolor{rowgray}{gray}{0.95}
\definecolor{morandiL}{RGB}{235,240,245}
\definecolor{morandiM}{RGB}{205,218,228}
\definecolor{morandiD}{RGB}{175,195,210}

\definecolor{radtablegray}{gray}{0.94}
\newcommand{\RADtablefont}{\footnotesize}
\newcommand{\RADtablestyle}{%
  \RADtablefont
  \renewcommand{\arraystretch}{1.08}%
  \setlength{\tabcolsep}{4pt}%
  \setlength{\extrarowheight}{0pt}%
  \setlength{\heavyrulewidth}{0.8pt}%
  \setlength{\lightrulewidth}{0.4pt}%
  \setlength{\cmidrulewidth}{0.3pt}%
}

\newcommand{\RADcompacttablestyle}{%
  \RADtablestyle
  \renewcommand{\arraystretch}{0.94}%
  \setlength{\aboverulesep}{1.2pt}%
  \setlength{\belowrulesep}{1.4pt}%
  \setlength{\cmidrulesep}{1pt}%
}

\newcommand{\RADtablenotes}[1]{\par\smallskip\noindent\parbox{\linewidth}{\footnotesize #1}}
\newcommand{\RADvenue}[1]{{\scriptsize\itshape #1}}

\theoremstyle{plain}
\newtheorem{theorem}{Theorem}[section]

\newtheorem{lemma}[theorem]{Lemma}

\theoremstyle{definition}

\theoremstyle{remark}

\usepackage{pgfplots}
\usepgfplotslibrary{groupplots}
\usetikzlibrary{calc}
\pgfplotsset{compat=1.18}

\usepackage{flushend}
\newcommand{\papertitle}{RAD-V2: Is Task-Specific Training Necessary for Any-Shot Multimodal 2D/3D Anomaly Detection?}
\newcommand{\paperauthors}[1]{%
Zijun~Long,~#1{Member,~IEEE,} Yixiao~Liu, Xingwu~Zhang, Guanxuan~Li,\\
Paul~Henderson, Gerardo~Aragon-Camarasa,~#1{Member,~IEEE,} and Leyuan~Fang,~#1{Senior~Member,~IEEE}}
\title{\papertitle}
\author{\paperauthors{\IEEEmembership}%
\thanks{Z. Long, Y. Liu, X. Zhang, and G. Li are with the College of Electrical and Information Engineering, Hunan University, Changsha, China.}%
\thanks{P. Henderson and G. Aragon-Camarasa are with the School of Computing Science, University of Glasgow, Glasgow, United Kingdom.}%
\thanks{L. Fang is with the School of Artificial Intelligence and Robotics, \mbox{Hunan} University, Changsha, China. Correspondence should be addressed to \mbox{L.~Fang (e-mail: fangleyuan@gmail.com).}}%
\thanks{A preliminary version of this work appeared in ICML~2026~\cite{zhang2026task}. Code will be available at \url{https://github.com/longkukuhi/RAD}.}}

\begin{document}
\bstctlcite{RAD:BSTcontrol}
\flushbottom
\widowpenalty=10000
\clubpenalty=10000
\setlength{\textfloatsep}{6pt plus 2pt minus 2pt}
\setlength{\dbltextfloatsep}{6pt plus 2pt minus 2pt}
\setlength{\floatsep}{5pt plus 1.5pt minus 1pt}
\setlength{\dblfloatsep}{5pt plus 1.5pt minus 1pt}
\setlength{\intextsep}{6pt plus 2pt minus 2pt}
\setlength{\abovecaptionskip}{3.5pt}
\setlength{\belowcaptionskip}{0pt}
\makeatletter
\g@addto@macro\normalsize{%
  \setlength{\abovedisplayskip}{4.5pt plus 1.5pt minus 1.5pt}%
  \setlength{\belowdisplayskip}{4.5pt plus 1.5pt minus 1.5pt}%
  \setlength{\abovedisplayshortskip}{2pt plus 1pt minus 1pt}%
  \setlength{\belowdisplayshortskip}{3pt plus 1pt minus 1pt}%
}
\def\section{\needspace{5\baselineskip}\@startsection{section}{1}{\z@}{1.15ex plus 0.4ex minus 0.2ex}{0.55ex plus 0.2ex}{\normalfont\normalsize\centering\scshape}}%
\def\subsection{\@startsection{subsection}{2}{\z@}{0.95ex plus 0.3ex minus 0.15ex}{0.4ex plus 0.15ex}{\normalfont\normalsize\itshape}}%
\def\subsubsection{\@startsection{subsubsection}{3}{\parindent}{0.35ex plus 0.2ex minus 0.1ex}{-0.5em}{\normalfont\normalsize\itshape}}%
\makeatother
\renewcommand{\RADcompacttablestyle}{%
  \RADtablestyle
  \renewcommand{\arraystretch}{0.90}%
  \setlength{\aboverulesep}{0.9pt}%
  \setlength{\belowrulesep}{1.1pt}%
  \setlength{\cmidrulesep}{0.8pt}%
}
\renewcommand{\RADtablenotes}[1]{\par\vspace{2pt}\noindent\parbox{\linewidth}{\footnotesize #1}}
\IEEEaftertitletext{\vspace{-1.1\baselineskip}}

\maketitle
\normalsize

\begin{abstract}
Can unsupervised anomaly detection and localization span 2D/3D inputs, products, and zero to many normal references without task-specific training? Mainstream detectors encode normality in trained weights, so new products or references require costly retraining that can degrade earlier products. We show that reconstruction-based training also faces an intrinsic fidelity--stability tension, which direct comparison with stored normal features avoids. Yet this training-free route has been limited by two factors, normal coverage and local correspondence. Extending Retrieval-based Anomaly Detection (RAD), RAD-V2 targets both and is, to our knowledge, the first training-free framework unifying multimodal 2D/3D inspection with cross-category any-shot adaptation. It pools cross-category references in a structured memory, selects compatible objects by context-guided retrieval, localizes defects via multi-layer nearest-patch scoring, and adds target references without weight updates. Surface-normal maps, derived from \mbox{RGB-D} or rendered from registered point clouds, naturally extend this frozen 2D core without 3D-specific backbones. RAD-V2 gains up to 10.9\% absolute pixel average precision over Dinomaly in multi-class 2D inspection and 14.9\% with one target reference, and exceeds CFM by 10.9\% image AUROC on Eyecandies and \mbox{MC3D-AD} by 10.2\% object AUROC on Anomaly-ShapeNet under unified evaluation. It thus replaces task-specific retraining with fast, forgetting-free memory updates across products and modalities.
\end{abstract}

\section{Introduction}\label{sec:introduction}
\begin{figure}[t]
  \centering
  \includegraphics[width=0.95\columnwidth]{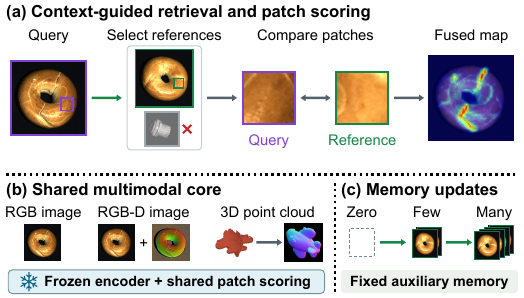}
  \caption{Key ideas of RAD-V2. (a) Top-$K$ references (green; gray excluded) guide patch scoring. (b) RGB, \mbox{RGB-D}, and aligned 3D views share one frozen core. (c) Target references grow from zero to many with fixed weights.}
  \label{fig:rad-highlights}
\end{figure}

\IEEEPARstart{U}{nsupervised} visual anomaly detection aims to identify anomalous objects and localize anomalous regions using only defect-free examples. This paper asks whether task-specific training is necessary for detection and localization across diverse product categories, 2D and 3D inputs, and zero-to-many normal references, as most of the field assumes (Fig.~\ref{fig:rad-highlights}). In industrial inspection, established products may have thousands of normal images while a new one starts with one or none; meanwhile, appearance and geometry expose complementary defects, from surface scratches in 2D images to same-color shallow dents in 3D scans. Mainstream detectors address these regimes with separately trained models, such as reconstruction decoders, 3D backbones, fusion networks, and continual learners, each encoding normality in weights fitted to fixed categories and modalities. Updating a trained detector as new categories and references arrive therefore requires costly retraining or fine-tuning, which can degrade performance on earlier products~\cite{liu2024ucad}. In our onboarding experiment, fine-tuning Dinomaly~\cite{guo2025dinomaly} on a new product alone lowers the mean pixel average precision (P-AP) on the nine existing products from 54.77\% down to 33.65\% (Table~\ref{tab:onboard}).

Feature reconstruction, a widely used training route for multi-class anomaly detection, trains a decoder to reconstruct normal features and scores each test region by its reconstruction error~\cite{you2022unified,guo2025dinomaly}, so any error in recovering normal features inflates the anomaly score. Our analysis reveals an intrinsic tension between fidelity and stability, since recovering normal variation that a bottleneck strongly compresses requires a decoder that amplifies latent perturbations (Sec.~\ref{sec:theory}). We therefore take a different route and compare each query directly with stored normal features, which decouples normality from weights and avoids this tension. Yet this training-free route remains a minority choice for unified inspection, because its accuracy is limited by two factors that are hard to secure across pooled categories, scarce references, and 3D inputs (Sec.~\ref{sec:why-retrieval}). \emph{Normal coverage} is whether the stored references provide close defect-free counterparts for the appearances, poses, and surface geometries of incoming queries, and \emph{local correspondence} is whether candidate restriction compares each query patch with compatible objects and corresponding regions without discarding valid normal matches.

\begin{figure*}[!t]
  \setlength{\abovecaptionskip}{5pt}
  \noindent\makebox[\columnwidth]{%
    \includegraphics[trim=6bp 0 6bp 0,clip,width=\columnwidth]{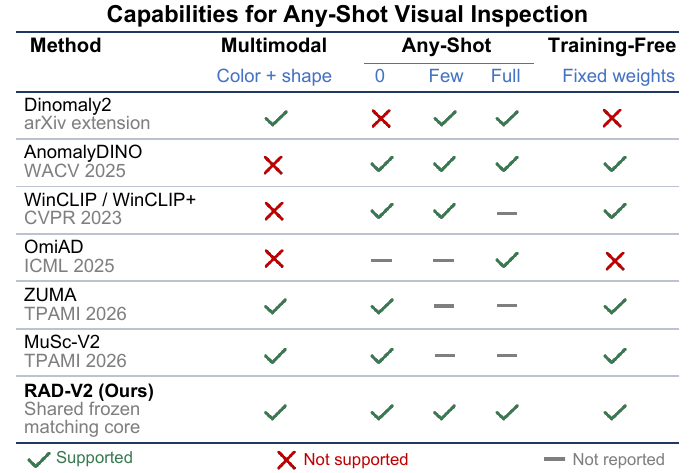}}\hfill
  \makebox[\columnwidth]{%
    \includegraphics[width=0.95\columnwidth]{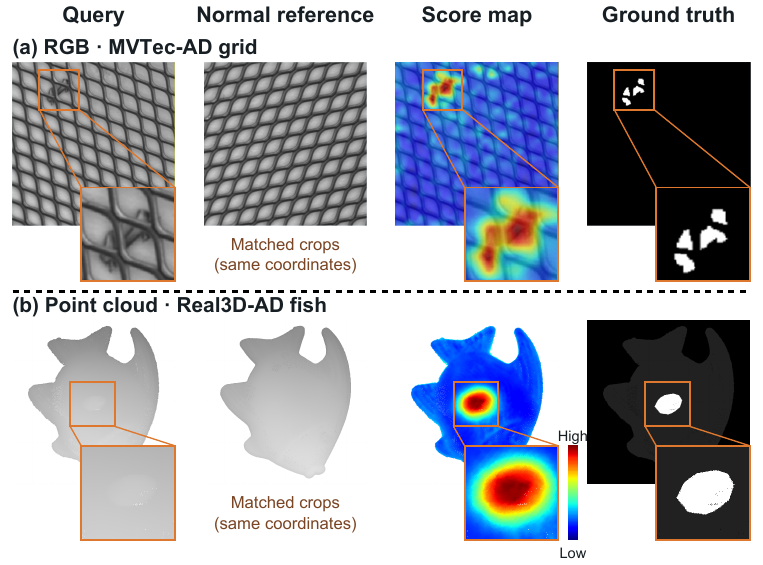}}\par\nointerlineskip
  \begin{minipage}[b]{\columnwidth}
    \input{sections/positioning_figure}\par\vspace{0pt}
  \end{minipage}\hfill
  \begin{minipage}[b]{\columnwidth}
    \input{sections/qualitative_teaser}\par\vspace{0pt}
  \end{minipage}
\end{figure*}

Existing training-free methods secure these two factors only in isolated settings. Few-shot methods such as AnomalyDINO and UniVAD match patches against a few RGB references of the target category~\cite{damm2025anomalydino,gu2025univad}, and CIF indexes its few-shot RGB-D memory by color cues that uncolored point clouds lack~\cite{lin2025cif}. Multimodal zero-shot methods replace target normals with other evidence, with MuSc-V2 jointly scoring unlabeled test samples~\cite{li2025muscv2} and ZUMA using language-guided calibration~\cite{ma2026zuma}. As a result, to our knowledge, no prior framework combines training-free operation, multimodal 2D/3D inspection, and cross-category any-shot adaptation (Fig.~\ref{fig:positioning}; Sec.~\ref{sec:related}), leaving open how to score each incoming 2D or 3D observation independently, starting from normal references of other categories and improving seamlessly as target references accumulate.

Extending Retrieval-based Anomaly Detection (RAD)~\cite{zhang2026task}, we propose \emph{RAD-V2} to target both factors in one training-free framework. RAD-V2 supports 2D and 3D inspection, generalizes across categories, and adapts as target references grow from zero to many while scoring each query independently with a frozen encoder (Fig.~\ref{fig:rad-highlights}). It builds on three components (Sec.~\ref{sec:evoad}), namely a \emph{structured multi-layer feature memory} that pools cross-category normal references, \emph{context-guided reference retrieval} that selects compatible reference objects, and \emph{multi-layer nearest-patch scoring} that compares query patches against those references to localize defects.

Normal coverage must be maintained across changing reference budgets without weight updates, so that defect-free query regions still find close normal counterparts even when references for a new category are scarce. RAD-V2 therefore draws on a fixed memory of normal examples from other categories when a target category has no references, and appends target normals to the same memory as they arrive. For RGB and RGB-D inputs, the memory organizes precomputed patch features by source object, encoder layer, and grid position, preserving both object context and spatial detail. The point-cloud memory instead retains reference geometry, so that each query can be registered to candidate references and rendered together with them from shared viewpoints at query time.

Pooling references across categories expands normal coverage but introduces cross-category mismatches, where a defective query patch resembles a normal patch from an unrelated category. RAD-V2 mitigates this through context-guided retrieval, which selects whole compatible reference objects before local patch comparison, ranking individual references by global image similarity for RGB and RGB-D inputs or by 3D registration fitness for point clouds~\cite{besl1992method}. The query thus determines which references supply local evidence, without requiring a test-time category label.

Even within compatible objects, defects span fine surface details and broader structural context, and an anomalous patch may still resemble a normal patch elsewhere on the object. To capture multi-scale deviations without losing local correspondence, RAD-V2 matches each query patch to its closest eligible normal counterpart in the selected references at multiple encoder layers and aggregates the discrepancies into a defect map. Restricting candidates to a local spatial window suppresses cross-region mismatches on roughly aligned objects while tolerating small shifts, whereas all-position matching accommodates unaligned objects and scarce-reference regimes.

To unify appearance and geometry without learned cross-modal fusion, surface-normal maps preserve the pixel grid of \mbox{RGB-D} observations~\cite{bergmann2022mvtec3d,bonfiglioli2022eyecandies} while encoding local orientation, whereas 3D registration, query-conditioned cropping, and shared-view normal rendering establish corresponding 2D grids for unordered point clouds~\cite{liu2023real3d,li2024scalable}. On these surface-normal grids, the frozen 2D encoder~\cite{simeoni2025dinov3} and scorer apply unchanged, without 3D backbones. Together, these designs let one training-free detector inspect RGB images, \mbox{RGB-D} scans, and uncolored point clouds independently, without category labels or learned fusion. From cross-category memory at zero target references, it scales to full coverage by appending target normals without retraining or forgetting (Fig.~\ref{fig:single-reference-example}).

Experiments on 2D, \mbox{RGB-D}, and 3D point-cloud benchmarks test these principles. In full-reference unified (multi-class) 2D inspection, RAD-V2 improves \mbox{P-AP} over Dinomaly on all three benchmarks, by up to 10.9\% on Real-IAD (Table~\ref{tab:muad_results}). With a fixed auxiliary memory and a single target reference, it exceeds Dinomaly in P-AP by 14.93\% on MVTec-AD and 7.92\% on VisA (Fig.~\ref{fig:anyshot-performance}(b)). For 3D inspection, settings selected on separate development datasets transfer unchanged to Eyecandies and Anomaly-ShapeNet, where RAD-V2 exceeds our unified reproduction of CFM~\cite{costanzino2024multimodal} by 10.92\% in image AUROC (\mbox{I-AUROC}) and our reproduction of MC3D-AD~\cite{cheng2025mc3d} by 10.19\% in object AUROC (\mbox{O-AUROC}), respectively (Tables~\ref{tab:rgbd} and~\ref{tab:pc-transfer-main}). When a new product is onboarded by appending references, all seven metrics on the nine existing products stay unchanged, and target P-AP exceeds the best retrained or fine-tuned Dinomaly by 3.27\% (Table~\ref{tab:onboard}). Given the same references, RAD-V2 matches or exceeds the localization accuracy of the trained unified detectors compared, from a single target reference to the full set. On these benchmarks, the answer to the opening question is no, whereas with no target reference accuracy remains bounded by the normal coverage of the auxiliary memory.

\paragraph{Contributions beyond the conference version}
Our ICML paper~\cite{zhang2026task} introduced RAD for multi-class RGB anomaly detection via context-guided retrieval and multi-layer patch matching, and analyzed reconstruction versus fixed-memory retrieval. RAD-V2 extends RAD in four respects.
\begin{itemize}[leftmargin=*,nosep]
\item We introduce, to our knowledge, the first training-free framework unifying multimodal 2D/3D inspection with cross-category any-shot adaptation, where one frozen encoder and an updatable memory replace the separately trained models of each setting.
\item We extend this frozen 2D core to \mbox{RGB-D} and uncolored point clouds without 3D backbones or learned fusion, using surface-normal maps on the \mbox{RGB-D} pixel grid and registered, cropped, shared-view normal renderings of point clouds, so that one frozen configuration per 3D modality surpasses trained unified detectors on all five 3D benchmarks.
\item We extend the retrieval analysis to RAD-V2's multi-layer cosine score, bounding its change under feature perturbations and changes of the retrieved candidates, showing that enlarging the candidate set never raises an anomaly score, and characterizing when restricting candidates improves anomalous--normal separation and how much it can cost.
\item On RGB, \mbox{RGB-D}, and point-cloud benchmarks, \mbox{RAD-V2} matches or exceeds trained unified detectors in localization from a single target reference to the full set, attains the lowest image and pixel false-positive rates at 95\% recall (Table~\ref{tab:fpr-full}), and onboards a new product nearly $700\times$ faster than full retraining with zero forgetting on existing products.
\end{itemize}

\section{Related Work}\label{sec:related}

\subsection{Multi-Class Unsupervised Anomaly Detection}
Multi-class unsupervised anomaly detection seeks one detector across object categories without test-time category labels. Parametric detectors, including diffusion (DiffusionAD, OmiAD) and reconstruction (UniAD, Dinomaly)~\cite{zhang2025diffusionad,fengomiad,you2022unified,guo2025dinomaly}, couple normality in learned weights; even continual extensions require parameter or prompt optimization as new categories arrive~\cite{liu2024ucad}. Non-parametric memory approaches avoid decoder training; PatchCore stores frozen patch features in a separate memory bank per category and searches the known category's bank at test time~\cite{roth2022towards}.

When normal references from multiple categories share one memory, an anomalous patch on one object may match a normal patch from an unrelated category. VisionAD limits such cross-category mismatches through hard category routing---predicting the query category and searching only its bank~\cite{wang2025search}---which excludes useful cross-category references when target samples are scarce or absent. RAD-V2 instead uses context-guided retrieval, which ranks references by global similarity without a category decision and thus selects compatible references across categories before patch matching.

\subsection{Few-Shot, Zero-Shot, and Any-Shot Anomaly Detection}
Few-shot methods adapt to an unseen category from a few normal references. Training-free approaches such as AnomalyDINO and SubspaceAD match query patches or subspaces against target normals, while UniVAD adds component and image--text cues~\cite{damm2025anomalydino,lendering2026subspacead,gu2025univad}. Learning-based cross-category methods, including ResAD, train residual models on source categories and use a few normal references at test time to detect anomalies in unseen categories~\cite{yao2024resad}.

At zero target references, WinCLIP relies on text prompts describing normal and anomalous states, with WinCLIP+ adding visual references~\cite{jeong2023winclip}, whereas MuSc and batched AnomalyDINO perform transductive mutual scoring across an unlabeled test pool~\cite{li2024musc,damm2025anomalydino}. These paradigms leave open inductive cross-category any-shot detection, in which each incoming query is scored independently from normal references of existing categories at zero target references and target normals are added as they arrive without weight updates.

\subsection{RGB-D and Point-Cloud Anomaly Detection}
Aligned RGB-D observations pair appearance and geometry on one pixel grid. BTF and Shape-Guided pair visual and geometric memories~\cite{horwitz2023back,chu2023shape}, M3DM, M3DM-NR, CFM, and CPMAD learn multimodal fusion, denoising, or prototype mappings~\cite{wang2023multimodal,wang2025m3dmnr,costanzino2024multimodal,zhao2026cpmad}, and CIF indexes its few-shot memory by color~\cite{lin2025cif}. Uncolored point clouds lack RGB cues and image grids, and scans of comparable objects vary in pose and visible extent; Reg3D-AD registers each query to a class-specific prototype~\cite{liu2023real3d}, CPMF pairs rendered-view and geometric descriptors~\cite{cao2024complementary}, and \mbox{MC3D-AD} trains a unified multi-class point-cloud reconstruction model~\cite{cheng2025mc3d}.

Recent unified multimodal methods train shared models across categories, including UniMMAD~\cite{zhao2026unimmad}, CFM+UCFB~\cite{long2026ucfb}, and Dinomaly2~\cite{guo2025dinomaly2}; \mbox{MuSc-V2} scores test pools transductively~\cite{li2025muscv2}, ZUMA applies language-guided zero-shot calibration~\cite{ma2026zuma}, and TopoTTA adapts a test-time classifier across 2D and 3D maps~\cite{zia2026learning}. For reference-based detection, the open question is how one frozen patch scorer can compare local surfaces across aligned RGB-D grids and uncolored point clouds under arbitrary poses without learned fusion, which RAD-V2 addresses with surface-normal maps and registered shared-view normal renderings (Sec.~\ref{sec:rad3d}). Fig.~\ref{fig:positioning} summarizes modality and reference coverage; Appendix~\ref*{sec:rw} covers storage efficiency and calibration.

\section{Problem Formulation and Analysis}
\label{sec:foundations}
We formalize the any-shot reference-budget setting and analyze the two principles behind RAD-V2. Faithfully recovering strongly compressed normal variation requires a decoder that amplifies latent perturbations, whereas direct comparison hinges on normal coverage and local correspondence.

\subsection{Problem Formulation and Reference Budgets}
\label{sec:problem}
We consider cross-category any-shot anomaly detection in the normal-only unsupervised setting, where memory construction and target adaptation use only normal observations, with no anomalous examples or anomaly annotations. Given an RGB image, RGB-D observation, or 3D point cloud, we seek a sample-level anomaly score and a pixel- or point-level anomaly map without test-time category labels. \emph{Training-free} excludes task-specific weight optimization; the pre-trained encoder stays frozen, while reference construction and normal-score calibration are permitted. Each input setting has its own pooled normal memory. Unlike the usual few-shot protocol, which supplies at most $b$ normal samples per category, the any-shot protocol varies the budget $b$ of a target category $c$ against fixed references from the other categories:
\begin{equation}
\mathcal{R}^{(c,b)}=\mathcal{R}_{\mathrm{aux}}^{(-c)}\cup\mathcal{R}_{\mathrm{target}}^{(c,b)}.
\label{eq:anyshot-memory}
\end{equation}
Here $b$ counts the target normal references, from zero to the full set. At $b=0$, neither target references nor target calibration normals are available; only the auxiliary references remain. Queries are scored independently.

\subsection{Reconstruction Fidelity and Decoder Sensitivity}
\label{sec:theory}
Reconstruction-based detectors~\cite{you2022unified,guo2025dinomaly,zhang2023exploring} learn a decoder $\Psi$ that inverts a bottleneck $B$ applied to frozen features $\Phi$. Writing $R=\Psi\circ B$, their score is $S_{\mathrm{rec}}(t)=\|\Phi(t)-R(\Phi(t))\|$. On a normal patch, this residual is the reconstruction error itself, so imperfect recovery raises the anomaly score even when the input is normal. Preserving benign feature variations through a locally compressive bottleneck also constrains the decoder. Let $\mathcal{V}_n$ denote the nonzero subspace of such variations around a normal feature $\Phi(n)$.

\begin{lemma}[Decoder amplification]
\label{lem:amplification}
Suppose $B$ and $\Psi$ are differentiable and $R$ preserves local variations in $\mathcal{V}_n$ around a normal feature $\Phi(n)$ to relative error $\eta\in(0,1)$ (Assumption~\ref*{ass:fidelity}). For $\sigma_{\min}(J_B(\Phi(n))|_{\mathcal{V}_n})>0$,
\begin{equation}
    \sigma_{\max}\big(J_\Psi(B(\Phi(n)))\big)
    \;\ge\;
    \frac{1-\eta}{
    \sigma_{\min}\big(J_B(\Phi(n))\big|_{\mathcal{V}_n}\big)},
\end{equation}
where $J$ is a Jacobian, $\sigma_{\max}$ is its Euclidean spectral norm, and $\sigma_{\min}(L):=\min_{\|v\|=1}\|Lv\|$.
\end{lemma}
To see why, note that local fidelity requires $\|J_Rv\|\ge(1-\eta)\|v\|$ for every $v\in\mathcal{V}_n$. The chain rule gives $J_R=J_\Psi J_B$, so the decoder must recover variations attenuated by the bottleneck. Applying this relation to the least-preserved unit direction of $J_B|_{\mathcal{V}_n}$ yields the bound. Thus, under the stated fidelity assumption, strong local compression requires a decoder that amplifies latent perturbations along at least one direction. Retaining normal features for direct comparison removes the learned inverse map altogether, and new normal evidence can then be incorporated through reference updates. Appendix~\ref*{sec:proof} gives the full setup, assumptions, and proof.

\subsection{Retrieval Guarantees and Conditional Search}
\label{sec:why-retrieval}
Direct comparison with stored normal features hinges on two factors. \emph{Normal coverage} is how closely the memory spans unseen normal variation, and \emph{local correspondence} is whether the candidates searched for a query patch contain its valid normal counterparts. The analysis fixes features and alignment across both memory enlargement and candidate restriction.

\subsubsection{Normal Coverage with a Fixed Memory}
\label{sec:fixed-set}
For a fixed, finite non-empty normal-feature memory $\gamma$, let $d_\gamma(z)=\min_{m\in\gamma}\|z-m\|$. This score is zero on the memory and \mbox{$1$-Lipschitz} by the triangle inequality. It therefore changes by at most the size of a feature perturbation and involves no learned inverse map, in contrast to the decoder in Lemma~\ref{lem:amplification}. Consider the class $\mathcal{F}_\gamma$ of non-negative, $1$-Lipschitz scores vanishing on $\gamma$. For any $S\in\mathcal{F}_\gamma$, comparison with a nearest stored feature gives $S(z)\le d_\gamma(z)$, making distance scoring pointwise maximal within this class.

For anomalous--normal pairs $(A,N)\sim\pi$, define mean separation as $J(S)=\mathbb{E}_\pi[S(A)-S(N)]$ and assume finite expectations. Since $S(A)\le d_\gamma(A)$ and $S(N)\ge0$, subtracting retrieval's mean separation gives
\begin{equation}
\label{eq:coverage-slack}
\sup_{S\in\mathcal{F}_\gamma}J(S)-J(d_\gamma)\le\mathbb{E}_\pi[d_\gamma(N)].
\end{equation}
The right-hand side is the \emph{coverage gap}, the expected distance from an unseen normal feature to the memory. Distance scoring is therefore within the coverage gap of the best mean separation in this class, a gap that reflects normal variation the memory does not represent. With features held fixed, adding target references to the fixed auxiliary memory cannot increase the gap, so the bound can only tighten; Sec.~\ref{sec:anyshot} measures the resulting accuracy gains, and Appendix~\ref*{sec:proof-retrieval} gives the derivation.

\begin{figure*}[t]
    \centering
    \includegraphics[width=0.93\textwidth]{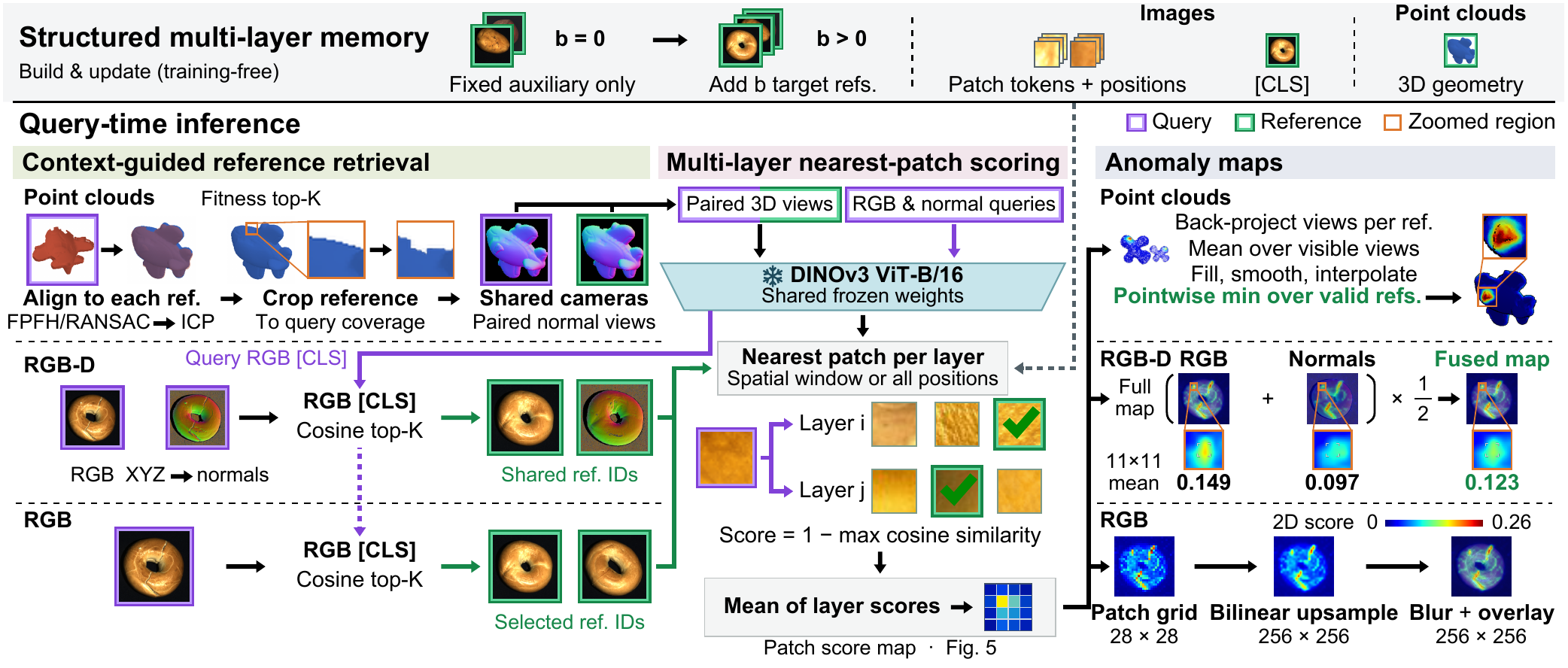}
    \caption{RAD-V2 overview. \emph{Structured multi-layer memory} (top; Secs.~\ref{sec:memory} and~\ref{sec:memory-ops}) pools frozen image features or 3D geometry across categories and appends target normals without retraining. \emph{Query-time inference} (bottom) retrieves compatible references (Sec.~\ref{sec:cls-retrieval-subsec}), scores multi-layer patch discrepancies with a shared frozen encoder (Sec.~\ref{sec:retrieval}), and forms RGB, \mbox{RGB-D}, and point-cloud maps via surface-normal maps and shared-view renderings (Sec.~\ref{sec:rad3d}).}
    \label{fig:Figure_fw}
\end{figure*}

\subsubsection{Local Correspondence under Candidate Restriction}
\label{sec:conditioning}
For finite non-empty candidate sets, RAD-V2 uses a cosine score with unit $\ell_2$-normalized query and memory features:
\begin{equation}
\begin{aligned}
s_C(z)&=1-\max_{m\in C}\langle z,m\rangle=\tfrac12d_C(z)^2,\\
S_C(z)&=\sum_\ell w_\ell s_{C_\ell}(z_\ell),\qquad w_\ell\ge0,\quad\sum_\ell w_\ell=1.
\end{aligned}
\end{equation}
For fixed candidates, each inner product changes by at most the feature displacement; taking a maximum and a convex layer average preserves this bound. Hence $|S_C(z)-S_C(z')|\le\max_\ell\|z_\ell-z'_\ell\|$. Moreover, enlarging nested candidate sets can only lower or preserve this anomaly score (Lemma~\ref*{lem:deployed}).

To favor compatible correspondences, global reference selection and spatial windows restrict the candidates available for local matching. At fixed features, let $S_{\mathcal{M}}$ and $S_\gamma$ denote the restricted and unrestricted scores, and $\Delta=S_{\mathcal{M}}-S_\gamma\ge0$.
\begin{equation}
\label{eq:conditioning-mean-gap}
J(S_{\mathcal{M}})-J(S_\gamma)
=\mathbb{E}_\pi[\Delta(A)]-\mathbb{E}_\pi[\Delta(N)].
\end{equation}
Restriction improves mean separation when it raises anomalous scores more than normal scores; its mean-gap loss is bounded by $\mathbb{E}_\pi[\Delta(N)]$ (Proposition~\ref*{prop:conditioning}). Thus, even a well-covered memory can incur a normal-score penalty if selection excludes the valid counterparts of normal patches, which is a loss of local correspondence. Sec.~\ref{sec:design-analysis} therefore ablates reference selection and spatial restrictions across 2D, RGB-D, and point-cloud development sets.

When a query perturbation also changes the retrieved candidate sets, the feature-displacement bound gains the Hausdorff distance between the two sets (Proposition~\ref*{prop:switch}). The bound thus separates feature variation from changes in the available correspondences. Appendix~\ref*{sec:proof-deployed} gives the proofs, and Appendix~\ref*{sec:pc-branches} the conditions for geometric matching. Together, these results motivate targeting both normal coverage and local correspondence through an expandable normal memory and matching conditioned on global context and patch position.

\section{RAD-V2: Retrieval-based Anomaly Detection}
\label{sec:evoad}
RAD-V2 scores a query by comparing its local features with normal references, using a frozen pre-trained encoder. Fig.~\ref{fig:Figure_fw} illustrates the retrieval framework. The \emph{structured multi-layer feature memory} supplies the normal evidence. \emph{Context-guided reference retrieval} selects the objects to compare, and \emph{multi-layer nearest-patch scoring} measures local differences from those references. A patch is a local image region represented by one encoder feature. Its anomaly score is low when the selected references contain a compatible normal counterpart and grows with the feature distance to the closest one. The resulting map localizes suspected defects, and an aggregate score measures anomaly at the sample level. Nothing is trained for the task, and normality resides in the stored references, so the detector changes only when the memory does.

Each component targets one of the two factors analyzed in Sec.~\ref{sec:foundations}. Memory updates expand normal coverage without retraining, whereas reference selection and an optional spatial window preserve local correspondence, the former by suppressing cross-category mismatches and the latter by restricting matches to nearby positions; neither restriction can compensate for normal variation absent from the memory. For 3D inputs, RGB-D surface-normal maps preserve the pixel grid, while point-cloud registration and shared-view normal rendering establish corresponding grids before the same patch comparison is applied (Sec.~\ref{sec:rad3d}).

\subsection{Structured Multi-Layer Feature Memory}
\label{sec:memory}
RAD-V2 separates the normal evidence retained in the memory from the candidates compared with each query. References are pooled across categories within each input setting, and their source and spatial structure are retained for selective retrieval. Following $\mathcal{R}^{(c,b)}$ in~\eqref{eq:anyshot-memory}, a fixed auxiliary memory supplies normal evidence at $b=0$; target normals are added as they become available, expanding normal coverage without encoder updates. Here $b$ is the number of target references, $N=|\mathcal{R}^{(c,b)}|$ the total number of references, and $K$ the retrieval cap; each query retains $\min(K,N)$ references.

For each image-form reference $x_i$, we store $\ell_2$-normalized patch embeddings $z^{(\ell)}_n$ from layers $\ell\in\mathcal{L}$ of the frozen encoder $\Phi$, together with their source index $i(n)$ and grid coordinates $(h_n,w_n)$. The source index links patches to the globally selected references; the coordinates support the optional spatial restriction. Multiple layers retain complementary local and contextual cues~\cite{park2023self}. These entries form layer memories $\gamma_\ell$ and the multi-layer memory $\gamma=(\gamma_\ell)_{\ell\in\mathcal{L}}$. The final-layer \texttt{[CLS]} token, a descriptor of the whole image, supplies global context; its unit-normalized form is $g(x_i)$. RGB and \mbox{RGB-D} features can be precomputed; point-cloud features require query-dependent alignment and rendering (Sec.~\ref{sec:rad3d-pc}).

\subsection{Context-Guided Reference Retrieval}
\label{sec:cls-retrieval-subsec}
In a pooled multi-category memory, local similarity can connect semantically unrelated categories. An anomalous region may then match a normal patch from another category, suppressing its anomaly score. RAD-V2 uses the final-layer \texttt{[CLS]} token to select reference images with compatible global context before local matching. For RGB inputs, and the RGB component of RGB-D inputs, reference similarity is
\begin{equation}
\label{eq:cls-retrieval}
\mathrm{sim}_i(x) := \big\langle g(x),\, g(x_i) \big\rangle,
\end{equation}
and $\mathcal{N}_K(x)$ contains the $\min(K,N)$ references with the largest similarities. Patch comparisons at every layer are restricted to these images. Selection ranks individual references without a category decision or test-time category label, so the retained set may span several categories. The multi-layer patch features retain local detail for the subsequent spatial matching.

For point clouds, registration fitness replaces RGB descriptor similarity, and registration also aligns the selected references and query (Sec.~\ref{sec:rad3d-pc}). When $K<N$, both routes narrow the candidate pool for the shared matching core. This restriction acts as a correspondence prior; under sparse target coverage, it can discard the best normal match (Sec.~\ref{sec:conditioning}).

\subsection{Multi-Layer Nearest-Patch Scoring}
\label{sec:retrieval}
\begin{figure}[t]
    \centering
    \includegraphics[width=0.94\linewidth]{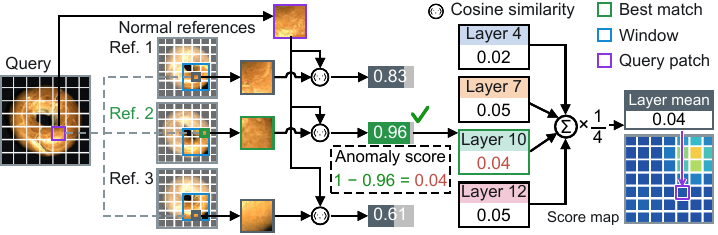}
    \caption{Spatially conditioned patch matching. Each query patch is matched to its nearest normal candidate within a spatial window of the selected references, and the layer-wise scores are then averaged to form the anomaly map.}
    \label{fig:spatial_matching}
\end{figure}

After selecting references, RAD-V2 compares each query patch with their local features at several encoder layers; the closest eligible normal feature defines the patch's anomaly score. Because patches from different object regions look alike, RAD-V2 optionally conditions matching on grid position, where a window of radius $\rho$ favors corresponding regions while tolerating small shifts. This prior assumes roughly aligned images, and all-position matching removes it. Fig.~\ref{fig:spatial_matching} shows how spatial candidate restriction, nearest-patch comparison, and multi-layer fusion produce the anomaly map.

We view a query image $x$ as an $H\times W$ patch grid in which patch $t$ has coordinates $(h_t,w_t)$. For an integer radius $\rho\in\mathbb{Z}_{\geq0}$, let $\mathcal{W}_\rho(t):=\{n:\|(h_n,w_n)-(h_t,w_t)\|_\infty\leq\rho\}$ index stored patches within the spatial window. Combining the reference and spatial restrictions gives the layer-$\ell$ candidate set
\begin{equation}
\label{eq:cand-set}
\mathcal{M}_\ell(x,t)
:=
\Big\{ z^{(\ell)}_{n} : n \in \mathcal{W}_\rho(t),\ i(n) \in \mathcal{N}_K(x) \Big\}.
\end{equation}
All-position matching replaces $\mathcal{W}_\rho(t)$ with the full patch grid while retaining the reference-selection rule. The layer set $\mathcal L$ and spatial rule are specified per protocol (Sec.~\ref{sec:experimental-protocols}; supplementary Table~\ref*{tab:protocol-configurations}). The query embedding $z^{(\ell)}_t(x)$ receives its nearest-neighbor cosine dissimilarity,
\begin{equation}
\label{eq:patch-energy-cos}
S_\ell(x,t)
:= 1 - \max_{z \in \mathcal{M}_\ell(x,t)}
\left\langle z^{(\ell)}_{t}(x), z \right\rangle,
\end{equation}
which is small when the allowed candidates contain a close normal counterpart. The layer scores then combine local detail and contextual evidence through
\begin{equation}
\label{eq:fusion}
S(x,t)
:=
\sum_{\ell \in \mathcal{L}} w_\ell \, S_\ell(x,t),
\qquad
w_\ell \ge 0,\ \sum_{\ell \in \mathcal{L}} w_\ell = 1,
\end{equation}
with uniform weights in our experiments. With the candidate sets ${C_\ell=\mathcal{M}_\ell(x,t)}$, this is the restricted score $S_{\mathcal{M}}$ analyzed in Sec.~\ref{sec:conditioning}. To reuse this core for RGB-D images and shared-view normal renderings, let $u$ be an image representation and $\mathcal{R}$ a selected set of reference images on the same patch grid. We write the same fused score as
\begin{equation}
\label{eq:rad-operator}
\big[\mathrm{RAD}_\rho(u;\mathcal{R})\big](t)
:=
\sum_{\ell\in\mathcal{L}} w_\ell\Big(1-\max_{z\in\mathcal{M}^{\mathcal{R}}_{\ell,\rho}(u,t)}\big\langle z^{(\ell)}_t(u), z\big\rangle\Big),
\end{equation}
where $\mathcal{M}^{\mathcal{R}}_{\ell,\rho}(u,t)$ is the candidate set of~\eqref{eq:cand-set} with the retrieved images indexed by $\mathcal{N}_K(x)$ replaced by $\mathcal{R}$. All inputs share this operator; representation and alignment remain separate.

For image localization, the patch map is bilinearly upsampled and Gaussian-smoothed; the image score is the mean of its top 1\% pixel scores (Appendix~\ref*{sec:id}).

\subsection{Any-Shot Adaptation through Memory Updates}
\label{sec:memory-ops}
As categories and reference budgets evolve, RAD-V2 adapts solely by updating its stored normal evidence. \emph{Build} constructs the memory, \emph{append} incorporates new normal observations or categories, and \emph{delete} removes corrupted references, such as an anomalous sample inadvertently admitted to the memory. Within a given feature and candidate configuration, the encoder and scoring rule stay fixed. RGB and RGB-D updates add encoded features; point-cloud updates add normal geometry for query-dependent registration, cropping, and rendering.

With representations held fixed, adding references expands normal coverage and never widens the coverage gap (Sec.~\ref{sec:fixed-set}), although changes in the retrieved candidates can still shift scores (Proposition~\ref*{prop:switch}). When an operating threshold is required, \emph{calibrate} estimates it from the scores of held-out normal samples (Sec.~\ref{sec:calibration}).

\section{RAD-V2 for RGB-D and Point Clouds}
\label{sec:rad3d}
\label{sec:rad3d-setting}

Anomalies can alter surface geometry with little change in appearance. Expressing 3D geometry on corresponding 2D surface-normal grids lets the frozen 2D core $\mathrm{RAD}_\rho$ in~\eqref{eq:rad-operator} apply unchanged, without 3D backbones or learned fusion (Fig.~\ref{fig:Figure_fw}). Normal coverage is still supplied by the any-shot memory (Sec.~\ref{sec:problem}), whereas local correspondence requires that a grid position denote the same surface region in the query and its references. Here a \emph{surface normal} is a unit orientation vector, distinct from a defect-free \emph{normal reference}. For an RGB-D observation $y=(x,P)$ with organized point map $P\in\mathbb{R}^{H\times W\times3}$, a surface-normal map preserves pixel correspondence with $x$. An unordered point cloud $y=\mathcal{P}\subset\mathbb{R}^3$ has an arbitrary pose, partial visibility, and no image grid, so 3D registration, query-conditioned cropping, and shared-view normal rendering establish the corresponding 2D grids.

\subsection{RGB-D: Linking 2D Appearance and 3D Geometry}
\label{sec:rad3d-rgbd}

\paragraph{Surface orientation on the image grid}
Encoding surface orientation as a surface-normal map exposes local geometry to the frozen encoder on the pixel grid shared with the RGB image. At valid 3D points, central differences then give
\begin{equation}
\label{eq:organized-normals}
n(h,w) = \pm\frac{\partial_w P(h,w)\times\partial_h P(h,w)}{\big\|\partial_w P(h,w)\times\partial_h P(h,w)\big\|},
\end{equation}
with the sign chosen to face the sensor. The normal map $u_{\mathrm{nrm}}$ equals $(n+1)/2$ on valid pixels and zero elsewhere. Resizing and cropping it like $x$ preserves grid correspondence between appearance and geometry. Unlike raw depth, surface normals factor out global depth offsets and encode first-order local orientation, so that shallow dents, bumps, and curvature discontinuities appear as local changes in the map. On the MVTec 3D-AD development set, surface-normal maps alone exceed depth maps alone by 5.20\% in \mbox{I-AUROC} (supplementary Table~\ref*{tab:rgbd-ablation-full}). The supporting plane beneath the object is kept, as selected on the same set (Appendix~\ref*{sec:rad3d-details}).

\paragraph{Shared references and modality-specific scoring}
Appearance and geometry use the same normal objects as references, since the RGB \texttt{[CLS]} token selects $\mathcal{N}_K(y)$ once for both modalities (Sec.~\ref{sec:cls-retrieval-subsec}). For $m\in\Omega=\{\mathrm{rgb},\mathrm{nrm}\}$, with $u_{\mathrm{rgb}}=x$, the memory stores the multi-layer embeddings of $u_m(y_i)$ from the same frozen encoder. Each branch compares its query representation with the corresponding reference modality, using the shared patch grid and spatial window:
\begin{equation}
\label{eq:rgbd-modality}
\begin{aligned}
S_m(y,t) &= \Big[\mathrm{RAD}_\rho\big(u_m(y);\,\{u_m(y_i)\}_{i\in\mathcal{N}_K(y)}\big)\Big](t),\\
S(y,t) &= \frac{1}{|\Omega|}\sum_{m\in\Omega} S_m(y,t).
\end{aligned}
\end{equation}
Because both branches output bounded cosine dissimilarities from the same frozen encoder on the shared pixel grid, we average their maps directly without rescaling or learned fusion parameters. Appendix~\ref*{sec:rad3d-details} ablates this choice.

\subsection{Point Clouds: 3D Alignment and Shared-View Rendering}
\label{sec:rad3d-pc}
Unordered 3D point clouds introduce three correspondence barriers relative to RGB-D, namely arbitrary rigid poses, partial-scan visibility asymmetry (e.g., Real3D-AD references span 360$^\circ$ whereas queries are scanned from one side~\cite{liu2023real3d}), and no native image grid. RAD-V2 addresses them in turn by selecting and aligning references in 3D, cropping each reference to the observed query region, and rendering both surfaces as camera-frame normal views from shared orthographic cameras before patch matching (Fig.~\ref{fig:Figure_fw}, middle left).

\paragraph{Reference selection and geometric alignment}
Registration supplies both a reference-selection criterion and the alignment required by local matching. The query is registered to every normal reference $\mathcal{P}_i$ by random sample consensus (RANSAC) on fast point feature histogram (FPFH) correspondences~\cite{rusu2009fast}, refined by point-to-plane iterative closest point (ICP)~\cite{besl1992method,chen1992object}. The transform $T_i$ maps the query into the reference frame. Its fitness $\phi_i$ is the fraction of transformed query points with a reference point within a fixed distance; the $K$ highest-fitness references form $\mathcal{N}_K(\mathcal{P})$. Measured on the query side, fitness rewards references that cover the observed partial scan, and it replaces RGB \texttt{[CLS]} similarity as the retrieval context (Sec.~\ref{sec:cls-retrieval-subsec}). Registering the query to every reference is the default, at a per-query cost that grows linearly with the number of references (Sec.~\ref{sec:efficiency}); Appendix~\ref*{sec:rad3d-details} details the optional FPFH shortlist and its accuracy and cost.

\paragraph{Shared-view rendering and local matching}
Alignment alone does not remove differences in visible extent. For each $k\in\mathcal{N}_K(\mathcal{P})$, we first crop reference $\mathcal{P}_k$ to points within $\delta$ of the registered query $T_k\mathcal{P}$. This removes reference surfaces that the partial scan did not observe, which would otherwise appear only in the reference renderings or occlude the corresponding surfaces there. The aligned query and cropped reference are then rendered from $V$ shared orthographic cameras around the reference center, encoding camera-frame surface normals as colors. With shared cameras, a grid position denotes the same surface region in both renderings up to registration error, as the spatial window of Sec.~\ref{sec:retrieval} assumes.

For reference $k$ and view $v$, let $u^v_k$ and $\tilde u^v_k$ denote the renderings of the aligned query and the cropped reference, and let $A^v_k$ be the pixel map of $\mathrm{RAD}_\rho(u^v_k;\{\tilde u^v_k\})$, in which the paired rendering is the only reference image. For each reference, scores are averaged over the views in which a point $q$ in the reference-dependent downsampled query set $Q_k$ is visible. An operator $\mathcal H_k$ then fills unseen points, smooths scores over up to eight nearest neighbors, and interpolates them to the original query points. The point score is the minimum of these per-reference scores, which keeps for each point the score of its best-matching reference:
\begin{equation}
\label{eq:pc-mv}
\begin{aligned}
\bar s_k(q)&=\frac{1}{|\mathcal V_k(q)|}
\sum_{v\in\mathcal V_k(q)}A^v_k\big(\pi_v(T_kq)\big),\\
S_{\mathrm{mv}}(p)&=\min_{k\in\mathcal K^+}
\big[\mathcal H_k\bar s_k\big](p).
\end{aligned}
\end{equation}
Here $\pi_v$ is the camera projection, $\mathcal V_k(q)$ contains the views in which $q$ is visible, and $\bar s_k$ is defined where $|\mathcal V_k(q)|>0$. The set $\mathcal K^+\subseteq\mathcal N_K(\mathcal P)$ retains references with at least three visible query points. If it is empty, every point receives a score of 1. Appendix~\ref*{sec:pc-branches} specifies interpolation and finite-score handling. Multi-view rendering has been used with image encoders for point-cloud anomaly detection~\cite{cao2024complementary}, where each shape is rendered on its own. RAD-V2 instead renders each registered query--reference pair from shared cameras after cropping, so that pose and visible extent match before the frozen 2D matching core is applied.

\begin{table*}[!t]
\centering
\RADcompacttablestyle
\caption{Full-reference 2D results (\%) under unified multi-class evaluation.}
\label{tab:muad_results}

\begingroup
\newcommand{\RADinlineMethod}[2]{%
  \sbox0{#1\enspace\RADvenue{#2}}%
  \ifdim\wd0>\linewidth
    \resizebox{\linewidth}{!}{\usebox0}%
  \else
    \usebox0
  \fi
}

\setlength{\tabcolsep}{3pt}

\begin{tabular}{@{}m{\dimexpr0.14\textwidth+16pt\relax}@{\hspace{4pt}}
>{\centering\arraybackslash}m{0.095\textwidth}@{\hspace{7pt}}
>{\centering\arraybackslash}m{\dimexpr0.12\textwidth-11.33pt\relax}@{\hspace{3pt}}
>{\centering\arraybackslash}m{\dimexpr0.135\textwidth-6pt\relax}@{\hspace{8pt}}
>{\centering\arraybackslash}m{\dimexpr0.12\textwidth-11.33pt\relax}@{\hspace{3pt}}
>{\centering\arraybackslash}m{\dimexpr0.135\textwidth-6pt\relax}@{\hspace{8pt}}
>{\centering\arraybackslash}m{\dimexpr0.12\textwidth-11.33pt\relax}@{\hspace{3pt}}
>{\centering\arraybackslash}m{\dimexpr0.135\textwidth-6pt\relax}@{}}
\toprule

\multicolumn{1}{@{}c}{\multirow{2}{*}{\textbf{Method}}} &
\multirow{2}{*}{\shortstack{\textbf{Task-specific}\\[-2.3pt]\textbf{training}}} &
\multicolumn{2}{c}{MVTec-AD} &
\multicolumn{2}{c}{VisA} &
\multicolumn{2}{c}{Real-IAD} \\
\cmidrule(lr){3-4}\cmidrule(lr){5-6}\cmidrule(lr){7-8}

& &
\multicolumn{1}{c}{Image-level $\uparrow$} & \multicolumn{1}{c}{Pixel-level $\uparrow$} &
\multicolumn{1}{c}{Image-level $\uparrow$} & \multicolumn{1}{c}{Pixel-level $\uparrow$} &
\multicolumn{1}{c}{Image-level $\uparrow$} & \multicolumn{1}{c}{Pixel-level $\uparrow$} \\
\midrule

\RADinlineMethod{RD4AD~\cite{deng2022anomaly}}{CVPR'22} & Yes &
94.6/96.5/95.2 & 96.1/48.6/53.8/91.1 &
92.4/92.4/89.6 & 98.1/38.0/42.6/91.8 &
82.4/79.0/73.9 & 97.3/25.0/32.7/89.6 \\

\RADinlineMethod{UniAD~\cite{you2022unified}}{NeurIPS'22} & Yes &
96.5/98.8/96.2 & 96.8/43.4/49.5/90.7 &
88.8/90.8/85.8 & 98.3/33.7/39.0/85.5 &
83.0/80.9/74.3 & 97.3/21.1/29.2/86.7 \\

\RADinlineMethod{SimpleNet~\cite{liu2023simplenet}}{CVPR'23} & Yes &
95.3/98.4/95.8 & 96.9/45.9/49.7/86.5 &
87.2/87.0/81.8 & 96.8/34.7/37.8/81.4 &
57.2/53.4/61.5 & 75.7/2.8/6.5/39.0 \\

\RADinlineMethod{DeSTSeg~\cite{zhang2023destseg}}{CVPR'23} & Yes &
89.2/95.5/91.6 & 93.1/54.3/50.9/64.8 &
88.9/89.0/85.2 & 96.1/39.6/43.4/67.4 &
82.3/79.2/73.2 & 94.6/37.9/41.7/40.6 \\

\RADinlineMethod{GeneralAD~\cite{strater2024generalad}}{ECCV'24} & Yes &
95.4/98.5/95.9 & 97.1/46.0/50.6/87.0 &
87.4/87.3/82.0 & 96.5/35.3/38.7/81.9 &
57.5/53.6/61.6 & 76.5/4.8/7.9/40.8 \\

\RADinlineMethod{DiAD~\cite{he2024diffusion}}{AAAI'24} & Yes &
97.2/99.0/96.5 & 96.8/52.6/55.5/90.7 &
86.8/88.3/85.1 & 96.0/26.1/33.0/75.2 &
75.6/66.4/69.9 & 88.0/2.9/7.1/58.1 \\

\RADinlineMethod{MambaAD~\cite{he2024mambaad}}{NeurIPS'24} & Yes &
98.6/99.6/97.8 & 97.7/56.3/59.2/93.1 &
94.3/94.5/89.4 & 98.5/39.4/44.0/91.0 &
86.3/84.6/77.0 & 98.5/33.0/38.7/90.5 \\

\RADinlineMethod{OmiAD~\cite{fengomiad}}{ICML'25} & Yes &
98.8/99.7/98.5 & 97.7/52.6/56.7/93.2 &
95.3/96.0/91.2 & 98.9/40.4/44.1/89.2 &
90.1/88.6/82.8 & 98.9/37.7/42.6/93.1 \\

\RADinlineMethod{Dinomaly~\cite{guo2025dinomaly}}{CVPR'25} & Yes &
\textbf{99.6}/\textbf{99.8}/\textbf{99.0} &
98.4/69.3/69.2/94.8 &
\textbf{98.7}/\textbf{98.9}/\textbf{96.2} &
98.7/53.2/55.7/94.5 &
89.3/86.8/80.2 &
98.8/42.8/47.1/93.9 \\

\midrule

\RADinlineMethod{PatchCore$^{\dagger,\ddagger}$~\cite{roth2022towards}}{CVPR'22} & No &
99.0/99.7/98.3 & 98.0/55.6/58.8/93.0 & 94.6/95.9/92.2 & 98.5/41.7/44.7/92.6 & 90.5/89.0/81.7 & 98.4/26.9/33.4/93.9 \\
\RADinlineMethod{AnomalyDINO$^\dagger$~\cite{damm2025anomalydino}}{WACV'25} & No &
99.1/99.6/98.3 & 97.6/65.2/65.6/93.4 & 95.8/95.8/92.5 & 98.9/54.3/57.0/94.3 & 90.7/87.9/81.7 & 98.8/41.9/48.3/95.0 \\

\rowcolor{radtablegray}[0pt][0pt]
\textbf{RAD-V2} (Ours) & No &
\textbf{99.6}/\textbf{99.8}/\textbf{99.0} &
\textbf{98.5}/\textbf{75.6}/\textbf{71.3}/94.9 &
97.5/97.3/95.2 &
\textbf{99.1}/\textbf{55.3}/\textbf{57.5}/94.6 &
\textbf{92.0}/\textbf{89.9}/\textbf{83.0} &
\textbf{99.1}/\textbf{53.7}/\textbf{54.2}/96.1 \\

\bottomrule
\end{tabular}
\endgroup
\RADtablenotes{Image metrics: I-AUROC/I-AP/I-F1; pixel metrics: P-AUROC/P-AP/P-F1/AUPRO. Unmarked rows, including RAD-V2, which coincides with RAD in this setting, are from~\cite{zhang2026task}; $^\dagger$ rows are new pooled-memory evaluations without query category labels, with native encoders and input resolutions and, on Real-IAD, approximate IVF-Flat search. Task-specific training means optimizing detector parameters or prompts; generic pre-training is excluded. Feature extraction and memory construction still incur costs. $^\ddagger$PatchCore retains native $224^2$ crop/mask geometry, so its pixel metrics are not ranked. Bold marks the best result per column; AUPRO is not bolded because the baselines use different PRO definitions (RAD-V2 and the new rows use AUPRO@30\%). Protocols: Appendix~\ref*{sec:native-protocol-details}.}
\end{table*}

\subsection{Shared Scoring and Memory Updates}
\label{sec:rad3d-fusion}
The sample score averages the top 1\% of pixel scores for RGB and RGB-D, or of point scores for point clouds. Point clouds use the rendering score $S_{\mathrm{mv}}$ (mv) by default; geometric distance (geo) and local FPFH matching (fpfh) are ablations, with geo+mv retained as a variant. Branch fusion, used only by this variant and the ablations, standardizes each branch with normal-only leave-one-out statistics (Appendix~\ref*{sec:rad3d-details}). As in Sec.~\ref{sec:memory-ops}, adaptation updates only the stored normal evidence, recomputing any normal-score statistics.

\paragraph{Configuration and frozen transfer}
Image encoding follows Sec.~\ref{sec:experimental-protocols}, using layers $\mathcal L=\{4,7,10,12\}$ for all RGB-D and rendered inputs (supplementary Table~\ref*{tab:protocol-configurations}). Default RGB-D settings ($K=150$, $\rho=1$, supporting plane kept) were selected on MVTec 3D-AD and frozen across datasets, and Table~\ref{tab:rgbd}(a) also reports the baselines' per-dataset protocol ($^\S$; Sec.~\ref{sec:rad3d-rgbd-results}). Point-cloud settings were fixed or selected on Real3D-AD and transferred unchanged, with all-reference registration, $K=3$, $V=20$ normal views, $\rho=1$, $\delta=0.03D$, and $0.004D$/$0.005D$ voxels for rendering and geo/fpfh, with $D$ the reference bounding-box diagonal (Appendix~\ref*{sec:rad3d-details}).

\section{Experiments: Accuracy, Generality, and Reference Budgets}
\label{sec:exp&analysis}
\label{sec:experiments}
After the protocols (Sec.~\ref{sec:experimental-protocols}), Sec.~\ref{sec:modality-results} tests direct comparison under abundant normal coverage, on full-reference 2D, RGB-D, and point-cloud benchmarks with frozen transfer across 3D datasets. Sec.~\ref{sec:reference-budget-results} reduces coverage, from zero target references with a fixed auxiliary memory to few-shot and fractional-data budgets. Sec.~\ref{sec:deployment} studies memory updates in deployment, Sec.~\ref{sec:design-analysis} ablates each component, and methods are ranked only within the same reference-access protocol.

\subsection{Evaluation Protocols}
\label{sec:experimental-protocols}

\paragraph{Benchmarks and metrics}
We evaluate 2D anomaly detection on MVTec-AD~\cite{bergmann2019mvtec}, VisA~\cite{zou2022spot}, and Real-IAD~\cite{wang2024real}, reporting image- and pixel-level AUROC, AP, and \mbox{F1-max} (\mbox{I-/P-AUROC}, \mbox{I-/P-AP}, \mbox{I-/P-F1}) together with AUPRO@30\% (AUPRO). RGB-D evaluation uses MVTec 3D-AD~\cite{bergmann2022mvtec3d} and Eyecandies~\cite{bonfiglioli2022eyecandies}. Point-cloud evaluation uses Real3D-AD~\cite{liu2023real3d}, Anomaly-ShapeNet~\cite{li2024scalable}, and MulSen-AD~\cite{li2025mulsen}, with object-level AUROC (O-AUROC) and point AP. Comparisons that keep a baseline's native evaluation retain its original PRO definition. All detection metrics are reported on a 0--100 scale unless noted, with gains as absolute differences on that scale. RAD-V2 uses a frozen DINOv3 ViT-B/16 encoder~\cite{simeoni2025dinov3}.

\paragraph{Reference access}
We distinguish four reference-access protocols. \emph{Full-reference unified} evaluation pools all normal training references across categories. \emph{Target-only} evaluation supplies only $b$ normal references of the query's category. \emph{Equal-budget pooled} evaluation pools $b$ references from every category. \emph{Fixed-auxiliary any-shot} evaluation supplies a fixed memory from the other categories plus $b$ target references. A fixed-auxiliary memory is built per target category; as in the other pooled protocols, scoring uses no query-category label.

\paragraph{Configurations}
Supplementary Table~\ref*{tab:protocol-configurations} lists the layer, spatial, and retrieval settings for each protocol. Full-reference 2D experiments use the settings of the conference version~\cite{zhang2026task}, with layers $4,7,10,12$ and $(K,\rho)=(150,1)$ on MVTec-AD, $(900,2)$ on VisA, and $(900,0)$ on Real-IAD, chosen to match the viewpoint variation and complexity of each dataset (MVTec-AD sensitivity in supplementary Table~\ref*{tab:mvtec_sensitivity}). With these settings, RAD-V2 reduces to RAD~\cite{zhang2026task} on full-reference 2D inputs. The few-shot 2D protocols use layers $7,10,12$, uniform fusion, and all patch positions at every budget. Target-only and equal-budget pooled memories at $b=1,4$ contain fewer than $K$ references, so retrieval retains every reference, whereas global selection restricts the larger fixed-auxiliary memories. The equal-budget curves in Fig.~\ref{fig:anyshot-performance}(a) follow~\cite{zhang2026task}. Default RGB-D and point-cloud settings are selected on MVTec~\mbox{3D-AD} and Real3D-AD and then frozen (row~$^\S$ of Table~\ref{tab:rgbd}(a) instead follows the baselines' per-dataset protocol); implementation details appear in Appendix~\ref*{sec:id}.

\subsection{Accuracy across Input Modalities}
\label{sec:modality-results}

\subsubsection{Standard 2D Multi-Class Results}
\mbox{RAD-V2} is compared with trained multi-class detectors on three 2D benchmarks under full-reference evaluation, together with two training-free methods, PatchCore and AnomalyDINO, evaluated with pooled normal references (Table~\ref{tab:muad_results}).
\begin{table*}[!t]
\centering
\RADcompacttablestyle
\renewcommand{\arraystretch}{0.95}
\caption{RGB-D detection with full and single-reference memories.}
\label{tab:rgbd}

\setlength{\tabcolsep}{2.2pt}
{\footnotesize\textbf{(a) Full-reference evaluation}}\par\vspace{1.5pt}
\begin{tabular*}{\textwidth}{@{\extracolsep{\fill}}lcccccccccc@{}}
\toprule
\multicolumn{1}{@{}c}{\multirow{2}{*}{Method}} & \multicolumn{5}{c}{MVTec 3D-AD (development)} & \multicolumn{5}{c}{Eyecandies} \\
\cmidrule(lr){2-6}\cmidrule(l){7-11}
 & I-AUROC & P-AUROC & P-AP & AUPRO@30 & AUPRO@1 & I-AUROC & P-AUROC & P-AP & AUPRO@30 & AUPRO@1 \\
\midrule
\multicolumn{11}{@{}l}{\textit{Class-specific models (published; known test category)}} \\
M3DM$^\dagger$~\cite{wang2023multimodal} \RADvenue{CVPR 2023} & 94.5 & 99.2 & -- & 96.4 & -- & 89.7 & 97.7 & -- & 88.2 & -- \\
Shape-Guided$^\dagger$~\cite{chu2023shape} \RADvenue{ICML 2023} & 94.7 & \textbf{99.6} & -- & 97.6 & \textbf{45.6} & -- & -- & -- & -- & -- \\
CFM$^\dagger$~\cite{costanzino2024multimodal} \RADvenue{CVPR 2024} & 95.4 & 99.3 & -- & 97.1 & 45.5 & 88.1 & 97.4 & -- & 88.7 & \textbf{33.5} \\
CPMAD$^\dagger$~\cite{zhao2026cpmad} \RADvenue{CVPR 2026} & \textbf{97.8} & \textbf{99.6} & \textbf{61.5} & \textbf{97.9} & -- & \textbf{95.0} & \textbf{99.1} & \textbf{53.6} & \textbf{93.4} & -- \\
\midrule
\multicolumn{11}{@{}l}{\textit{Unified multi-class evaluation (one model or pooled memory across categories)}} \\
BTF$^\ast$~\cite{horwitz2023back} \RADvenue{CVPRW 2023} & 86.86 & 98.99 & 39.62 & 95.61 & 38.30 & 80.49 & 95.70 & 31.66 & 83.81 & 27.53 \\
CFM$^\ast$~\cite{costanzino2024multimodal} \RADvenue{CVPR 2024} & 93.79 & 99.21 & 56.84 & 96.83 & 44.47 & 81.13 & 97.37 & 40.22 & 88.07 & 32.86 \\
UniMMAD$^\ddagger$~\cite{zhao2026unimmad} \RADvenue{CVPR 2026} & 92.9 & 99.1 & -- & -- & -- & 86.7 & 97.1 & -- & -- & -- \\
CFM+UCFB$^\ddagger$~\cite{long2026ucfb} \RADvenue{ACM MM 2026} & 93.0 & 98.8 & -- & -- & -- & 82.4 & 96.2 & -- & -- & -- \\

\noalign{\begingroup\color{radtablegray}\hrule height \dimexpr\ht\csname @arstrutbox\endcsname+\dp\csname @arstrutbox\endcsname\relax width \textwidth\endgroup\vskip-\dimexpr\ht\csname @arstrutbox\endcsname+\dp\csname @arstrutbox\endcsname\relax}
RAD-V2 (RGB, frozen) \RADvenue{Ours} & 93.88 & 99.05 & 65.81 & 96.19 & 44.01 & 90.55 & 98.25 & \textbf{55.79} & 91.38 & 38.12 \\

\noalign{\begingroup\color{radtablegray}\hrule height \dimexpr\ht\csname @arstrutbox\endcsname+\dp\csname @arstrutbox\endcsname\relax width \textwidth\endgroup\vskip-\dimexpr\ht\csname @arstrutbox\endcsname+\dp\csname @arstrutbox\endcsname\relax}
RAD-V2 (RGB+normal, frozen) \RADvenue{Ours} & \textbf{97.51} & \textbf{99.63} & \textbf{71.87} & \textbf{97.72} & \textbf{46.38} & \textbf{92.05} & \textbf{98.31} & 51.76 & \textbf{92.09} & \textbf{39.31} \\
\midrule
\multicolumn{11}{@{}l}{\textit{Per-dataset protocol of the baselines (full-frame inputs, dataset-specific inference settings; no training)}} \\
\noalign{\begingroup\color{radtablegray}\hrule height \dimexpr\ht\csname @arstrutbox\endcsname+\dp\csname @arstrutbox\endcsname\relax width \textwidth\endgroup\vskip-\dimexpr\ht\csname @arstrutbox\endcsname+\dp\csname @arstrutbox\endcsname\relax}
RAD-V2 (RGB+normal, per-dataset)$^\S$ \RADvenue{Ours} & 98.59 & 99.73 & 72.93 & 97.92 & 47.32 & 96.62 & 99.12 & 61.57 & 94.71 & 42.97 \\
\bottomrule
\end{tabular*}
\par\vspace{3pt}{\footnotesize\textbf{(b) One-shot evaluation on Eyecandies (one target normal per known category, no auxiliary memory)}}\par\vspace{1.5pt}
\begin{tabular*}{\textwidth}{@{\extracolsep{\fill}}llcccc@{}}
\toprule
Method & Training-free & Native I-AUROC & Common top-1\% I-AUROC & P-AP & AUPRO@30\% \\
\midrule
CIF~\cite{lin2025cif} \RADvenue{AAAI 2026} & Yes (color-indexed memory) & \textbf{68.35} & 60.60 & 7.20 & 68.03 \\
\noalign{\begingroup\color{radtablegray}\hrule height \dimexpr\ht\csname @arstrutbox\endcsname+\dp\csname @arstrutbox\endcsname\relax width \textwidth\endgroup\vskip-\dimexpr\ht\csname @arstrutbox\endcsname+\dp\csname @arstrutbox\endcsname\relax}
RAD-V2 (RGB+normal) \RADvenue{Ours} & Yes (frozen matching core) & 65.34 & \textbf{65.34} & \textbf{21.90} & \textbf{78.87} \\
\bottomrule
\end{tabular*}
\RADtablenotes{Category means (\%, $\uparrow$; bold: group maxima; dashes: not reported; AUPRO@30/@1: 30\%/1\% FPR). In (a), \textit{frozen} rows apply one MVTec 3D-AD configuration to both datasets; $^\S$uses full-frame $512^2$ inputs, supplied Eyecandies normals, and inference settings chosen per test split, no training; $^\ast$reproductions; $^\dagger$per-class (known category); $^\ddagger$10-category models (Appendix~\ref*{sec:rgbd-baselines}). In (b), native scores follow each method; common top-1\% averages the top 1\% of the map.}
\end{table*}

RAD-V2 achieves the highest P-AP and P-F1 on all three datasets, exceeding every trained unified detector (Table~\ref{tab:muad_results}). Against Dinomaly~\cite{guo2025dinomaly}, its P-AP/P-F1 gains are 6.3\%/2.1\% on MVTec-AD, 2.1\%/1.8\% on VisA, and 10.9\%/7.1\% on \mbox{Real-IAD}. With a shared DINOv3-B encoder, the MVTec-AD \mbox{P-AP} gain is 2.7\% (Sec.~\ref{sec:design-analysis}).

Among the pooled training-free baselines, \mbox{RAD-V2} exceeds AnomalyDINO on every metric of all three datasets, with \mbox{P-AP} gains of 10.4\% on MVTec-AD and 11.8\% on the 30-category Real-IAD (53.7\% vs.\ 41.9\%) on the common $256^2$ grid. It also exceeds PatchCore on every image-level metric.

\begin{figure}[!t]
\centering
\includegraphics[width=0.87\columnwidth]{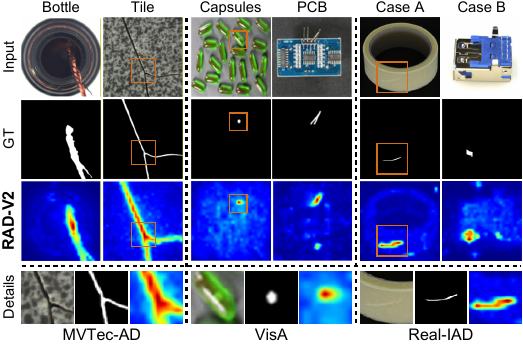}
\caption{Localization on MVTec-AD, VisA, and Real-IAD (left to right). Rows show the input, ground truth (GT), RAD-V2 map, and enlarged details of the orange-boxed regions (input, GT, RAD-V2 map). Examples are from~\cite{zhang2026task}; panels compare defect locations, not score magnitudes.}
\label{fig:rgb-localisation-examples}
\end{figure}

In Fig.~\ref{fig:rgb-localisation-examples}, the maps trace the branching tile crack and the thin Real-IAD scratch along their length and isolate the single defective capsule among many normal ones. On background-filtered RGB-only 3D-ADAM~\cite{mchard20253d}, which introduces larger 3D viewpoint and appearance variations, RAD-V2 ($K=48, \rho=1$) leads on all seven metrics, exceeding DINOv3-B Dinomaly by 6.5\% in \mbox{I-AUROC} and 2.3\%/2.4\% in \mbox{P-AP}/\mbox{P-F1}~\cite{zhang2026task} (Appendix~\ref*{sec:adam}).

\begin{figure}[!t]
\centering
\includegraphics[width=0.853\columnwidth]{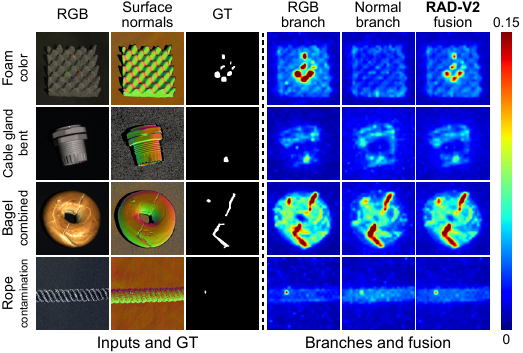}
\caption{RGB-D branch responses on MVTec 3D-AD under the full-reference unified setting of Table~\ref{tab:rgbd}. Each row shows one query with its RGB image, surface normals, and ground truth (left) and its RGB and normal branch maps with their mean, the RAD-V2 fusion (right), on a shared color scale.}
\label{fig:rgbd-branch-examples}
\end{figure}

\subsubsection{RGB-D Development and Frozen Transfer}
\label{sec:rad3d-rgbd-results}
We compare RGB with RGB+normal inputs under full-reference evaluation and test whether the configuration frozen on MVTec 3D-AD (Sec.~\ref{sec:rad3d-fusion}) transfers to a new RGB-D dataset, \mbox{Eyecandies} (ablations in Appendix~\ref*{sec:rgbd-development-details}).

On Eyecandies, frozen RAD-V2 reaches 92.05\% \mbox{I-AUROC} and 92.09\% AUPRO@30\% without Eyecandies-specific settings (Table~\ref{tab:rgbd}(a)). It exceeds unified BTF~\cite{horwitz2023back} and CFM~\cite{costanzino2024multimodal} on every metric, with \mbox{I-AUROC} 10.92\% above CFM, 9.65\% above CFM+UCFB~\cite{long2026ucfb}, and 5.35\% above UniMMAD~\cite{zhao2026unimmad}, all trained on that dataset, and it matches or exceeds class-specific M3DM, Shape-Guided, and CFM on every metric they report. Against class-specific \mbox{CPMAD}~\cite{zhao2026cpmad}, frozen RAD-V2 leads MVTec~\mbox{3D-AD} \mbox{P-AP} by 10.37\% and stays within 0.29\% \mbox{I-AUROC} and 0.18\% AUPRO@30\% there, while CPMAD remains ahead on the reported Eyecandies metrics (by 2.95\% \mbox{I-AUROC}). On Eyecandies, depth-derived normals raise \mbox{I-AUROC} by 1.50\% over RGB alone but lower \mbox{P-AP} by 4.03\% (both improve on MVTec \mbox{3D-AD}).

The frozen rows reuse the 2D pipeline unchanged (central crop, top-1\% image score, depth-derived normals), whereas every baseline is configured per dataset on full-frame inputs and CPMAD reads the supplied Eyecandies normals. Row~$^\S$ evaluates RAD-V2 under this per-dataset protocol without training, keeping uniform layer fusion, $5\times 5$ smoothing, and equal-mean combination on both datasets; it matches or exceeds every baseline on all ten metrics and exceeds CPMAD by 0.79\%/1.62\% in \mbox{I-AUROC} and 11.43\%/7.97\% in \mbox{P-AP} on MVTec~\mbox{3D-AD}/Eyecandies. Most of the gain over the frozen rows comes from protocol alignment and peak readout rather than fine-grained setting selection, with flat performance across broader windows (Appendix~\ref*{sec:rgbd-baselines}). Because neither benchmark provides anomalous validation data, row~$^\S$ settings were chosen on each test split, so $^\S$ serves as a protocol-matched reference and other comparisons use the frozen rows; applying the MVTec~\mbox{3D-AD} setting ($K=150$) to Eyecandies changes row~$^\S$ by at most 0.45\% and still matches or exceeds every baseline. Pooled retrieval selects only same-category references on both datasets, matching class-specific memories.

Fig.~\ref{fig:rgbd-branch-examples} shows why the branches fuse without learning. Both are cosine dissimilarities from one frozen encoder on one pixel grid, so they share a scale and are averaged directly. The foam color defect mainly excites the RGB branch, the bagel cracks are traced by both, and in all four rows the fused map peaks on the annotated defect over a low background.

With only one normal example of each known Eyecandies category and no auxiliary data, RAD-V2 localizes defects more accurately than CIF~\cite{lin2025cif} on the same 500 RGB-D queries (Table~\ref{tab:rgbd}(b)), gaining 10.84\% in AUPRO@30\% and 14.70\% in P-AP on the shared evaluation grid and improving each metric in eight of the ten categories (supplementary Fig.~\ref*{fig:eyecandies-one-shot}). At the image level, RAD-V2 leads by 4.74\% when both use the same top-1\% map average as the image score, whereas CIF leads by 3.01\% with each method's native score.

\subsubsection{Point-Cloud Development and Frozen Transfer}
\label{sec:rad3d-pc-results}
For unordered point clouds, we test whether the registration and rendering settings selected on Real3D-AD~\cite{liu2023real3d} (Sec.~\ref{sec:rad3d-fusion}) transfer unchanged to 40-class Anomaly-ShapeNet v2 and 15-class MulSen-AD~\cite{li2025mulsen}, with the rendering score (mv) as default. The geo+mv variant adds geometric distance, and class-oracle controls restrict retrieval to the query's true category. MC3D-AD~\cite{cheng2025mc3d} is trained per dataset with its query-class registration prior (Appendix~\ref*{sec:mc3d-comparator}); Appendices~\ref*{sec:pc-development-details}--\ref*{sec:pc-baselines} give the sweeps and memory baselines.

\begin{table}[!htbp]
\centering
\RADcompacttablestyle
\caption{Unified point-cloud development and frozen transfer.}
\label{tab:pc-transfer-main}

\setlength{\tabcolsep}{2.5pt}
\begin{tabular*}{\columnwidth}{@{\extracolsep{\fill}}l>{\columncolor{radtablegray}}c>{\columncolor{radtablegray}}cccc@{}}
\toprule
\multicolumn{1}{@{}c}{\multirow{2}{*}{\textbf{Dataset}}} & \multicolumn{2}{c}{\textbf{RAD-V2} \RADvenue{Ours}} & MC3D-AD & \multicolumn{2}{c@{}}{Published$^\dagger$} \\
 & mv (default) & geo+mv & \cite{cheng2025mc3d} & Reg3D & MC3D \\
\midrule
Real3D-AD (dev.) & \textbf{90.00}/55.32 & 88.91/\textbf{57.88} & 74.10/25.49 & 70.4 & 78.2 \\
A.-ShapeNet v2 & 92.93/64.78 & \textbf{97.05}/\textbf{81.34} & 82.74/3.77 & 57.2$^\ddagger$ & 84.2$^\ddagger$ \\
MulSen-AD (pts.) & 92.67/\textbf{35.28} & \textbf{94.29}/27.78 & 56.71/4.49 & -- & -- \\
\bottomrule
\end{tabular*}
\RADtablenotes{O-AUROC $\uparrow$/point AP $\uparrow$ (\%, class means); A.-ShapeNet: Anomaly-ShapeNet. Settings selected on Real3D-AD are frozen; mv is the default and geo+mv the pre-specified variant. MC3D-AD (IJCAI 2025) is our reproduction, with one trained model per dataset and a query-class registration prior. $^\dagger$O-AUROC from the papers of Reg3D-AD~\cite{liu2023real3d,li2024scalable} (one memory per class) and \mbox{MC3D-AD}. $^\ddagger$From the first Anomaly-ShapeNet release, not v2 (indicative only). Full metrics and class-oracle controls: supplementary Table~\ref*{tab:pc-frozen-transfer}.}
\end{table}

Without test-time class labels or dataset-specific training, the frozen mv branch (Table~\ref{tab:pc-transfer-main}) exceeds reproduced \mbox{MC3D-AD} by 10.19\% and 35.96\% in \mbox{O-AUROC} and by 61.01\% and 30.79\% in point AP on Anomaly-ShapeNet and MulSen-AD. On Real3D-AD, it exceeds published \mbox{MC3D-AD} by 11.8\%, and with one reference per class it already surpasses full-reference Reg3D-AD and MC3D-AD (81.73\% \mbox{O-AUROC}; supplementary Table~\ref*{tab:pc-frozen-fewshot}). Without class labels, Reg3D-AD and PatchCore-PMAE collapse to \mbox{50--53\%} \mbox{O-AUROC} (supplementary Table~\ref*{tab:pc-baselines}), whereas class-oracle retrieval changes the O-AUROC of RAD-V2 by only 0.01\% on Anomaly-ShapeNet and 1.23\% on MulSen-AD. Adding geometric distance (geo+mv) adds a further 4.12\% \mbox{O-AUROC} and 16.56\% point AP on Anomaly-ShapeNet, and on \mbox{MulSen-AD} adds 1.62\% O-AUROC while lowering point AP by 7.50\%.

\subsection{Any-Shot Performance}
\label{sec:reference-budget-results}
\label{sec:anyshot}
\label{sec:native-fewshot}
\label{sec:data_sacling}
\begin{figure*}[t]
\centering
\includegraphics[width=0.93\textwidth]{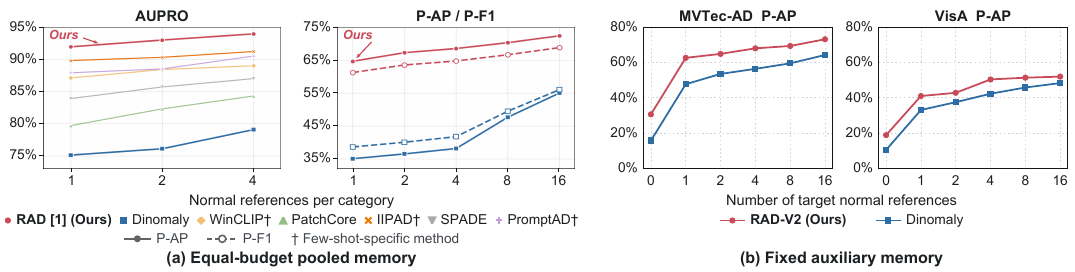}
\caption{Reference budgets under two protocols. (a) Equal budgets per MVTec-AD category against Dinomaly~\cite{guo2025dinomaly}, WinCLIP~\cite{jeong2023winclip}, PatchCore~\cite{roth2022towards}, IIPAD~\cite{lvone}, SPADE~\cite{cohen2020sub}, and PromptAD~\cite{li2024promptad}; the red curves (\emph{Ours}) are from Fig.~3 of~\cite{zhang2026task}. (b) Mean P-AP with fixed auxiliary memory and 0--16 target normals.}
\label{fig:anyshot-performance}
\label{fig:fewshot_scaling}
\end{figure*}
We examine RAD-V2 under reference scarcity in three settings. Fixed-auxiliary evaluation models an unseen category entering an established cross-category memory, measuring performance as target references accumulate. Target-only and equal-budget few-shot comparisons assess data efficiency without an auxiliary memory, and fractional-data scaling follows performance as normal data or categories are added.

\subsubsection{Any-Shot Detection with Fixed Auxiliary Memory}
With the auxiliary normal memory from other categories held fixed, RAD-V2 already nearly doubles Dinomaly's zero-target \mbox{P-AP} (30.56\% vs.\ 15.69\% on MVTec-AD; 18.79\% vs.\ 10.43\% on VisA) and needs far fewer target normals as references arrive. With four appended target normals and no weight updates, RAD-V2 exceeds Dinomaly trained for 10,000 steps on sixteen target normals in mean \mbox{P-AP} on both MVTec-AD (67.96\% vs.\ 64.18\%; two normals already reach 64.81\%) and VisA (50.33\% vs.\ 48.27\%). At equal budgets, RAD-V2 leads in mean \mbox{P-AP} at all six settings on both datasets (Fig.~\ref{fig:anyshot-performance}(b)) and in 132 of 162 paired category--budget comparisons, with a 14.93\% lead at one target normal on MVTec-AD and leads of 8.91\% and 3.67\% on the two datasets at sixteen normals (supplementary Table~\ref*{tab:native-fewshot}, also with image-level results).

With fixed auxiliary memory on Eyecandies, one and five target references raise RGB+normal I-AUROC by 9.10\% and 13.56\% over the zero-target memory (Table~\ref{tab:zeroshot-rgbd}). The contribution of geometry varies with the metric and the target-reference budget (supplementary Table~\ref*{tab:anyshot-rgbd}). On Anomaly-ShapeNet, O-AUROC increases from 66.16\% to 87.15\% and 90.90\% at $b=0,1,2$ over 40 categories (supplementary Table~\ref*{tab:anyshot-pc}).

\begin{figure}[!t]
\centering
\includegraphics[width=0.91\columnwidth]{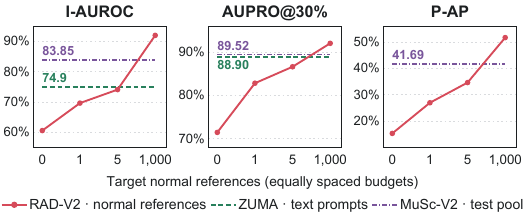}
\caption{RAD-V2's Eyecandies (RGB+normal) reference-budget curve vs.\ training-free zero-shot methods (horizontal lines; ZUMA omits P-AP). Here $b$ target normals are added to a fixed other-product memory (Full: 1,000).}
\label{fig:zeroshot-crossover}
\end{figure}

\paragraph{Comparison with training-free zero-shot methods}
Both ZUMA~\cite{ma2026zuma} and MuSc-V2~\cite{li2025muscv2} are also training-free, but they obtain zero-target evidence from other sources, ZUMA from CLIP~\cite{radford2021learning} text prompts and MuSc-V2 from the unlabeled test images of each category, which it scores jointly. Table~\ref{tab:zeroshot-rgbd} and Fig.~\ref{fig:zeroshot-crossover} place both methods on RAD-V2's reference-budget curve. With no target reference, RAD-V2 reaches 60.53\% \mbox{I-AUROC} on Eyecandies, below ZUMA (74.9\%) and MuSc-V2 (83.85\%). This gap reflects limited normal coverage (Sec.~\ref{sec:fixed-set}), since normals of other categories do not span the normal variation of the unseen category, whereas \mbox{MuSc-V2} observes that category in its test pool. Five target normals bring RAD-V2 close to ZUMA (74.09\% vs.\ 74.9\% I-AUROC; 86.66\% vs.\ 88.9\% AUPRO). With full references, RAD-V2 exceeds MuSc-V2 by 8.20\% in I-AUROC and 10.07\% in \mbox{P-AP} on Eyecandies, and by 9.35\% and 17.22\% on MVTec~\mbox{3D-AD}. Unlike MuSc-V2, which requires a same-category test pool for mutual scoring, and ZUMA, whose text prompts stay fixed as normal samples arrive, RAD-V2 scores each query independently and scales past both as target normals accumulate.

\begin{table}[!t]
\centering
\RADcompacttablestyle
\caption{Training-free zero-shot multimodal methods on RGB-D data.}
\label{tab:zeroshot-rgbd}
\setlength{\tabcolsep}{1.2pt}
\begin{tabular*}{\columnwidth}{@{\extracolsep{\fill}}llccccc@{}}
\toprule
Method & Evidence & $b$ & I-AUROC & P-AUROC & P-AP & AUPRO \\
\midrule
\multicolumn{7}{@{}l}{\textit{Eyecandies}} \\
ZUMA$^\dagger$~\cite{ma2026zuma} \RADvenue{TPAMI 2026} & Text & 0 & 74.9 & 97.3 & -- & 88.9 \\
MuSc-V2~\cite{li2025muscv2} \RADvenue{TPAMI 2026} & Test pool & 0 & 83.85 & 97.54 & 41.69 & 89.52 \\
\rowcolor{radtablegray}
 & & 0 & 60.53 & 91.53 & 15.28 & 71.45 \\
\rowcolor{radtablegray}
 & & 1 & 69.63 & 95.63 & 26.96 & 82.85 \\
\rowcolor{radtablegray}
 & & 5 & 74.09 & 96.71 & 34.64 & 86.66 \\
\rowcolor{radtablegray}
\multirow{-4}{*}{RAD-V2 \RADvenue{Ours}} & \multirow{-4}{*}{Normals} & Full & \textbf{92.05} & \textbf{98.31} & \textbf{51.76} & \textbf{92.09} \\
\midrule
\multicolumn{7}{@{}l}{\textit{MVTec 3D-AD}} \\
ZUMA$^\dagger$~\cite{ma2026zuma} \RADvenue{TPAMI 2026} & Text & 0 & 84.0 & 97.6 & -- & 92.5 \\
MuSc-V2~\cite{li2025muscv2} \RADvenue{TPAMI 2026} & Test pool & 0 & 88.16 & 99.03 & 54.65 & 96.12 \\
\rowcolor{radtablegray}
RAD-V2 \RADvenue{Ours} & Normals & Full & \textbf{97.51} & \textbf{99.63} & \textbf{71.87} & \textbf{97.72} \\
\bottomrule
\end{tabular*}
\RADtablenotes{RGB+normal inputs; category means (\%, $\uparrow$); AUPRO@30\%. Bold marks the highest value per dataset; Full uses all target references. Evidence for the target product: CLIP text prompts (ZUMA), the category's unlabeled test images scored jointly (MuSc-V2), or other-product normals plus $b$ target normals (RAD-V2, fixed auxiliary memory). $^\dagger$Values from~\cite{ma2026zuma}; \mbox{P-AP} not reported. MuSc-V2 is our official-code reproduction (supplementary Table~\ref*{tab:rgbd-other-access}). For $b=1,5$, \mbox{RAD-V2} values average two reference draws.}
\end{table}

\begin{figure*}[!t]
\centering
\includegraphics[width=0.90\textwidth]{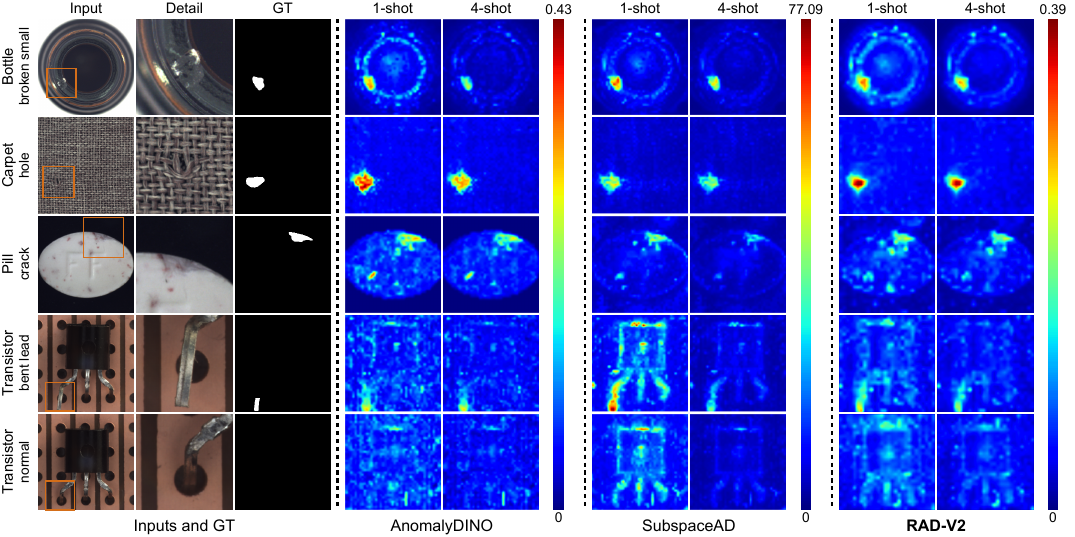}
\caption{Matched-query localization by AnomalyDINO (WACV~2025)~\cite{damm2025anomalydino}, SubspaceAD (CVPR~2026)~\cite{lendering2026subspacead}, and target-only RAD-V2 on five MVTec-AD queries at one and four references. Methods share the reference images and evaluation region, with fixed per-method color ranges (Appendix~\ref*{sec:few-shot}).}
\label{fig:recent-sota-localisation}
\end{figure*}

\subsubsection{Target-Only and Equal-Budget Few-Shot Detection}
With only target-category normal references, RAD-V2 exceeds AnomalyDINO by 3.69\%/5.73\% and SubspaceAD~\cite{lendering2026subspacead} by 1.79\%/4.51\% in P-AP on MVTec-AD at one/four references under the shared support and evaluation protocol.

When every category contributes the same small number of references to a pooled memory, RAD-V2 exceeds VisionAD by 1.87\%/4.58\% in P-AP on MVTec-AD at one/four references and by 2.78\% on VisA at four (VisionAD leads at one). Supplementary Table~\ref*{tab:other-reference-pap} gives the full comparisons with native encoders and preprocessing.

Fig.~\ref{fig:anyshot-performance}(a) shows the equal-budget comparison of our conference study~\cite{zhang2026task} under IIPAD's protocol~\cite{lvone}, with its settings and support draws. With one normal reference per category, RAD reaches 96.7\% P-AUROC and 91.9\% AUPRO and exceeds Dinomaly by 29.5\% in P-AP and 22.6\% in P-F1. Supplementary Table~\ref*{tab:mvtec_only} adds one-shot \mbox{UniVAD}.

\paragraph{Qualitative localization}
In the single-reference examples of Fig.~\ref{fig:single-reference-example}, the RGB response concentrates on the defect despite the reference's different texture orientation, and on the 3D fish, from the frozen one-reference-per-category evaluation (supplementary Table~\ref*{tab:pc-frozen-fewshot}), the peak response overlaps the annotated bulge. On the matched MVTec-AD queries of Fig.~\ref{fig:recent-sota-localisation}, target-only RAD-V2 gives the most compact response on the carpet hole and, with a single reference, places its strongest transistor response on the bent lead, whereas SubspaceAD also responds strongly on the package and intact leads of both the defective and the normal transistor. All-position matching leaves only weak background responses on the pill and transistor.

\begin{table}[!t]
\centering
\RADcompacttablestyle
\caption{Fractional-data scaling on MVTec-AD.}
\label{tab:scaling}

\setlength{\tabcolsep}{3pt}

\begin{tabular*}{\columnwidth}{@{\extracolsep{\fill}}lcc>{\columncolor{radtablegray}[\tabcolsep][0pt]}c@{}}
\toprule
\multicolumn{1}{@{}c}{\multirow{2}{*}{Setting}} & \multirow{2}{*}{$\tau$} & Dinomaly &  RAD-V2 \\
& & \multicolumn{2}{c@{}}{I-AUROC/P-AP/AUPRO (\%)} \\
\midrule
\multirow{2}{*}{Single-class} & 0.05 & 92.3/54.7/87.4 &  \textbf{97.1}/\textbf{70.6}/\textbf{94.5} \\
 & 1.00 & 99.3/67.4/94.2 &  \textbf{99.6}/\textbf{75.7}/\textbf{95.8} \\
\midrule
\multirow{2}{*}{Multi-class} & 0.05 & 90.5/51.1/87.0 &  \textbf{95.4}/\textbf{67.9}/\textbf{93.9} \\
 & 1.00 & \textbf{99.6}/69.0/94.5 &  \textbf{99.6}/\textbf{75.6}/\textbf{95.9} \\
\midrule
\multirow{3}{*}{Incremental} & 0.01 & 79.8/33.1/57.7 &  \textbf{82.3}/\textbf{53.7}/\textbf{74.9} \\
 & 0.02 & 78.8/35.5/60.8 &  \textbf{96.3}/\textbf{75.1}/\textbf{88.0} \\
 & 1.00 & 98.8/61.6/76.2 &  \textbf{99.5}/\textbf{80.7}/\textbf{92.5} \\
\bottomrule
\end{tabular*}
\RADtablenotes{$\tau$: normal-data fraction. Incremental adds \textit{transistor} to four fixed classes. Results from~\cite{zhang2026task}; full results in supplementary Table~\ref*{tab:scaling_full} (AUPRO definition differs from Table~\ref{tab:muad_results}; see Appendix~\ref*{sec:few-shot}).}
\end{table}

\subsubsection{Fractional-Data Scaling}
Table~\ref{tab:scaling} tracks normal-data scaling across single-class, multi-class, and incremental settings. With 5\% of each category's normal data pooled, \mbox{RAD-V2} reaches 67.9\% \mbox{P-AP} versus Dinomaly's 51.1\%, rising to 75.6\% at full data. When adding \textit{transistor} incrementally, two normal images ($\tau=0.01$) yield 53.7\% \mbox{P-AP} versus 33.1\% (with modest image-level change and slightly lower \mbox{I-F1}; supplementary Table~\ref*{tab:scaling_full}), while four images ($\tau=0.02$) raise RAD-V2 to 96.3\% \mbox{I-AUROC} and 75.1\% \mbox{P-AP} as Dinomaly stays at 78.8\% and 35.5\%. On VisA, \mbox{RAD-V2} likewise leads at every incremental ratio, including by 19.1\% in \mbox{I-AUROC} at 0.5\% target data (Appendix~\ref*{sec:visa_incremental_scaling}).\par

\subsection{Memory Adaptation, Calibration, and Scaling}
\label{sec:deployment}
Updating a memory avoids weight optimization, but adaptation must still be tested for onboarding and retention, calibration under score shifts, high-recall behavior, and cost.

\subsubsection{Class-Incremental Onboarding and Forgetting}\label{sec:onboarding}
We test whether appending normal references onboards a new category without retraining cost or fine-tuning forgetting.

\begin{table}[!t]
\centering
\RADcompacttablestyle
\caption{Onboarding \textit{tire} into a nine-product MVTec 3D-AD detector.}
\label{tab:onboard}

\setlength{\tabcolsep}{1.5pt}

\begin{tabular*}{\columnwidth}{@{\extracolsep{\fill}}l>{\columncolor{radtablegray}}cccc@{}}
\toprule
& \multicolumn{1}{c}{\cellcolor{radtablegray}\textbf{RAD-V2} \RADvenue{Ours}} & \multicolumn{3}{c}{Dinomaly~\cite{guo2025dinomaly} \RADvenue{CVPR 2025}} \\
\cmidrule(lr){2-2}\cmidrule(lr){3-5}
& \multicolumn{1}{c}{\cellcolor{radtablegray}Append} & \multicolumn{1}{c}{Retrain} & \multicolumn{1}{c}{\shortstack{Fine-tune\\[-1pt](\textit{tire})}} & \multicolumn{1}{c@{}}{\shortstack{Fine-tune\\[-1pt](all)}} \\
\midrule
\multicolumn{5}{@{}l}{\textit{(a) Update costs}} \\
Gradient steps & 0 & 10,000 & 1,000 & 1,000 \\
Images processed & 210 & 160,000 & 16,000 & 16,000 \\
Onboarding time (s)$^\ast$ & 2.99 & 2,090 & 283 & 209 \\
Calibration scoring (s)$^\dagger$ & 5.9 & 3.6 & 3.4 & 3.4 \\
Peak host / GPU (GiB) & 25.7 / 1.0 & 1.9 / 8.8 & 1.9 / 8.8 & 1.9 / 8.8 \\
Stored state & \shortstack{10.98$\to$\\[-1pt]11.92~GiB} & \multicolumn{3}{c@{}}{\shortstack{234~MiB trainable\\[-1pt]weights (unchanged)}} \\
\midrule
\multicolumn{5}{@{}l}{\textit{(b) Accuracy and retention (\%)}} \\
\textit{Tire}, before: I-AUROC & 48.00 & 41.33 & 41.33 & 41.33 \\
\quad P-AP & 1.43 & 0.38 & 0.38 & 0.38 \\
\quad AUPRO & 61.71 & 9.07 & 9.07 & 9.07 \\
\textit{Tire}, after: I-AUROC & 93.24 & 97.43 & \textbf{97.84} & 94.85 \\
\quad P-AP & \textbf{61.16} & 57.41 & 57.89 & 55.86 \\
\quad AUPRO & 98.41 & \textbf{99.07} & 99.00 & 98.83 \\
Existing (9), after: I-AUROC & \textbf{93.95} & 89.90 & 83.10 & 89.97 \\
\quad P-AP & \textbf{66.32} & 55.01 & 33.65 & 54.75 \\
\quad AUPRO & \textbf{96.72} & 96.24 & 87.89 & 96.28 \\
Change vs.\ before: I-AUROC & 0.00 & $-0.11$ & $-6.91$ & $-0.04$ \\
\quad P-AP & 0.00 & $+0.24$ & $-21.12$ & $-0.02$ \\
\quad AUPRO & 0.00 & $+0.10$ & $-8.24$ & $+0.15$ \\
\midrule
\multicolumn{5}{@{}l}{\textit{(c) Alarms on \textit{tire} at the nominal 5\% threshold}$^\ddagger$} \\
False alarms / 25 normals & 0 & 0 & 0 & 0 \\
Detections / 87 anomalies & 53 & 62 & 64 & 63 \\
\bottomrule
\end{tabular*}
\RADtablenotes{AUPRO@30\%. RAD-V2 settings were selected on this development set; Dinomaly uses one seed and our fine-tuning settings (Appendix~\ref*{sec:onboarding-details}). Times: dedicated RTX 5090, excluding model loading and evaluation ($^\ast$3.41, 2,639, 528, and 272~s with loader start-up). $^\dagger$Scoring 29 validation normals, whose maximum sets the 5\% threshold. $^\ddagger$Normals and anomalies counted separately.}
\end{table}

A unified detector covers nine MVTec 3D-AD products (RGB only, 2,446 normal references). We add the tenth product, \textit{tire}, using 210 normal training images. RAD-V2 encodes these images and appends them to its memory; no parameters change. We compare three Dinomaly updates, namely retraining from scratch on all ten products with its official schedule (10,000 iterations) and fine-tuning the nine-product model for 1,000 iterations on \textit{tire} alone or on all products. Each detector scores the 29 \textit{tire} validation normals to set a 5\% alarm threshold (Table~\ref{tab:onboard}).

RAD-V2's target \mbox{P-AP} exceeds all three Dinomaly updates, by 3.27\% over the best one (fine-tuning on \textit{tire}), while all seven metrics on the nine existing products remain unchanged (Appendix~\ref*{sec:onboarding-details}). Dinomaly's fine-tuning on \textit{tire} reduces existing-product P-AP by 21.12\%, whereas retraining or fine-tuning on all products keeps the changes within 0.25\%. Even against these two, RAD-V2 leads existing-product \mbox{P-AP} by at least 11.31\%. On the same RTX 5090, RAD-V2's 2.99~s append is about $70\times$ faster than the faster fine-tuning and $700\times$ faster than full retraining. RAD-V2 thus improves target \mbox{P-AP} without the optimization cost of full retraining or the catastrophic forgetting of target-only fine-tuning.

These gains have two costs. Dinomaly remains ahead on \textit{tire} in \mbox{I-AUROC} (by up to 4.60\%), AUPRO, and recall at the 5\% threshold, and RAD-V2 stores an 11.92~GiB feature memory instead of 234~MiB of weights, but needs 1.0~GiB of GPU memory against 8.8~GiB. Retention is exact here because all 150 retrieved references belong to the query's own class (Appendix~\ref*{sec:onboarding-details}); when candidate sets span other classes or instances, appending references can shift existing scores (Proposition~\ref*{prop:switch}; Sec.~\ref{sec:cable-inspection}). The 5\% level is used because 29 normals cannot set a finite 1\% threshold (Appendix~\ref*{sec:calibration-details}).

\subsubsection{Cross-Instance Adaptation, Retention, and Calibration}
\label{sec:cable-inspection}
Memory updates expand normal coverage for an unseen instance, but can also shift score distributions on both target and source instances (Sec.~\ref{sec:memory-ops}) and require operating-point recalibration. Holding out each cable in CableInspect-AD~\cite{arodi2024cableinspect} tests cross-instance transfer, source retention, and normal-only calibration under chronological train--test separation, with Dinomaly as the trained reconstruction baseline under the same split and reference budgets (Table~\ref{tab:cable-deploy}).

\begin{table}[!htbp]
  \centering
\RADcompacttablestyle
  \caption{Adaptation on held-out CableInspect-AD cables.}
  \label{tab:cable-deploy}
  \setlength{\tabcolsep}{2.5pt}
  \begin{tabular*}{\columnwidth}{@{\extracolsep{\fill}}lcccc@{}}
    \toprule
    \multicolumn{1}{@{}c}{\multirow{2}{*}{\textbf{Method}}} & \multicolumn{1}{>{}c}{\cellcolor{radtablegray}\textbf{RAD-V2}} & \multicolumn{1}{c}{PC--} & \multicolumn{1}{c}{Enhanced}  & \multicolumn{1}{c}{Dinomaly} \\
     & \multicolumn{1}{>{}c}{\cellcolor{radtablegray}\RADvenue{Ours}} & \multicolumn{1}{c}{DINOv3$^\dagger$} & \multicolumn{1}{c}{PatchCore$^\ast$}  & \multicolumn{1}{c}{\RADvenue{CVPR 2025}} \\
    \midrule
    \multicolumn{5}{@{}l}{\emph{(a) Ranking and localization ($0\to20$ target references)}} \\
    Target AUROC $\uparrow$ & \cellcolor{radtablegray} \shortstack{88.44\\[-1pt]$\to$90.69} & \shortstack{72.05\\[-1pt]$\to$85.69} & \shortstack{80.23\\[-1pt]$\to$85.77} & \shortstack{\textbf{88.80}\\[-1pt]$\to$\textbf{91.81}} \\
    Source AUROC $\uparrow$ & \cellcolor{radtablegray} \shortstack{91.13\\[-1pt]$\to$91.19} & \shortstack{85.54\\[-1pt]$\to$85.66} & \shortstack{85.73\\[-1pt]$\to$85.96} & \shortstack{\textbf{91.83}\\[-1pt]$\to$\textbf{91.79}} \\
    Box-peak hit $\uparrow$ & \cellcolor{radtablegray} \shortstack{\textbf{72.53}\\[-1pt]$\to$\textbf{76.67}} & \shortstack{47.71\\[-1pt]$\to$69.79} & \shortstack{58.07\\[-1pt]$\to$64.15} & \shortstack{71.75\\[-1pt]$\to$73.55} \\
    AUPRO@5\% $\uparrow$ & \cellcolor{radtablegray} \shortstack{62.26\\[-1pt]$\to$66.02} & \shortstack{26.27\\[-1pt]$\to$52.30} & \shortstack{43.07\\[-1pt]$\to$47.61} & \shortstack{\textbf{63.49}\\[-1pt]$\to$\textbf{66.66}} \\
    P-AP $\uparrow$ & \cellcolor{radtablegray} \shortstack{\textbf{44.74}\\[-1pt]$\to$51.02} & \shortstack{31.45\\[-1pt]$\to$\textbf{51.21}} & \shortstack{43.07\\[-1pt]$\to$48.52} & \shortstack{34.81\\[-1pt]$\to$41.33} \\
    \midrule
    \multicolumn{5}{@{}l}{\emph{(b) Calibration (FPR $\downarrow$/recall $\uparrow$; nominal 1\%)}} \\
    Target cal., 0 & \cellcolor{radtablegray} 0.99/51.21 & 1.23/24.01 & 0.65/33.58 & 1.02/43.79 \\
    Target cal., 20 & \cellcolor{radtablegray} 1.41/53.56 & 1.22/39.08 & 0.54/36.82 & 0.68/48.48 \\
    Source cal., 0 & \cellcolor{radtablegray} 15.03/65.82 & 33.73/57.41 & 11.01/41.68 & 13.43/56.86 \\
    \midrule
    \multicolumn{5}{@{}l}{\emph{(c) Resource costs}} \\
    Memory (MiB) $\downarrow$ & \cellcolor{radtablegray} 1,102.85 & 3.67 & 55.12 & 0 \\
    Update, +20 (s) $\downarrow$ & \cellcolor{radtablegray} \textbf{0.88--0.91} & 1.03--1.08 & 5.12--5.16 & 2,190--2,211 \\
    Latency (ms) $\downarrow$ & \cellcolor{radtablegray} 84.1--85.6 & 51.8--52.8 & \textbf{39.9--41.1} & 56.8--57.7 \\
    \bottomrule
  \end{tabular*}
\RADtablenotes{PC: PatchCore ($^\dagger$DINOv3 adaptation~\cite{roth2022towards}; $^\ast$Enhanced-PatchCore~\cite{arodi2024cableinspect}). Panels (a)--(b) report metrics (\%) averaged equally across cables (five support seeds; Dinomaly: one run, seed~0). Arrows: 0$\to$20 target normals plus 100 sibling references. Pixel metrics: 612 expert-mask images, $256^2$ maps. Box-peak hit: share of anomalous images whose map maximum lies inside an expert box. Calibration: realized test FPR/recall at nominal 1\%, recalibrated per model. Cost ranges span cables on one RTX 5090 (batch-1 latency; \mbox{RAD-V2} append excludes model loading; Dinomaly retrains for 10,000 steps and holds 564.61~MiB of model state in place of a feature memory). Appendix~\ref*{sec:cable-transfer-protocol} gives protocols, standard deviations, and intermediate budgets.}
\end{table}

CableInspect-AD contains video frames of three cables recorded by one robot. We hold each cable out in turn, retain 50 normal references from each sibling cable, and add target normals. Evaluation uses 2,314 chronologically separated test images, with disjoint reference, calibration, and test images. Appendix~\ref*{sec:cable-visual-audit} evaluates the official within-cable folds.

\paragraph{Ranking and retention}
Adding 20 target references raises RAD-V2's target AUROC by 2.25\% and shifts source AUROC by +0.06\%; Dinomaly's source AUROC is similarly stable (91.83\% to 91.79\%). Since $K=150$ covers all 100--120 references, appended references can only lower or preserve RAD-V2's anomaly scores (Sec.~\ref{sec:conditioning}), changing AUROC across the 30 source-cable--seed pairs by $-0.27$\% to $+0.72$\%.

\paragraph{Cross-cable transfer, localization, and update cost}
At zero target references, RAD-V2 exceeds PatchCore--DINOv3, which uses the same four DINOv3 layers, by 16.39\% in target AUROC (88.44\% vs.\ 72.05\%), 24.82\% in box-peak hit, and 35.99\% in AUPRO@5\%, so the encoder alone does not explain its cross-cable transfer. With 20 target references, RAD-V2 exceeds Dinomaly by 9.69\% in \mbox{P-AP} (51.02\% vs.\ 41.33\%) and 3.12\% in box-peak hit while trailing by 0.64\% in AUPRO@5\% (primary localization metric) and 1.12\% in target AUROC; it also exceeds PatchCore--DINOv3 and Enhanced-PatchCore by 13.72\% and 18.41\% in AUPRO@5\%.

RAD-V2 appends 20 references in 0.88--0.91~s, over $2{,}400\times$ faster than retraining Dinomaly from scratch (36.5--36.9~min), achieving stronger \mbox{P-AP} and peak localization without optimization, at the cost of a larger memory and higher latency (84.1--85.6 vs.\ 56.8--57.7~ms/image).

\paragraph{Calibration and memory updates}
\label{sec:calibration}
At nominal 1\% FPR without target references, RAD-V2's source-calibrated FPR is 15.03\%; target-normal calibration reduces it to 0.99\%, with 51.21\% recall. After 20 references and recalibration, RAD-V2 reaches 1.41\%/53.56\% FPR/recall, compared with Dinomaly's 0.68\%/48.48\%. This zero-reference setting still uses 148--269 target calibration normals and thus differs from zero-target any-shot evaluation (Appendix~\ref*{sec:cable-normal-calibration}).

With the source threshold held fixed, adding target references reduces RAD-V2's FPR from 15.03\% to 2.89\% and its recall from 65.82\% to 55.17\%, so the operating threshold should be recalibrated after memory updates. Appendix~\ref*{sec:cable-retention} reports five-seed retention and fixed-threshold results.

\begingroup

\subsubsection{False-Positive Control at High Recall}
\label{sec:fpr-high-recall}
Threshold-averaged metrics such as AUROC can mask behavior in the high-recall tail of the score distribution, where industrial inspection must limit false alarms on normal samples and regions. We evaluate image- and pixel-level FPR at 95\% TPR on all 15 MVTec-AD and 12 VisA categories, using each target category's full normal reference pool (Table~\ref{tab:fpr-full}).

\begin{table}[!htbp]
\centering
\RADcompacttablestyle
\caption{False alarms and low-FPR localization with full target-category references.}
\label{tab:fpr-full}
\setlength{\tabcolsep}{2pt}
\begin{tabular*}{\columnwidth}{@{\extracolsep{\fill}}lcccccc@{}}
\toprule
\multicolumn{1}{@{}c}{\multirow{2}{*}{Method}} & \multicolumn{3}{c}{MVTec-AD} & \multicolumn{3}{c}{VisA} \\
\cmidrule(lr){2-4}\cmidrule(lr){5-7}
 & I95$\downarrow$ & P95$\downarrow$ & AUPIMO$\uparrow$ & I95$\downarrow$ & P95$\downarrow$ & AUPIMO$\uparrow$ \\
\midrule
\shortstack[l]{PatchCore~\cite{roth2022towards}\\[-1pt] \RADvenue{CVPR 2022}} & 5.06 & 6.73 & 74.29 & 20.16 & 6.38 & 55.76 \\
\shortstack[l]{AnomalyDINO~\cite{damm2025anomalydino}\\[-1pt] \RADvenue{WACV 2025}} & 3.51 & 9.76 & \textbf{75.36} & 11.08 & 14.01 & 60.36 \\
\shortstack[l]{SubspaceAD~\cite{lendering2026subspacead}\\[-1pt] \RADvenue{CVPR 2026}} & 5.19 & 8.24 & 63.61 & 7.98 & 6.13 & 56.61 \\

\rowcolor{radtablegray}[0pt][0pt]
RAD-V2 \RADvenue{Ours} & \textbf{3.50} & \textbf{6.63} & 69.89 & \textbf{7.50} & \textbf{3.73} & \textbf{61.31} \\
\bottomrule
\end{tabular*}
\RADtablenotes{All values are percentages; I95/P95 denote I-FPR95/P-FPR95. Methods use full target-category normal references and retain their native encoders and image scores. Pixel metrics share a common physical region and a $256\times256$ grid. Settings, metrics, and recall sensitivity are in Appendix~\ref*{sec:fpr-complete}.}
\end{table}

I-FPR95 and P-FPR95 are the smallest attainable rates at or above 95\% TPR on each category's test-set ROC, averaged equally across categories. AUPIMO~\cite{bertoldo2024aupimo} measures localization over normal-image pixel FPRs from $10^{-5}$ to $10^{-4}$.

Among the four methods in Table~\ref{tab:fpr-full}, RAD-V2 achieves the lowest I-FPR95 and P-FPR95 on both datasets. The margin is largest on VisA, where its I-FPR95 is 12.66\% below \mbox{PatchCore's} and 3.58\% below AnomalyDINO's and its P-FPR95 is 2.40\% below the next-best method, whereas the leading methods are nearly tied on MVTec-AD. RAD-V2 also achieves the highest VisA AUPIMO, whereas its MVTec-AD AUPIMO is below both AnomalyDINO's and PatchCore's.
\par\endgroup

\subsubsection{Storage and Computational Scaling}\label{sec:efficiency}
Expanding the normal memory improves coverage while increasing storage and search work. The 2D implementation stores patch tokens and a \texttt{[CLS]} token per selected layer, of which only the final-layer \texttt{[CLS]} token is used for retrieval. With four layers at $448\times448$, one reference takes 9.20~MiB in fp32 and 4.60~MiB in fp16, giving 32.6~GiB in fp32 for MVTec-AD (3,629 references). Storing features in fp16 halves this footprint to 16.3~GiB while changing all seven \mbox{MVTec-AD} metrics by less than 0.01\%, and coreset compression reduces the MVTec-AD memory to 0.37~GiB while retaining 73.86\% \mbox{P-AP}~\cite{zhang2026task}, still 4.56\% above trained Dinomaly (Appendix~\ref*{sec:sensitivity}).

With $P$ patches per image, $N$ stored references, and $K$ retrieved references, context-guided retrieval reduces per-query matching from $O(NP^2)$ to $O(N+KP^2)$ before spatial-window savings; reducing $K$ lowers query latency without altering or re-encoding the stored memory.

On a dedicated RTX 5090 (supplementary Table~\ref*{tab:server-costs}), the RGB-D scoring loop (encoding, patch scoring, and map projection) takes 46.66, 71.12, and 219.99~ms per image at $K=50$, $150$ (frozen, $\sim\!14$~images/s), and $600$, excluding memory construction, precomputed global retrieval, and input preparation, with $K=50$ already reaching 97.35\% \mbox{I-AUROC} on MVTec~\mbox{3D-AD}. On Real3D-AD (48 references), registration and geo/fpfh computation average 24.18~s per query and rendering plus scoring 11.65~s (30 CPU and four rendering workers); because registration scales linearly with $N$, the point-cloud pipeline currently targets offline inspection.

\subsection{Ablation and Design Analysis}
\label{sec:design-analysis}
\begin{table}[!t]
\centering
\RADcompacttablestyle
\caption{Component ablations on the development dataset of each input type (\%).}
\label{tab:component-ablation}
\setlength{\tabcolsep}{3pt}
\begin{tabular*}{\columnwidth}{@{\extracolsep{\fill}}lcc@{}}
\toprule
Variant & \multicolumn{2}{c@{}}{Metrics} \\
\midrule
\multicolumn{1}{@{}l}{\textit{(a) RGB, MVTec-AD, full references~\cite{zhang2026task}}} & P-AP & P-F1 \\
Single layer, retrieval & 70.3 & 66.2 \\
Single layer, retrieval, window & 71.1 & 66.8 \\
Multi-layer, no retrieval, no window & 74.0 & 70.0 \\
Multi-layer, retrieval & 75.0 & 70.8 \\
\rowcolor{radtablegray}
RAD-V2: multi-layer, retrieval, window & \textbf{75.6} & \textbf{71.3} \\
\midrule
\multicolumn{1}{@{}l}{\textit{(b) RGB-D, MVTec 3D-AD}} & I-AUROC & P-AP \\
RGB only & 93.88 & 65.81 \\
Surface normals only & 94.05 & 59.83 \\
RGB+normal, last layer only & 95.22 & 59.47 \\
RGB+normal, $K=10$ & 94.98 & 64.55 \\
RGB+normal, $\rho=0$ & 92.30 & 58.36 \\
RGB+normal, all positions & \textbf{97.35} & \textbf{71.63} \\
\rowcolor{radtablegray}
RAD-V2: RGB+normal, $K=150$, $\rho=1$ & 97.32 & 70.88 \\
\midrule
\multicolumn{1}{@{}l}{\textit{(c) Point clouds, Real3D-AD}} & O-AUROC & Point AP \\
Geometric distance (geo) & 82.61 & 38.55 \\
Local descriptors (fpfh) & 74.18 & 27.17 \\
mv, depth renderings & 69.78 & 36.67 \\
mv, no cropping & 83.20 & 50.45 \\
mv, 10-reference shortlist & 75.91 & 32.92 \\
\rowcolor{radtablegray}
RAD-V2: mv, normal renderings & \textbf{89.32} & \textbf{54.75} \\
\bottomrule
\end{tabular*}
\RADtablenotes{Unified memories without category labels. (a) is the conference ablation; ``retrieval'' is context-guided selection and ``window'' the spatial window. (b) uses four layers unless stated and removes the supporting plane; the final setting keeps it (97.51/71.87, Table~\ref{tab:rgbd}). (c) uses $K=3$ and $V=12$ views with cropping and registration to every reference; the final $V=20$ setting gives 90.00/55.32. Full studies: supplementary Tables~\ref*{tab:ablation}, \ref*{tab:rgbd-ablation-full}, and~\ref*{tab:pc-e4}.}
\end{table}

Table~\ref{tab:component-ablation} ablates each component on the development dataset of its input type. Multi-layer features contribute most, raising P-AP by 4.5\% over a single layer on MVTec-AD and by 11.41\% over the last layer alone on MVTec~\mbox{3D-AD}. Context-guided retrieval adds 1.0\% P-AP on \mbox{MVTec-AD} over matching against all references while cutting latency from 293.7 to 44.7~ms per image~\cite{zhang2026task}, whereas too small a retrieval cap ($K=10$) costs 6.33\% P-AP on MVTec 3D-AD. On MVTec 3D-AD, the spatial window must tolerate misalignment, since exact-position matching ($\rho=0$) lowers P-AP by 12.52\%, whereas $\rho=1$ and all-position matching differ by less than 1\%, consistent with the all-position search used in the few-shot protocols. Surface normals add 3.44\% I-AUROC and 5.07\% \mbox{P-AP} to RGB. For point clouds, rendering surface normals rather than depth raises O-AUROC by 19.54\%, cropping references to the observed region adds 6.12\%, and registering every reference rather than a 10-reference shortlist adds 13.41\%; each geometric step is needed for the frozen matching core to compare corresponding geometry.

With the same DINOv3-B encoder, RAD-V2 still exceeds \mbox{Dinomaly} in P-AP by 2.7\% on MVTec-AD and 6.0\% on \mbox{MVTec-AD2}~\cite{heckler2026mvtec} (supplementary Table~\ref*{tab:same_backbone}), so its lead does not come from the encoder alone. Across eight frozen \mbox{ViT-B} encoders, six keep MVTec-AD P-AP at or above 70.0\% (supplementary Table~\ref*{tab:encoder-compact}). Consistent with~\eqref{eq:conditioning-mean-gap} in Sec.~\ref{sec:conditioning}, candidate restriction helps when it filters mismatched candidates while retaining valid normal counterparts, as on \mbox{MVTec-AD}, whereas overly narrow caps ($K=10$, $\rho=0$, or a 10-reference point-cloud shortlist) exclude useful correspondences and degrade accuracy. Complete controls, ablations, and sweeps are in Appendices~\ref*{sec:ablation}, \ref*{sec:sensitivity}, and~\ref*{sec:rad3d-details}.

\section{Discussion and Conclusion}
\label{sec:synthesis}
\subsection{Discussion}
Across 2D, RGB-D, and point-cloud benchmarks, targeting normal coverage and local correspondence yields three consequences. First, comparing frozen multi-layer features without a bottleneck decoder avoids reconstruction's compression--amplification trade-off (Lemma~\ref{lem:amplification}), yielding higher \mbox{P-AP} and point AP than unified baselines across Tables~\ref{tab:muad_results}--\ref{tab:pc-transfer-main}, Fig.~\ref{fig:anyshot-performance}(b), and Table~\ref{tab:scaling}. Second, keeping normal evidence outside weights allows per-query scoring without a test pool and second-scale onboarding without parameter drift. Third, surface-normal grids extend the frozen 2D core to \mbox{RGB-D} and uncolored point clouds without 3D backbones or learned fusion, so the settings fixed on one dataset of each input type transfer unchanged to the others (Tables~\ref{tab:rgbd} and~\ref{tab:pc-transfer-main}).

\paragraph{Broader implications} Multi-class, few-shot, continual, and multimodal anomaly detection are usually treated as separate problems, each with its own trained decoder, 3D backbone, fusion module, or update rule. Our results point to a different route. With normality kept in an updatable memory rather than in trained weights, these settings become one problem governed by normal coverage and local correspondence, and progress depends less on another task-specific model than on what the memory stores and how queries are aligned to it. We hope this view encourages treating training as one design choice in anomaly detection rather than its default.

\paragraph{Limitations} Accuracy depends on normal coverage. With no target reference, RAD-V2 reaches 60.53\% \mbox{I-AUROC} on Eyecandies, below the zero-shot methods ZUMA and \mbox{MuSc-V2}, but five target normals bring it close to ZUMA and the full set places it 8.20\% above \mbox{MuSc-V2}, without retraining. Although RAD-V2 leads unified localization on all eight 2D and 3D benchmarks (Tables~\ref{tab:muad_results}--\ref{tab:pc-transfer-main}), its full-reference \mbox{I-AUROC} on VisA is 1.2\% below Dinomaly's, where it still leads every ranked pixel metric, and its target-only \mbox{P-AP} on VisA trails AnomalyDINO's at one and four references, a gap that reverses with full references. Storage grows with the memory (32.6~GiB for four-layer fp32 MVTec-AD), although fp16 halves it with under 0.01\% change in every metric and coreset compression reduces it to 0.37~GiB with \mbox{P-AP} still 4.56\% above Dinomaly's. Per-query registration confines the point-cloud pipeline to offline inspection, whereas 2D and \mbox{RGB-D} inputs need none. Memory updates can also shift score distributions, although mean AUROC on existing data changed by at most 0.06\% in our tests and recalibration needs only normal images (5.9~s in Table~\ref{tab:onboard}).

\subsection{Conclusion}
\label{sec:conclusion}
This paper asked whether task-specific training is necessary for any-shot multimodal 2D/3D anomaly detection. On the 2D, \mbox{RGB-D}, and point-cloud benchmarks evaluated, the answer is no from a single target reference to the full reference set, where, given the same normal references, RAD-V2 matches or exceeds the localization accuracy of the trained unified detectors compared. Under unified evaluation on the benchmarks of Tables~\ref{tab:muad_results}--\ref{tab:pc-transfer-main}, it achieves higher \mbox{P-AP} and point AP than these detectors, and it onboards a new product in seconds while leaving existing-product accuracy on MVTec 3D-AD unchanged. In RAD-V2, memory updates expand normal coverage without weight updates, context-guided retrieval and multi-layer nearest-patch scoring preserve local correspondence, and surface-normal maps and shared-view renderings bring RGB-D images and point clouds into the same frozen matching core. The primary bottleneck is normal coverage rather than training, as weaker zero-target results show. Compact memories that preserve normal coverage, faster geometric correspondence, and robust updates under contamination and drift remain open problems for future work.

\FloatBarrier


\begin{thebibliography}{10}
\providecommand{\url}[1]{#1}
\csname url@samestyle\endcsname
\providecommand{\newblock}{\relax}
\providecommand{\bibinfo}[2]{#2}
\providecommand{\BIBentrySTDinterwordspacing}{\spaceskip=0pt\relax}
\providecommand{\BIBentryALTinterwordstretchfactor}{4}
\providecommand{\BIBentryALTinterwordspacing}{\spaceskip=\fontdimen2\font plus
\BIBentryALTinterwordstretchfactor\fontdimen3\font minus
  \fontdimen4\font\relax}
\providecommand{\BIBforeignlanguage}[2]{{%
\expandafter\ifx\csname l@#1\endcsname\relax
\typeout{** WARNING: IEEEtran.bst: No hyphenation pattern has been}%
\typeout{** loaded for the language `#1'. Using the pattern for}%
\typeout{** the default language instead.}%
\else
\language=\csname l@#1\endcsname
\fi
#2}}
\providecommand{\BIBdecl}{\relax}
\BIBdecl

\bibitem{zhang2026task}
X.~Zhang, G.~Li, P.~Henderson, G.~Aragon-Camarasa, and Z.~Long, ``Is
  task-specific training necessary for anomaly detection?'' in \emph{Proc.
  ICML}, vol. 306.\hskip 1em plus 0.5em minus 0.4em\relax PMLR, 2026, pp.
  156\,406--156\,436.

\bibitem{liu2024ucad}
J.~Liu \emph{et~al.}, ``Unsupervised continual anomaly detection with
  contrastively-learned prompt,'' in \emph{Proc. AAAI}, vol.~38, no.~4, 2024,
  pp. 3639--3647.

\bibitem{guo2025dinomaly}
J.~Guo, S.~Lu, W.~Zhang, F.~Chen, H.~Li, and H.~Liao, ``Dinomaly: The less is
  more philosophy in multi-class unsupervised anomaly detection,'' in
  \emph{Proc. IEEE/CVF CVPR}, 2025, pp. 20\,405--20\,415.

\bibitem{you2022unified}
Z.~You \emph{et~al.}, ``A unified model for multi-class anomaly detection,'' in
  \emph{Proc. NeurIPS}, vol.~35, 2022, pp. 4571--4584.

\bibitem{damm2025anomalydino}
S.~Damm, M.~Laszkiewicz, J.~Lederer, and A.~Fischer, ``{AnomalyDINO}: Boosting
  patch-based few-shot anomaly detection with {DINOv2},'' in \emph{Proc.
  IEEE/CVF WACV}, 2025, pp. 1319--1329.

\bibitem{gu2025univad}
Z.~Gu, B.~Zhu, G.~Zhu, Y.~Chen, M.~Tang, and J.~Wang, ``{UniVAD}: A
  training-free unified model for few-shot visual anomaly detection,'' in
  \emph{Proc. IEEE/CVF CVPR}, 2025, pp. 15\,194--15\,203.

\bibitem{lin2025cif}
Y.~Lin \emph{et~al.}, ``Commonality in few: Few-shot multimodal anomaly
  detection via hypergraph-enhanced memory,'' in \emph{Proc. AAAI}, vol.~40,
  no.~9, 2026, pp. 7015--7023.

\bibitem{li2025muscv2}
X.~Li, F.~Xue, and Y.~Zhou, ``{MuSc-V2}: Zero-shot multimodal industrial
  anomaly classification and segmentation with mutual scoring of unlabeled
  samples,'' \emph{IEEE Trans. Pattern Anal. Mach. Intell.}, vol.~48, no.~9,
  pp. 10\,713--10\,727, 2026.

\bibitem{ma2026zuma}
Y.~Ma \emph{et~al.}, ``{ZUMA}: Training-free zero-shot unified multimodal
  anomaly detection,'' \emph{IEEE Trans. Pattern Anal. Mach. Intell.}, vol.~48,
  no.~6, pp. 6601--6614, 2026.

\bibitem{besl1992method}
P.~J. Besl and N.~D. McKay, ``A method for registration of {3-D} shapes,''
  \emph{IEEE Trans. Pattern Anal. Mach. Intell.}, vol.~14, no.~2, pp. 239--256,
  1992.

\bibitem{bergmann2022mvtec3d}
P.~Bergmann, X.~Jin, D.~Sattlegger, and C.~Steger, ``The {MVTec} {3D-AD}
  dataset for unsupervised {3D} anomaly detection and localization,'' in
  \emph{Proc. VISAPP}, 2022, pp. 202--213.

\bibitem{bonfiglioli2022eyecandies}
L.~Bonfiglioli, M.~Toschi, D.~Silvestri, N.~Fioraio, and D.~De~Gregorio, ``The
  {Eyecandies} dataset for unsupervised multimodal anomaly detection and
  localization,'' in \emph{Proc. ACCV}, 2023, pp. 459--475.

\bibitem{liu2023real3d}
J.~Liu \emph{et~al.}, ``{Real3D-AD}: A dataset of point cloud anomaly
  detection,'' in \emph{Proc. NeurIPS}, vol.~36, 2023, pp. 30\,402--30\,415.

\bibitem{li2024scalable}
W.~Li, X.~Xu, Y.~Gu, B.~Zheng, S.~Gao, and Y.~Wu, ``Towards scalable {3D}
  anomaly detection and localization: A benchmark via {3D} anomaly synthesis
  and a self-supervised learning network,'' in \emph{Proc. IEEE/CVF CVPR},
  2024, pp. 22\,207--22\,216.

\bibitem{simeoni2025dinov3}
O.~Sim{\'e}oni \emph{et~al.}, ``{DINOv3},'' \emph{Trans. Mach. Learn. Res.},
  2026.

\bibitem{costanzino2024multimodal}
A.~Costanzino, P.~Zama~Ramirez, G.~Lisanti, and L.~Di~Stefano, ``Multimodal
  industrial anomaly detection by crossmodal feature mapping,'' in \emph{Proc.
  IEEE/CVF CVPR}, 2024, pp. 17\,234--17\,243.

\bibitem{cheng2025mc3d}
J.~Cheng, C.~Gao, J.~Zhou, J.~Wen, T.~Dai, and J.~Wang, ``{MC3D-AD}: A unified
  geometry-aware reconstruction model for multi-category {3D} anomaly
  detection,'' in \emph{Proc. IJCAI}, 2025, pp. 837--845.

\bibitem{zhang2025diffusionad}
H.~Zhang, Z.~Wang, D.~Zeng, Z.~Wu, and Y.-G. Jiang, ``{DiffusionAD}:
  Norm-guided one-step denoising diffusion for anomaly detection,'' \emph{IEEE
  Trans. Pattern Anal. Mach. Intell.}, vol.~47, no.~8, pp. 7140--7152, 2025.

\bibitem{fengomiad}
Y.~Feng \emph{et~al.}, ``{OmiAD}: One-step adaptive masked diffusion model for
  multi-class anomaly detection via adversarial distillation,'' in \emph{Proc.
  ICML}, vol. 267.\hskip 1em plus 0.5em minus 0.4em\relax PMLR, 2025, pp.
  16\,604--16\,633.

\bibitem{roth2022towards}
K.~Roth, L.~Pemula, J.~Zepeda, B.~Sch{\"o}lkopf, T.~Brox, and P.~Gehler,
  ``Towards total recall in industrial anomaly detection,'' in \emph{Proc.
  IEEE/CVF CVPR}, 2022, pp. 14\,318--14\,328.

\bibitem{wang2025search}
Q.~Wang \emph{et~al.}, ``Search is all you need for few-shot anomaly
  detection,'' \emph{arXiv preprint arXiv:2504.11895}, 2025.

\bibitem{lendering2026subspacead}
C.~Lendering, E.~Akdag, and E.~Bondarev, ``{SubspaceAD}: Training-free few-shot
  anomaly detection via subspace modeling,'' in \emph{Proc. IEEE/CVF CVPR},
  2026, pp. 28\,557--28\,566.

\bibitem{yao2024resad}
X.~Yao, Z.~Chen, C.~Gao, G.~Zhai, and C.~Zhang, ``{ResAD}: A simple framework
  for class generalizable anomaly detection,'' in \emph{Proc. NeurIPS},
  vol.~37, 2024, pp. 125\,287--125\,311.

\bibitem{jeong2023winclip}
J.~Jeong, Y.~Zou, T.~Kim, D.~Zhang, A.~Ravichandran, and O.~Dabeer,
  ``{WinCLIP}: Zero-/few-shot anomaly classification and segmentation,'' in
  \emph{Proc. IEEE/CVF CVPR}, 2023, pp. 19\,606--19\,616.

\bibitem{li2024musc}
X.~Li, Z.~Huang, F.~Xue, and Y.~Zhou, ``{MuSc}: Zero-shot industrial anomaly
  classification and segmentation with mutual scoring of the unlabeled
  images,'' in \emph{Proc. ICLR}, 2024.

\bibitem{horwitz2023back}
E.~Horwitz and Y.~Hoshen, ``Back to the feature: Classical {3D} features are
  (almost) all you need for {3D} anomaly detection,'' in \emph{Proc. IEEE/CVF
  CVPRW}, 2023, pp. 2968--2977.

\bibitem{chu2023shape}
Y.-M. Chu, C.~Liu, T.-I. Hsieh, H.-T. Chen, and T.-L. Liu, ``Shape-guided
  dual-memory learning for {3D} anomaly detection,'' in \emph{Proc. ICML}, vol.
  202.\hskip 1em plus 0.5em minus 0.4em\relax PMLR, 2023, pp. 6185--6194.

\bibitem{wang2023multimodal}
Y.~Wang, J.~Peng, J.~Zhang, R.~Yi, Y.~Wang, and C.~Wang, ``Multimodal
  industrial anomaly detection via hybrid fusion,'' in \emph{Proc. IEEE/CVF
  CVPR}, 2023, pp. 8032--8041.

\bibitem{wang2025m3dmnr}
C.~Wang \emph{et~al.}, ``{M3DM-NR}: {RGB-3D} noisy-resistant industrial anomaly
  detection via multimodal denoising,'' \emph{IEEE Trans. Pattern Anal. Mach.
  Intell.}, vol.~47, no.~11, pp. 9981--9993, 2025.

\bibitem{zhao2026cpmad}
Y.~Zhao, X.~Zhang, H.~Lu, and L.~Zhang, ``Complementary prototype mapping for
  efficient multimodal anomaly detection,'' in \emph{Proc. IEEE/CVF CVPR},
  2026, pp. 14\,178--14\,187.

\bibitem{cao2024complementary}
Y.~Cao, X.~Xu, and W.~Shen, ``Complementary pseudo multimodal feature for point
  cloud anomaly detection,'' \emph{Pattern Recognit.}, vol. 156, p. 110761,
  2024.

\bibitem{zhao2026unimmad}
Y.~Zhao \emph{et~al.}, ``{UniMMAD}: Unified multi-modal and multi-class anomaly
  detection via {MoE}-driven feature decompression,'' in \emph{Proc. IEEE/CVF
  CVPR}, 2026, pp. 28\,502--28\,511.

\bibitem{long2026ucfb}
K.~Long, L.~Ma, L.~Liu, and G.~Xie, ``Understanding and overcoming cross-modal
  fusion bias in multimodal anomaly detection from a {Fisher} information
  perspective,'' in \emph{Proc. ACM Multimedia}, 2026, pp. 7060--7069.

\bibitem{guo2025dinomaly2}
J.~Guo \emph{et~al.}, ``{Dinomaly2}: A unified framework for unsupervised image
  anomaly detection,'' \emph{arXiv preprint arXiv:2510.17611}, 2025.

\bibitem{zia2026learning}
A.~Zia \emph{et~al.}, ``Learning topology-aware representations via test-time
  adaptation for anomaly segmentation,'' \emph{IEEE Trans. Pattern Anal. Mach.
  Intell.}, vol.~48, no.~10, pp. 13\,585--13\,601, 2026.

\bibitem{zhang2023exploring}
J.~Zhang \emph{et~al.}, ``Exploring plain {ViT} features for multi-class
  unsupervised visual anomaly detection,'' \emph{Comput. Vis. Image Underst.},
  vol. 253, p. 104308, 2025.

\bibitem{park2023self}
N.~Park, W.~Kim, B.~Heo, T.~Kim, and S.~Yun, ``What do self-supervised vision
  transformers learn?'' in \emph{Proc. ICLR}, 2023.

\bibitem{rusu2009fast}
R.~B. Rusu, N.~Blodow, and M.~Beetz, ``Fast point feature histograms ({FPFH})
  for {3D} registration,'' in \emph{Proc. IEEE ICRA}, 2009, pp. 3212--3217.

\bibitem{chen1992object}
Y.~Chen and G.~Medioni, ``Object modelling by registration of multiple range
  images,'' \emph{Image Vis. Comput.}, vol.~10, no.~3, pp. 145--155, 1992.

\bibitem{deng2022anomaly}
H.~Deng and X.~Li, ``Anomaly detection via reverse distillation from one-class
  embedding,'' in \emph{Proc. IEEE/CVF CVPR}, 2022, pp. 9737--9746.

\bibitem{liu2023simplenet}
Z.~Liu, Y.~Zhou, Y.~Xu, and Z.~Wang, ``{SimpleNet}: A simple network for image
  anomaly detection and localization,'' in \emph{Proc. IEEE/CVF CVPR}, 2023,
  pp. 20\,402--20\,411.

\bibitem{zhang2023destseg}
X.~Zhang, S.~Li, X.~Li, P.~Huang, J.~Shan, and T.~Chen, ``{DeSTSeg}:
  Segmentation guided denoising student-teacher for anomaly detection,'' in
  \emph{Proc. IEEE/CVF CVPR}, 2023, pp. 3914--3923.

\bibitem{strater2024generalad}
L.~P.~J. Str{\"a}ter, M.~Salehi, E.~Gavves, C.~G.~M. Snoek, and Y.~M. Asano,
  ``{GeneralAD}: Anomaly detection across domains by attending to distorted
  features,'' in \emph{Proc. ECCV}, 2024, pp. 448--465.

\bibitem{he2024diffusion}
H.~He \emph{et~al.}, ``A diffusion-based framework for multi-class anomaly
  detection,'' in \emph{Proc. AAAI}, vol.~38, no.~8, 2024, pp. 8472--8480.

\bibitem{he2024mambaad}
H.~He \emph{et~al.}, ``{MambaAD}: Exploring state space models for multi-class
  unsupervised anomaly detection,'' in \emph{Proc. NeurIPS}, vol.~37, 2024, pp.
  71\,162--71\,187.

\bibitem{bergmann2019mvtec}
P.~Bergmann, M.~Fauser, D.~Sattlegger, and C.~Steger, ``{MVTec AD} -- {A}
  comprehensive real-world dataset for unsupervised anomaly detection,'' in
  \emph{Proc. IEEE/CVF CVPR}, 2019, pp. 9592--9600.

\bibitem{zou2022spot}
Y.~Zou, J.~Jeong, L.~Pemula, D.~Zhang, and O.~Dabeer, ``Spot-the-difference
  self-supervised pre-training for anomaly detection and segmentation,'' in
  \emph{Proc. ECCV}, 2022, pp. 392--408.

\bibitem{wang2024real}
C.~Wang \emph{et~al.}, ``{Real-IAD}: A real-world multi-view dataset for
  benchmarking versatile industrial anomaly detection,'' in \emph{Proc.
  IEEE/CVF CVPR}, 2024, pp. 22\,883--22\,892.

\bibitem{li2025mulsen}
W.~Li \emph{et~al.}, ``Multi-sensor object anomaly detection: Unifying
  appearance, geometry, and internal properties,'' in \emph{Proc. IEEE/CVF
  CVPR}, 2025, pp. 9984--9993.

\bibitem{mchard20253d}
P.~McHard, F.~P. Audonnet, O.~Summerell, S.~Andraos, P.~Henderson, and
  G.~Aragon-Camarasa, ``{3D-ADAM}: A dataset for {3D} anomaly detection in
  additive manufacturing,'' \emph{arXiv preprint arXiv:2507.07838}, 2025.

\bibitem{lvone}
W.~Lv, Q.~Su, and W.~Xu, ``One-for-all few-shot anomaly detection via
  instance-induced prompt learning,'' in \emph{Proc. ICLR}, 2025.

\bibitem{cohen2020sub}
N.~Cohen and Y.~Hoshen, ``Sub-image anomaly detection with deep pyramid
  correspondences,'' \emph{arXiv preprint arXiv:2005.02357}, 2020.

\bibitem{li2024promptad}
X.~Li \emph{et~al.}, ``{PromptAD}: Learning prompts with only normal samples
  for few-shot anomaly detection,'' in \emph{Proc. IEEE/CVF CVPR}, 2024, pp.
  16\,838--16\,848.

\bibitem{radford2021learning}
A.~Radford \emph{et~al.}, ``Learning transferable visual models from natural
  language supervision,'' in \emph{Proc. ICML}, vol. 139.\hskip 1em plus 0.5em
  minus 0.4em\relax PMLR, 2021, pp. 8748--8763.

\bibitem{arodi2024cableinspect}
A.~Arodi \emph{et~al.}, ``{CableInspect-AD}: An expert-annotated anomaly
  detection dataset,'' in \emph{Proc. NeurIPS}, vol.~37, 2024, pp.
  64\,703--64\,716.

\bibitem{bertoldo2024aupimo}
J.~P.~C. Bertoldo, D.~Ameln, A.~Vaidya, and S.~Ak{\c{c}}ay, ``{AUPIMO}:
  Redefining anomaly localization benchmarks with high speed and low
  tolerance,'' in \emph{Proc. BMVC}, 2024.

\bibitem{heckler2026mvtec}
L.~Heckler-Kram, J.-H. Neudeck, U.~Scheler, R.~K{\"o}nig, and C.~Steger, ``The
  {MVTec AD 2} dataset: Advanced scenarios for unsupervised anomaly
  detection,'' \emph{Int. J. Comput. Vis.}, vol. 134, no.~4, p. 175, 2026.

\end{thebibliography}
\end{document}


\bstctlcite{RAD:BSTcontrol}
\raggedbottom
\makeatletter
\setlength{\@fptop}{0pt}
\makeatother
\pagenumbering{arabic}
\renewcommand{\thepage}{S\arabic{page}}
\renewcommand{\theequation}{S\arabic{equation}}
\renewcommand{\theHequation}{supplement.\arabic{equation}}
\begin{center}
{\Large\bfseries Supplementary Material\par}
\medskip
{\large \parbox[t]{0.58\textwidth}{\centering\papertitle}\par}
\medskip
\paperauthors{\textit}
\end{center}
\noindent This document accompanies the main manuscript. Appendix sections are labeled A--H; figures and tables retain the A prefix, and equations use the S prefix. References to Roman-numeral tables and to unprefixed sections, figures, equations, and lemmas point to the main manuscript. Bibliographic references are numbered independently within this supplement.

\appendices

\setcounter{figure}{0}
\setcounter{table}{0}
\renewcommand{\thefigure}{A\arabic{figure}}
\renewcommand{\thetable}{A\arabic{table}}
\renewcommand{\theHfigure}{appendix.\arabic{figure}}
\renewcommand{\theHtable}{appendix.\arabic{table}}

\section*{Appendix Overview}
This supplement has eight appendices. Appendix~A gives implementation details, protocols, and extended related work. Appendices~B and~C prove the reconstruction and retrieval results of Sec.~\ref*{sec:foundations}. Appendix~D collects additional 2D results, including few-shot and data-scaling details, the RGB-only 3D-ADAM comparison, ablations, sensitivity and memory accounting, and onboarding. Appendix~E details the held-out cables, Appendix~F the \mbox{RGB-D} and point-cloud experiments, Appendix~G normal-only calibration and false-positive control at high recall, and Appendix~H the fixed-auxiliary any-shot results.

\section{Implementation, Protocols, and Extended Related Work}
\label{sec:id}
\subsection{Implementation, Benchmarks, and Hardware}
\label{sec:2d-evaluation-details}
\paragraph{Encoder, matching, and image readout}
RAD-V2 uses a frozen DINOv3~\cite{simeoni2025dinov3} ViT-B/16 encoder. Inputs are resized to $512^2$ and center-cropped to $448^2$, giving $28\times28$ patches per layer. Layer scores are fused uniformly over $\mathcal{L}=\{4,7,10,12\}$ in the full-reference, onboarding, CableInspect-AD, and 3D evaluations and in the conference few-shot results (Table~\ref{tab:mvtec_only}; main-text Fig.~\ref*{fig:anyshot-performance}(a)), and over $\{7,10,12\}$ in the target-only, equal-budget pooled, and fixed-auxiliary 2D protocols (Table~\ref{tab:protocol-configurations}). Global reference selection uses the final-layer \texttt{[CLS]} token for image and \mbox{RGB-D} inputs (registration fitness for point clouds). The full-reference 2D benchmarks follow~\cite{zhang2026task}, with $(K,\rho)=(150,1)$ on MVTec-AD, $(900,2)$ on VisA, and $(900,0)$ on Real-IAD; Table~\ref{tab:mvtec_sensitivity} reports the MVTec-AD sensitivity, and $K=48$ with $\rho=1$ is used only on 3D-ADAM (Appendix~\ref{sec:adam}). Patch maps are bilinearly upsampled and smoothed with a $5\times5$ Gaussian kernel ($\sigma=1$, zero padding), and the image score is the mean of the top 1\% of pixels. Each of these steps is monotone and non-expansive in the sup norm (Appendix~\ref{sec:proof-deployed}). As a single protocol-matched exception, row~$^\S$ of Table~\ref*{tab:rgbd}(a) uses full-frame $512^2$ inputs, RGB+normal retrieval ($K=150/800$, $\rho=2$), and maximum-pixel readout, keeping uniform layer fusion, $5\times 5$ smoothing, and equal-mean fusion (Appendix~\ref{sec:rgbd-baselines}).

\begin{table}[!htbp]
\centering
\RADcompacttablestyle
\caption{Reference access and RAD-V2 configurations in the main evaluation protocols.}
\label{tab:protocol-configurations}
\setlength{\tabcolsep}{3pt}
\begin{tabular}{@{}>{\raggedright\arraybackslash}p{0.19\textwidth}>{\raggedright\arraybackslash}p{0.28\textwidth}>{\raggedright\arraybackslash}p{0.24\textwidth}>{\raggedright\arraybackslash}p{0.23\textwidth}@{}}
\toprule
Evaluation & Reference access & Layers and matching & Configuration source \\
\midrule
2D full-reference unified & All normal training references pooled across categories; no query-label routing. & $\mathcal L_4$; MVTec $K=150,\rho=1$; VisA $K=900,\rho=2$; Real-IAD $K=900,\rho=0$. & Conference settings~\cite{zhang2026task}; sensitivity in Table~\ref{tab:mvtec_sensitivity}. \\
2D target-only ($b=1,4$) & $b$ target-category references; query category selects the memory. & $\mathcal L_3$; all patch positions ($N=b<K$, all retained). & Three-layer protocol, distinct from Fig.~\ref*{fig:anyshot-performance}(a). \\
2D equal-budget pooled ($b=1,4$) & $b$ references/category; no query-label routing. & $\mathcal L_3$; all positions ($N=15b$ MVTec, $12b$ VisA; all retained). & Three-layer protocol with fixed support IDs. \\
2D fixed auxiliary ($b=0\text{--}16$) & Fixed other-category memory plus $b$ target references; no query-label routing. & $\mathcal L_3$; all positions; MVTec $K=150$, VisA $K=900$. & Nested target references; Fig.~\ref*{fig:anyshot-performance}(b). \\
RGB-D full / fixed auxiliary & Pooled normals; fixed auxiliary + $b=0,1,5$ on Eyecandies; RGB selects shared refs. & $\mathcal L_4$; $K=150$, $\rho=1$; supporting plane kept; raw modality mean. & Selected on MVTec 3D-AD, frozen for Eyecandies (row~$^\S$ of Table~\ref*{tab:rgbd}(a) differs; Appendix~\ref{sec:rgbd-baselines}). \\
Point clouds full / fixed aux. & Pooled shapes; fixed auxiliary + $b=0,1,2$ on A.-ShapeNet; registration ranks refs. & $\mathcal L_4$; $K=3$, $\rho=1$; $V=20$ shared-view normal renderings (default). & Selected on Real3D-AD, frozen for A.-ShapeNet and MulSen-AD. \\
\bottomrule
\end{tabular}
\RADtablenotes{$\mathcal L_3=\{7,10,12\}$ and $\mathcal L_4=\{4,7,10,12\}$ (1-indexed layers, uniform fusion); $K$ caps references at $\min(K,N)$; $\rho=0$ matches the same position only.}
\end{table}

\paragraph{Benchmarks, metrics, and hardware}
The 2D benchmarks are MVTec-AD~\cite{bergmann2019mvtec} (15 categories), VisA~\cite{zou2022spot} (12 categories), Real-IAD~\cite{wang2024real} (30 multi-view categories), and RGB-only 3D-ADAM (Appendix~\ref{sec:adam}). The RGB-D benchmarks are MVTec 3D-AD~\cite{bergmann2022mvtec3d} and Eyecandies~\cite{bonfiglioli2022eyecandies}, and the point-cloud benchmarks are Real3D-AD~\cite{liu2023real3d}, Anomaly-ShapeNet~\cite{li2024scalable}, and MulSen-AD~\cite{li2025mulsen}. Following~\cite{he2024mambaad,he2024diffusion,fengomiad,guo2025dinomaly}, we report I-AUROC, I-AP, I-F1, P-AUROC, P-AP, P-F1, and AUPRO on a 0--100 scale, with AUPRO@30\% unless noted and gains as absolute differences. The full-reference 2D benchmarks, the 3D baseline reproductions, the point-cloud accuracy and timing runs, and all onboarding timings of Dinomaly and RAD-V2 ran on one NVIDIA RTX~5090 (32~GiB), with deterministic CUDA kernels for the 2D benchmarks; Appendix~\ref{sec:power-grid-implementation} gives the CableInspect-AD setup. The \mbox{RAD-V2} RGB-D ablations and the point-cloud shortlist study ran on an Apple M5~Max (PyTorch MPS), with Open3D point-cloud registration on the CPU. In~\cite{zhang2026task}, top-$K$ retrieval reduced latency from 293.7 to 44.7~ms per image (coreset compression in Appendix~\ref{sec:sensitivity}). Table~\ref{tab:server-costs} gives stage timings of the present implementation.

\subsection{Training-Free Comparison Protocols}
\label{sec:native-protocol-details}
\paragraph{Unified full-reference baselines}
The pooled-memory PatchCore and AnomalyDINO rows of Table~\ref*{tab:muad_results} use all 3,629 \mbox{MVTec-AD}, 8,659 VisA, and 36,465 Real-IAD normal images in category-agnostic memories and are evaluated on 1,725, 2,162, and 114,585 test images, respectively. We report unweighted category means from seed~1 in fp32, with AUPRO@30\%. PatchCore keeps its official WRN50-2 configuration, with layers 2 and 3, 1,024-dimensional embeddings, $3\times3$ aggregation, a 10\% coreset, and its native resize to 256 with a $224^2$ center crop for maps and masks, so its pixel metrics are not ranked against the common-$256^2$ results. AnomalyDINO keeps DINOv2-S/14 at 672~pixels with eight rotations, and its maps are aligned to RAD-V2's $256^2$ evaluation region. On Real-IAD, both methods use fp32 IVF-Flat search with eight probed lists and one nearest neighbor, over 2,858,856 coreset vectors for PatchCore and the full memory for AnomalyDINO.

\paragraph{Other reference-access protocols}
Table~\ref{tab:other-reference-pap} separates three further access settings on shared support and query identities and the common $256^2$ evaluation region, namely text prompts only (WinCLIP, run through Anomalib), target-only references (AnomalyDINO and SubspaceAD), and equal-budget pooled references (VisionAD). Each method keeps its native encoder and preprocessing. These settings differ from the fixed-auxiliary comparison of Table~\ref{tab:native-fewshot}. Under its own transductive test-pool protocol, MuSc~\cite{li2024musc} obtains 67.71\% P-AP on MVTec-AD and 47.55\% on VisA on the same $256^2$ frame.

\begin{table}[!htbp]
\centering
\RADcompacttablestyle
\caption{Common-frame P-AP (\%) under text-only, target-only, and equal-budget pooled reference access.}
\label{tab:other-reference-pap}

\setlength{\tabcolsep}{4pt}

\begin{tabular*}{\textwidth}{@{\extracolsep{\fill}}lcccccc@{}}
\toprule
\multicolumn{1}{@{}c}{\multirow{2}{*}{Method}} & \multicolumn{3}{c}{MVTec-AD $\uparrow$} & \multicolumn{3}{c}{VisA $\uparrow$} \\
\cmidrule(lr){2-4}\cmidrule(l){5-7}
 & 0 ref. & 1 ref. & 4 refs. & 0 ref. & 1 ref. & 4 refs. \\
\midrule
\multicolumn{7}{@{}l}{\textit{Text prompts; no normal references}} \\
WinCLIP~\cite{jeong2023winclip} \RADvenue{CVPR 2023} & 20.08 & n/a & n/a & 6.26 & n/a & n/a \\
\midrule
\multicolumn{7}{@{}l}{\textit{Target-only; category-conditioned evaluation}} \\
AnomalyDINO~\cite{damm2025anomalydino} \RADvenue{WACV 2025} & n/a & 60.64 & 63.10 & n/a & \textbf{44.38} & \textbf{49.86} \\
SubspaceAD~\cite{lendering2026subspacead} \RADvenue{CVPR 2026} & n/a & 62.54 & 64.32 & n/a & 42.54 & 48.30 \\

\noalign{\begingroup\color{radtablegray}\hrule height \dimexpr\ht\csname @arstrutbox\endcsname+\dp\csname @arstrutbox\endcsname\relax width \textwidth\endgroup\vskip-\dimexpr\ht\csname @arstrutbox\endcsname+\dp\csname @arstrutbox\endcsname\relax}
RAD-V2 (Ours; target-only) & n/a & \textbf{64.33} & \textbf{68.83} & n/a & 39.27 & 49.14 \\
\midrule
\multicolumn{7}{@{}l}{\textit{Unified; the stated budget applies to every category}} \\
VisionAD~\cite{wang2025search} \RADvenue{arXiv 2025} & n/a & 61.51 & 63.62 & n/a & \textbf{43.73} & 47.96 \\

\noalign{\begingroup\color{radtablegray}\hrule height \dimexpr\ht\csname @arstrutbox\endcsname+\dp\csname @arstrutbox\endcsname\relax width \textwidth\endgroup\vskip-\dimexpr\ht\csname @arstrutbox\endcsname+\dp\csname @arstrutbox\endcsname\relax}
RAD-V2 (Ours; pooled) & n/a & \textbf{63.38} & \textbf{68.20} & n/a & 40.34 & \textbf{50.74} \\
\bottomrule
\end{tabular*}
\RADtablenotes{Unweighted category means on the common $256^2$ grid with shared support IDs (15 MVTec-AD and 12 VisA classes; 1,725 and 2,162 queries; independent of Fig.~\ref*{fig:anyshot-performance}(a)). RAD-V2 uses layers 7/10/12 without a spatial window ($N<K$, so all references are retained); baselines keep their native encoders and resolutions. Fixed-auxiliary results are reported separately, with image-level metrics, in Table~\ref{tab:native-fewshot}.}
\end{table}

\subsection{Extended Related Work}
\label{sec:rw}
This subsection extends Sec.~\ref*{sec:related}.

\paragraph{Unsupervised and multi-class detection}
Early detectors reconstruct pixels with auto-encoders, variational auto-encoders, or adversarial networks~\cite{zavrtanik2021reconstruction,hou2021divide,liu2020towards,akcay2018ganomaly,yan2021learning}, synthesize pseudo-anomalies~\cite{li2021cutpaste,zavrtanik2021draem,zhang2023destseg,liu2023simplenet}, or distill teacher features~\cite{bergmann2020uninformed,salehi2021multiresolution,deng2022anomaly}, and diffusion methods denoise corrupted inputs~\cite{wyatt2022anoddpm,mousakhan2024anomaly,zhang2023unsupervised,zhang2025diffusionad}. Multi-class detectors share one model across categories through feature reconstruction (UniAD~\cite{you2022unified}, HVQ-Trans~\cite{lu2023hierarchical}, MambaAD~\cite{he2024mambaad}, Dinomaly~\cite{guo2025dinomaly}), reverse distillation (UniNet~\cite{wei2025uninet}), diffusion (DiAD~\cite{he2024diffusion}, OmiAD~\cite{fengomiad}), or learned memories (CRAD~\cite{lee2024continuous}, OMAC~\cite{tan2024unsupervised}, ResAD and ResAD++~\cite{yao2024resad,yao2025resadpp}). Continual extensions update parameters or prompts as categories arrive~\cite{liu2024ucad,tang2024iuf}, and classical memory methods model patch densities or coresets~\cite{defard2021padim,roth2022towards,bae2023pni,hyun2024reconpatch}.

\paragraph{Few-shot, multimodal, and calibration work}
Few-shot detectors range from prompt tuning (IIPAD~\cite{lvone}, PromptAD~\cite{li2024promptad}) to training-free matching (WinCLIP and WinCLIP+~\cite{jeong2023winclip}, AnomalyDINO~\cite{damm2025anomalydino}, SubspaceAD~\cite{lendering2026subspacead}, UniVAD~\cite{gu2025univad}, VisionAD~\cite{wang2025search}) and transductive scoring of a test pool (MuSc~\cite{li2024musc}). RGB-D and point-cloud methods model geometry, alone or with RGB, through memories, fusion, or reconstruction (BTF~\cite{horwitz2023back}, Shape-Guided~\cite{chu2023shape}, M3DM and M3DM-NR~\cite{wang2023multimodal,wang2025m3dmnr}, CFM~\cite{costanzino2024multimodal}, CPMAD~\cite{zhao2026cpmad}, UniMMAD~\cite{zhao2026unimmad}, CFM+UCFB~\cite{long2026ucfb}, Reg3D-AD~\cite{liu2023real3d}, CPMF~\cite{cao2024complementary}, MC3D-AD~\cite{cheng2025mc3d}, Dinomaly2~\cite{guo2025dinomaly2}, MuSc-V2~\cite{li2025muscv2}, ZUMA~\cite{ma2026zuma}, and TopoTTA~\cite{zia2026learning}). Coresets~\cite{roth2022towards,zhang2026task} reduce storage at some cost in coverage, whereas top-$K$ screening reduces query cost without reducing storage (Sec.~\ref*{sec:efficiency}). Field benchmarks such as CableInspect-AD~\cite{arodi2024cableinspect} motivate normal-only split-conformal calibration~\cite{bates2023testing}; Remark~\ref{rem:calibration} states its exchangeability requirement, which video dependence can violate.

\FloatBarrier
\section{Proofs of Fidelity--Stability Analysis}
\label{sec:proof}

We collect here the detailed derivations underlying the discussion in
Sec.~\ref*{sec:theory}. Throughout, all vector spaces are equipped with
the standard Euclidean inner product. We write $\|\cdot\|$ for the
Euclidean norm of vectors and $\|\cdot\|_{\mathrm{op}}$ for the
associated operator norm of linear maps (i.e., the spectral norm of a
matrix). For a linear map $L$, we define
$\sigma_{\max}(L) := \|L\|_{\mathrm{op}} = \max_{\|x\|=1}\|Lx\|$ and
$\sigma_{\min}(L) := \min_{\|x\|=1}\|Lx\|$ under this Euclidean geometry;
when the codomain dimension is at least the domain dimension, these coincide
with the largest and smallest singular values of $L$, while
$\sigma_{\min}(L)=0$ whenever $L$ has a nontrivial kernel.

\paragraph{Standing assumptions}
Let $\mathcal{D}^{\mathrm{patch}}_{\mathrm{norm}}$ be the anomaly-free training
patches and $\Phi$ the frozen encoder. The decoder parameters minimize
$\sum_{n\in\mathcal{D}^{\mathrm{patch}}_{\mathrm{norm}}}
\ell_{\mathrm{rec}}(\Phi(n),\Psi_\theta(B(\Phi(n))))$.
The trained reconstruction map in feature space is
\begin{equation}
    R(z) \;\triangleq\; \Psi_{\theta^*}(B(z)), \qquad z \in \mathbb{R}^D,
\end{equation}
where $B:\mathbb{R}^D\to\mathbb{R}^d$ is the bottleneck and
$\Psi_{\theta^*}:\mathbb{R}^d\to\mathbb{R}^D$ is the decoder at the
trained parameters. We apply $R$ only to encoder features $z=\Phi(n)$ of
patches $n$ during training and evaluation, abbreviating $R(\Phi(n))$ as $R(n)$.

We suppress the trained parameters $\theta^*$ and write $\Psi := \Psi_{\theta^*}$,
giving the shorthand $R = \Psi \circ B$ used in Sec.~\ref*{sec:theory}.

We assume that $B$ and $\Psi$ are differentiable near the normal feature
manifold, so $R = \Psi\circ B$ is differentiable and all Jacobians are
well-defined there. Piecewise-linear architectures such as ReLU networks
are differentiable almost everywhere; the analysis is restricted to
points on the normal manifold at which the required derivatives exist.

For an anomaly-free patch $n\in\mathcal{D}^{\mathrm{patch}}_{\mathrm{norm}}$,
recall that $\mathcal{V}_n\subset\mathbb{R}^D$ denotes a nonzero subspace of
benign feature variations around $\Phi(n)$. We view
$\mathcal{V}_n$ as a local linearization (tangent subspace) of the
normal feature manifold at $\Phi(n)$; it is
finite-dimensional, and in typical constructions its dimension is at
most $d$ so the bottleneck can embed it without collapsing all directions.

\paragraph{Reconstruction error}
The reconstruction map in feature space is
$R(z) = \Psi(B(z))$, and for a patch $n$ we denote
$R(n) = R(\Phi(n))$. For each anomaly-free patch
$n\in\mathcal{D}^{\mathrm{patch}}_{\mathrm{norm}}$, we define the
\emph{reconstruction error} in feature space (Sec.~\ref*{sec:theory}) as
\begin{equation}
    \varepsilon_{\mathrm{approx}}(n)
    \;\triangleq\;
    R(\Phi(n)) - \Phi(n),
\end{equation}
so that
\begin{equation}
    R(\Phi(n)) = \Phi(n) + \varepsilon_{\mathrm{approx}}(n),
    \qquad n \in \mathcal{D}_{\mathrm{norm}}^{\mathrm{patch}}.
\end{equation}
We call
\begin{equation}
    g(n)\;\triangleq\;\big\|\varepsilon_{\mathrm{approx}}(n)\big\|
\end{equation}
the \emph{reconstruction gap} at patch $n$.

The reconstruction-based anomaly score for a test patch $t$ is
\begin{equation}
    S_{\mathrm{rec}}(t) = \big\|\Phi(t) - R(\Phi(t))\big\|.
    \label{eqa:residual_score}
\end{equation}
For anomaly-free patches
$n\in\mathcal{D}^{\mathrm{patch}}_{\mathrm{norm}}$, we thus have
\begin{equation}
    \begin{aligned}
        S_{\mathrm{rec}}(n)
        &= \big\|\Phi(n) - R(\Phi(n))\big\| \\
        &= \big\|\Phi(n) - (\Phi(n) + \varepsilon_{\mathrm{approx}}(n))\big\| \\
        &= \big\|-\varepsilon_{\mathrm{approx}}(n)\big\| \\
        &= \big\|\varepsilon_{\mathrm{approx}}(n)\big\| \\
        &= g(n).
    \end{aligned}
\end{equation}
On anomaly-free patches, the reconstruction residual equals the error
$g(n)$. Variation of $\varepsilon_{\mathrm{approx}}(n)$ across patches governs
the residual score; its sensitivity requires analysis beyond the reconstruction gap.

\paragraph{Local fidelity and the Jacobian}
We now derive a Jacobian consequence of
Assumption~\ref{ass:fidelity} used in Sec.~\ref*{sec:theory}. For an
anomaly-free patch $n\in\mathcal{D}^{\mathrm{patch}}_{\mathrm{norm}}$,
recall that $\mathcal{V}_n\subset\mathbb{R}^D$ denotes a nonzero subspace of
benign feature variations around $\Phi(n)$. Define
\begin{equation}
    G(z) \;\triangleq\; R(z) - z,
\end{equation}
so that $R(z) = z + G(z)$ and, in particular,
$G(\Phi(n)) = R(\Phi(n)) - \Phi(n) = \varepsilon_{\mathrm{approx}}(n)$.

\begin{assumption}[Anomaly-free feature fidelity]
\label{ass:fidelity}
Fix $\eta\in(0,1)$, with $\eta\ll1$ corresponding to high fidelity.
For each anomaly-free training patch $n$, there exists $r>0$ such that,
for all $\delta\in\mathcal{V}_n$ with $\|\delta\|\le r$,
\begin{equation}
    \|R(\Phi(n)+\delta) - R(\Phi(n)) - \delta\|
    = \|G(\Phi(n)+\delta) - G(\Phi(n))\|
    \;\le\; \eta \|\delta\|.
    \label{eq:local_fid_G}
\end{equation}
\end{assumption}
This bounds increments of $G$ from the base point $\Phi(n)$ along benign
directions in $\mathcal{V}_n$. Thus $R$ is locally near-identity along
these benign directions, with relative reconstruction error bounded by the fidelity parameter $\eta$.

Assuming $R$ (and hence $G$) is differentiable at $\Phi(n)$, we can
differentiate \eqref{eq:local_fid_G} along directions in $\mathcal{V}_n$.
Let $v\in\mathcal{V}_n$ with $\|v\|=1$ and write $\delta = h v$. Then
\eqref{eq:local_fid_G} gives
\begin{equation}
    \frac{\|G(\Phi(n)+h v) - G(\Phi(n))\|}{|h|}
    \;\le\; \eta
    \qquad \text{for all sufficiently small $h$.}
\end{equation}
Taking the limit $h\to 0$ and using differentiability of $G$ at
$\Phi(n)$ yields
\begin{equation}
    \|J_G(\Phi(n)) v\| \;\le\; \eta
    \qquad \text{for all $v\in\mathcal{V}_n$ with $\|v\|=1$},
\end{equation}
which is equivalent to
\begin{equation}
    \big\|J_G(\Phi(n))\big|_{\mathcal{V}_n}\big\|_{\mathrm{op}}
    \;\le\; \eta.
\end{equation}

Next, note that $R(z) = z + G(z)$ implies
\begin{equation}
    J_R(\Phi(n)) = I + J_G(\Phi(n)),
\end{equation}
where $I$ is the identity on $\mathbb{R}^D$. For any unit vector
$v\in\mathcal{V}_n$ we have
\begin{equation}
    \begin{aligned}
        \big\|J_R(\Phi(n)) v\big\|
        &= \big\|(I + J_G(\Phi(n))) v\big\| \\
        &\ge \|v\| - \|J_G(\Phi(n)) v\|
        \qquad\text{(reverse triangle inequality)} \\
        &\ge 1 - \eta,
    \end{aligned}
\end{equation}
using $\|v\|=1$ and $\|J_G(\Phi(n)) v\|\le \eta$.
Taking the minimum over all unit vectors $v\in\mathcal{V}_n$ gives
\begin{equation}
    \sigma_{\min}\big(J_R(\Phi(n))\big|_{\mathcal{V}_n}\big)
    = \min_{\substack{v\in\mathcal{V}_n \\ \|v\|=1}}
      \big\|J_R(\Phi(n)) v\big\|
    \;\ge\; 1 - \eta.
\end{equation}
Similarly, by the triangle inequality we obtain the upper bound
\begin{equation}
    \big\|J_R(\Phi(n)) v\big\|
    \le \|v\| + \|J_G(\Phi(n)) v\|
    \le 1 + \eta,
\end{equation}
so that
\begin{equation}
    \sigma_{\max}\big(J_R(\Phi(n))\big|_{\mathcal{V}_n}\big)
    \;\le\; 1 + \eta.
\end{equation}
Thus, under differentiability, the local near-identity condition in
Assumption~\ref{ass:fidelity} implies the Jacobian inequalities
\begin{equation}
    1 - \eta
    \;\le\;
    \sigma_{\min}\big(J_{R}(\Phi(n))\big|_{\mathcal{V}_n}\big)
    \le
    \sigma_{\max}\big(J_{R}(\Phi(n))\big|_{\mathcal{V}_n}\big)
    \;\le\; 1 + \eta.
\end{equation}
The amplification analysis uses only the necessary lower singular-value bound; singular values alone cannot determine how close the Jacobian is to the identity map, as the example $J_R=-I$ illustrates.

\paragraph{Chain rule and Jacobian factorization}
Let $B:\mathbb{R}^D\to\mathbb{R}^d$ denote the bottleneck,
$\Psi:\mathbb{R}^d\to\mathbb{R}^D$ the decoder, and
$R = \Psi\circ B$ the feature reconstruction map. By the multivariate
chain rule, for any $z\in\mathbb{R}^D$,
\begin{equation}
    J_R(z) = J_\Psi\big(B(z)\big)\, J_B(z),
\end{equation}
where $J_B(z)\in\mathbb{R}^{d\times D}$ and
$J_\Psi(B(z))\in\mathbb{R}^{D\times d}$ are the Jacobian matrices of
$B$ and $\Psi$. At $z = \Phi(n)$,
\begin{equation}
    J_R(\Phi(n)) = J_\Psi\big(B(\Phi(n))\big)\, J_B\big(\Phi(n)\big).
    \label{eq:chainrule}
\end{equation}

Restricting this identity to the subspace $\mathcal{V}_n$ yields
\begin{equation}
    J_R(\Phi(n))\big|_{\mathcal{V}_n}
    = J_\Psi\big(B(\Phi(n))\big)\,
      \Big(J_B\big(\Phi(n)\big)\big|_{\mathcal{V}_n}\Big),
\end{equation}
viewed as a linear operator from $\mathcal{V}_n$ to $\mathbb{R}^D$.
Concretely, if we fix an orthonormal basis of $\mathcal{V}_n$ and
identify $\mathcal{V}_n$ with $\mathbb{R}^p$ where
$p = \dim(\mathcal{V}_n)$, then $J_B(\Phi(n))|_{\mathcal{V}_n}$ can be
represented as a matrix in $\mathbb{R}^{d\times p}$ and
$J_R(\Phi(n))|_{\mathcal{V}_n}$ as a matrix in $\mathbb{R}^{D\times p}$,
with
\begin{equation}
    J_R(\Phi(n))|_{\mathcal{V}_n}
    =
    J_\Psi\big(B(\Phi(n))\big)\,
    J_B\big(\Phi(n)\big)|_{\mathcal{V}_n}.
\end{equation}
This identification justifies the use of standard singular value
inequalities for matrix products below.

\paragraph{A singular value inequality}
We use the following standard inequality for singular values of matrix
products.

\begin{lemma}[Singular value inequality]\label{lem:sv_ineq}
Let $M_1$ and $M_2$ be real matrices for which the product $M_1M_2$ is defined.
Then
\begin{equation}
    \sigma_{\min}(M_1M_2) \;\le\;
    \sigma_{\max}(M_1)\, \sigma_{\min}(M_2).
\end{equation}
\end{lemma}

\begin{proof}
By definition,
\begin{equation}
    \sigma_{\min}(M_2) = \min_{\|x\|=1} \|M_2 x\|.
\end{equation}
Thus there exists a unit vector $x_0$ such that
$\|M_2 x_0\| = \sigma_{\min}(M_2)$. Then
\begin{equation}
    \|M_1 M_2 x_0\|
    \;\le\; \|M_1\|_{\mathrm{op}} \cdot \|M_2 x_0\|
    = \sigma_{\max}(M_1)\, \sigma_{\min}(M_2).
\end{equation}
On the other hand,
$\sigma_{\min}(M_1M_2) = \min_{\|x\|=1} \|M_1M_2x\| \le \|M_1M_2 x_0\|$.
Combining the two inequalities yields
\begin{equation}
    \sigma_{\min}(M_1M_2)
    \;\le\; \sigma_{\max}(M_1)\, \sigma_{\min}(M_2).
\end{equation}
\end{proof}

\paragraph{Proof of Lemma~\ref*{lem:amplification}}
We are now ready to prove the decoder amplification result. For an
anomaly-free patch $n\in\mathcal{D}^{\mathrm{patch}}_{\mathrm{norm}}$,
recall that $R = \Psi\circ B$ and
\begin{equation}
    J_R(\Phi(n))\big|_{\mathcal{V}_n}
    = J_\Psi\big(B(\Phi(n))\big)\,
      \Big(J_B\big(\Phi(n)\big)\big|_{\mathcal{V}_n}\Big).
\end{equation}
Applying Lemma~\ref{lem:sv_ineq} with
\begin{equation}
    M_1 = J_\Psi\big(B(\Phi(n))\big),
    \qquad
    M_2 = J_B\big(\Phi(n)\big)\big|_{\mathcal{V}_n},
\end{equation}
we obtain
\begin{equation}
    \sigma_{\min}\big(J_R(\Phi(n))\big|_{\mathcal{V}_n}\big)
    = \sigma_{\min}(M_1M_2)
    \;\le\;
    \sigma_{\max}\big(J_\Psi(B(\Phi(n)))\big)\,
    \sigma_{\min}\big(J_B(\Phi(n))\big|_{\mathcal{V}_n}\big).
\end{equation}
By Assumption~\ref{ass:fidelity} in its Jacobian form,
\begin{equation}
    \sigma_{\min}\big(J_R(\Phi(n))\big|_{\mathcal{V}_n}\big)
    \;\ge\; 1 - \eta.
\end{equation}
Combining the two inequalities gives
\begin{equation}
    1 - \eta
    \;\le\;
    \sigma_{\max}\big(J_\Psi(B(\Phi(n)))\big)\,
    \sigma_{\min}\big(J_B(\Phi(n))\big|_{\mathcal{V}_n}\big).
\end{equation}
Assuming
$\sigma_{\min}\big(J_B(\Phi(n))\big|_{\mathcal{V}_n}\big) > 0$, we can
divide both sides by this quantity to obtain
\begin{equation}
    \sigma_{\max}\big(J_\Psi(B(\Phi(n)))\big)
    \;\ge\;
    \frac{1-\eta}{
    \sigma_{\min}\big(J_B(\Phi(n))\big|_{\mathcal{V}_n}\big)}.
    \label{eq:amplification_bound}
\end{equation}
This is exactly the statement of Lemma~\ref*{lem:amplification}.

\begin{remark}[Compatibility with strong compression]
The condition
$\sigma_{\min}\big(J_B(\Phi(n))\big|_{\mathcal{V}_n}\big)>0$ means that
the bottleneck Jacobian $J_B(\Phi(n))$ is injective on $\mathcal{V}_n$, so that
no benign direction in $\mathcal{V}_n$ is completely collapsed. When
$\sigma_{\min}\big(J_B(\Phi(n))\big|_{\mathcal{V}_n}\big)=0$, the
singular value inequality and the fidelity assumption become
incompatible:
\begin{equation}
    \sigma_{\min}\big(J_R(\Phi(n))\big|_{\mathcal{V}_n}\big)
    \;\le\;
    \sigma_{\max}\big(J_\Psi(B(\Phi(n)))\big)\,
    \sigma_{\min}\big(J_B(\Phi(n))\big|_{\mathcal{V}_n}\big)
    \;=\; 0,
\end{equation}
while Assumption~\ref{ass:fidelity} requires
$\sigma_{\min}(J_R(\Phi(n))|_{\mathcal{V}_n})\ge 1-\eta>0$. Thus, a
bottleneck that completely destroys some benign directions cannot
satisfy the local fidelity requirement. In the regime where
$0<\sigma_{\min}(J_B(\Phi(n))|_{\mathcal{V}_n})\ll 1$, the lower bound
\eqref{eq:amplification_bound} shows that the decoder Jacobian must
exhibit large gain in at least one latent direction. The decoder is therefore sensitive to perturbations of the latent representation when they are aligned with a high-gain direction.
\end{remark}

\medskip

Assumption~\ref{ass:fidelity} requires large decoder gain when the bottleneck has a small positive minimum singular value along benign directions. It bounds the decoder, since $B(z)=\lambda z$ and $\Psi(u)=u/\lambda$ give gain $1/\lambda$ but exact reconstruction and zero residual.

\section{Proofs of Retrieval-Based Analysis}
\label{sec:proof-retrieval}

In this section we provide formal derivations for the claims in
Sec.~\ref*{sec:why-retrieval} about the fidelity and stability properties
of retrieval-based anomaly scoring. Throughout, we fix a norm
$\|\cdot\|$ on $\mathbb{R}^D$, and let
$\gamma\subset \mathbb{R}^D$ denote the finite, non-empty set of stored
anomaly-free embeddings (the memory bank). The retrieval-based anomaly
score is the distance-to-memory function
\begin{equation}
    d_\gamma(z)
    \;\triangleq\;
    \min_{m\in\gamma} \|z-m\|,
    \qquad
    S_{\mathrm{ret}}(z) \;\triangleq\; d_\gamma(z),
    \qquad z\in\mathbb{R}^D.
\end{equation}
In particular, for each stored normal embedding $z_i\in\gamma$ we
have $S_{\mathrm{ret}}(z_i) = 0$, since $z_i$ is its own nearest
neighbor.

\paragraph{Empirical saturation on anomaly-free embeddings}
To formalize the statement that retrieval cannot be strictly improved
upon on the anomaly-free embeddings by any non-negative scoring rule, we
introduce a simple empirical functional. For any anomaly score
$S:\mathbb{R}^D\to [0,\infty)$, define its empirical normal-score on
$\gamma$ as
\begin{equation}
    \mathcal{E}(S)
    \;\triangleq\;
    \frac{1}{|\gamma|}
    \sum_{z\in\gamma} S(z).
\end{equation}
This quantity can be viewed as a basic notion of empirical
approximation error on the anomaly-free embeddings, or equivalently as
the empirical risk for the pointwise loss $\ell(S(z),0) = S(z)$ with
ground-truth normal label $0$.

\begin{proposition}[Empirical saturation of retrieval]
\label{prop:retrieval-optimal}
Let $\gamma\subset\mathbb{R}^D$ be finite and non-empty, and let
$S:\mathbb{R}^D\to[0,\infty)$ be any non-negative anomaly score.
Then
\begin{equation}
    \mathcal{E}(S_{\mathrm{ret}})
    = 0
    \;\le\;
    \mathcal{E}(S),
\end{equation}
with equality $\mathcal{E}(S) = 0$ if and only if
$S(z) = 0$ for all $z\in\gamma$.
In particular, no such $S$ can achieve strictly smaller empirical
approximation error on $\gamma$ than $S_{\mathrm{ret}}$, and for every
$z\in\gamma$ we have
\begin{equation}
    S_{\mathrm{ret}}(z)
    \;=\; 0
    \;\le\;
    S(z).
\end{equation}
\end{proposition}

\begin{proof}
Since every $z\in\gamma$ is an admissible neighbor for itself,
$S_{\mathrm{ret}}(z)=0$ on $\gamma$, and hence
\begin{equation}
    \mathcal{E}(S_{\mathrm{ret}})
    = \frac{1}{|\gamma|}
      \sum_{z\in\gamma} S_{\mathrm{ret}}(z)
    = 0.
\end{equation}
For any other non-negative score $S$, each summand in $\mathcal{E}(S)$
satisfies $S(z)\ge 0$, so
\begin{equation}
    \mathcal{E}(S)
    = \frac{1}{|\gamma|}
      \sum_{z\in\gamma} S(z)
    \;\ge\; 0.
\end{equation}
If $\mathcal{E}(S) = 0$, then each summand must satisfy $S(z)=0$, which
gives the ``if and only if'' statement. The pointwise inequality
$S_{\mathrm{ret}}(z)\le S(z)$ on $\gamma$ follows immediately from
$S_{\mathrm{ret}}(z)=0$ and non-negativity of $S(z)$.
\end{proof}

Proposition~\ref{prop:retrieval-optimal} formalizes the first fidelity
property used in Sec.~\ref*{sec:why-retrieval}, namely that retrieval assigns zero
score to every stored anomaly-free embedding. Thus, on the empirical
memory support, the distance-to-memory score attains the smallest
possible normal-score among all non-negative anomaly scoring rules.
In contrast, a learned bottlenecked reconstruction map may assign
non-zero residuals to stored normal embeddings when its inverse is
imperfect.

\paragraph{Pointwise maximality within stable scores}
We next formalize the stable score class used in
Sec.~\ref*{sec:why-retrieval}. Let
\begin{equation}
\mathcal{F}_\gamma :=
\Big\{
S:\mathbb{R}^D\to[0,\infty)
\ \big|\
S(m)=0,\ \forall m\in\gamma,\
|S(z)-S(z')|\le \|z-z'\|,\ \forall z,z'
\Big\}.
\end{equation}
That is, $\mathcal{F}_\gamma$ contains non-negative, $1$-Lipschitz
feature-space anomaly scores that vanish on the stored anomaly-free
memory. The following proposition shows that $S_{\mathrm{ret}}$ is the
largest member of this class.

\begin{proposition}[Pointwise maximality of retrieval]
\label{prop:canonical-distance}
For any $S\in\mathcal{F}_\gamma$ and every $x\in\mathbb{R}^D$,
\begin{equation}
    S(x)
    \;\le\;
    d_\gamma(x)
    \;=\;
    S_{\mathrm{ret}}(x).
\end{equation}
In particular, among all non-negative $1$-Lipschitz anomaly scores that
vanish on $\gamma$, the retrieval score $S_{\mathrm{ret}}$ is
pointwise maximal.
\end{proposition}

\begin{proof}
Fix $x\in\mathbb{R}^D$ and choose
$a_x\in\arg\min_{m\in\gamma}\|x-m\|$, so that
$d_\gamma(x)=\|x-a_x\|$.
Since $a_x\in\gamma$ and $S$ vanishes on $\gamma$, we have
$S(a_x)=0$.
By the $1$-Lipschitz property of $S$,
\begin{equation}
    |S(x)-S(a_x)|
    \;\le\;
    \|x-a_x\|.
\end{equation}
Using $S(a_x)=0$ and $S(x)\ge 0$, this gives
\begin{equation}
    S(x)
    =
    S(x)-S(a_x)
    \;\le\;
    \|x-a_x\|
    =
    d_\gamma(x)
    =
    S_{\mathrm{ret}}(x).
\end{equation}
\end{proof}

Proposition~\ref{prop:canonical-distance} establishes pointwise maximality
(Sec.~\ref*{sec:why-retrieval}). For fixed normal memory $\gamma$,
distance-to-memory is the largest non-negative $1$-Lipschitz score
that vanishes on all stored embeddings.

\paragraph{Expected anomaly--normal separation}
Pointwise maximality also bounds the expected score gap between anomalous
and normal features. For a distribution $\pi$ over feature pairs $(A,N)$, define
\begin{equation}
    J_\pi(S)
    \;\triangleq\;
    \mathbb{E}_{(A,N)\sim\pi}\big[S(A)-S(N)\big].
\end{equation}

\begin{theorem}[Near-optimal expected separation]
\label{thm:expected-separation}
Let $\pi$ be a distribution of anomalous--normal pairs $(A,N)$ satisfying
\begin{equation}
    \mathbb{E}_{(A,N)\sim\pi}\big[d_\gamma(A)+d_\gamma(N)\big] < \infty.
\end{equation}
For $S_{\mathrm{ret}}=d_\gamma$ and the stable score class
$\mathcal{F}_\gamma$ defined above,
\begin{equation}
    \sup_{S\in\mathcal{F}_\gamma} J_\pi(S)
    -
    J_\pi(S_{\mathrm{ret}})
    \;\le\;
    \mathbb{E}_{(A,N)\sim\pi}\big[d_\gamma(N)\big].
\end{equation}
In particular, if $d_\gamma(N)=0$ almost surely, then
\begin{equation}
    J_\pi(S_{\mathrm{ret}})
    =
    \sup_{S\in\mathcal{F}_\gamma} J_\pi(S).
\end{equation}
\end{theorem}

\begin{proof}
For any $S\in\mathcal{F}_\gamma$, Proposition~\ref{prop:canonical-distance}
gives $S(A)\le d_\gamma(A)$, while non-negativity gives $S(N)\ge 0$.
Therefore,
\begin{equation}
    J_\pi(S)
    =
    \mathbb{E}_\pi[S(A)-S(N)]
    \le
    \mathbb{E}_\pi[d_\gamma(A)].
\end{equation}
For retrieval,
\begin{equation}
    J_\pi(S_{\mathrm{ret}})
    =
    \mathbb{E}_\pi[d_\gamma(A)-d_\gamma(N)].
\end{equation}
Thus, for every $S\in\mathcal{F}_\gamma$,
\begin{equation}
    J_\pi(S)-J_\pi(S_{\mathrm{ret}})
    \le
    \mathbb{E}_\pi[d_\gamma(N)].
\end{equation}
Taking the supremum over all admissible scores $S\in\mathcal{F}_\gamma$ establishes the first claimed bound.

If $d_\gamma(N)=0$ almost surely, then the right-hand side is zero, and hence
\begin{equation}
    \sup_{S\in\mathcal{F}_\gamma} J_\pi(S)
    \le
    J_\pi(S_{\mathrm{ret}}).
\end{equation}
Moreover, $S_{\mathrm{ret}}=d_\gamma$ belongs to $\mathcal{F}_\gamma$, since
it is non-negative, vanishes on $\gamma$, and is $1$-Lipschitz by
Lemma~\ref{lem:nonexpansive}. Therefore,
\begin{equation}
    \sup_{S\in\mathcal{F}_\gamma} J_\pi(S)
    \ge
    J_\pi(S_{\mathrm{ret}}).
\end{equation}
Combining the two inequalities yields
$J_\pi(S_{\mathrm{ret}})
=
\sup_{S\in\mathcal{F}_\gamma} J_\pi(S)$.
\end{proof}

Theorem~\ref{thm:expected-separation} is the formal version of the
near-optimality statement in Sec.~\ref*{sec:why-retrieval}. It shows that
the gap between retrieval and the best score in the same stable score
class is controlled by the distance from unseen normal features to the
stored anomaly-free memory. Therefore, when normal test features are
well covered by the memory, retrieval is near-optimal within
$\mathcal{F}_\gamma$ when measured by the expected separation between anomalous and normal scores.

\paragraph{Non-expansiveness of the retrieval score}
We now give a complete proof of Lemma~\ref{lem:nonexpansive}, which
states that $S_{\mathrm{ret}}$ is $1$-Lipschitz in feature space and
therefore cannot amplify benign perturbations in encoder features.

\begin{lemma}[Non-expansiveness]
\label{lem:nonexpansive}
For any $u,v \in \mathbb{R}^D$,
\begin{equation}
    \big|S_{\mathrm{ret}}(u) - S_{\mathrm{ret}}(v)\big|
    \;\le\; \|u - v\|.
\end{equation}
In particular, $S_{\mathrm{ret}}$ is a $1$-Lipschitz map from
$(\mathbb{R}^D,\|\cdot\|)$ to $(\mathbb{R},|\cdot|)$.
\end{lemma}

\begin{proof}
Fix $u,v\in\mathbb{R}^D$. Let
$a_v \in \arg\min_{m\in\gamma} \|v-m\|$ be a nearest neighbor of
$v$ in $\gamma$, so that
\begin{equation}
    S_{\mathrm{ret}}(v) = \|v - a_v\|.
\end{equation}
By definition of $S_{\mathrm{ret}}(u)$ and the triangle inequality,
\begin{equation}
    S_{\mathrm{ret}}(u)
    \;=\; \min_{m\in\gamma} \|u-m\|
    \;\le\; \|u - a_v\|
    \;\le\; \|u-v\| + \|v - a_v\|
    \;=\; \|u-v\| + S_{\mathrm{ret}}(v).
\end{equation}
Rearranging gives
\begin{equation}
    S_{\mathrm{ret}}(u) - S_{\mathrm{ret}}(v)
    \;\le\; \|u-v\|.
\end{equation}
Exchanging the roles of $u$ and $v$ and repeating the same argument
yields
\begin{equation}
    S_{\mathrm{ret}}(v) - S_{\mathrm{ret}}(u)
    \;\le\; \|u-v\|.
\end{equation}
Combining the two inequalities gives
\begin{equation}
    |S_{\mathrm{ret}}(u) - S_{\mathrm{ret}}(v)|
    \;\le\; \|u-v\|,
\end{equation}
which establishes the claimed non-expansiveness of the retrieval score for any pair of feature vectors.
\end{proof}

\medskip

The following subsection extends the analysis to RAD-V2's multi-layer cosine score with query-dependent candidate sets.

\subsection{Proofs for the Multi-Layer Cosine Score, Candidate Restriction, and Calibration}
\label{sec:proof-deployed}

We prove Lemmas~\ref{lem:deployed}--\ref{lem:slack} and
Propositions~\ref{prop:conditioning}--\ref{prop:switch}
(Sec.~\ref*{sec:why-retrieval}), and derive the numbers in
Remark~\ref{rem:calibration} (Appendix~\ref{sec:calibration-details}).

\paragraph{Setting}
All norms are Euclidean. For each layer $\ell\in\mathcal{L}$, features
$z_\ell$ and memory vectors $m$ are $\ell_2$-normalized, i.e.\ unit
vectors. For a finite non-empty set $C_\ell$ of unit vectors,
\begin{equation}
  d_{C_\ell}(z_\ell)=\min_{m\in C_\ell}\|z_\ell-m\|,
  \qquad
  s_{C_\ell}(z_\ell)=1-\max_{m\in C_\ell}\langle z_\ell,m\rangle,
\end{equation}
and, for $C=(C_\ell)_\ell$ and weights $w_\ell\ge0$ with
$\sum_\ell w_\ell=1$, the fused patch score is
$S_C(z)=\sum_\ell w_\ell\, s_{C_\ell}(z_\ell)$. Conditioned \mbox{RAD-V2} uses
$C_\ell=\mathcal{M}_\ell(x,t)$ (Eq.~\ref*{eq:cand-set}), which depends on the
query image $x$ and the position $t$; we write $S_{\mathcal{M}}$. The
unconditioned variant (all stored references retrieved, no window) uses $C_\ell=\gamma_\ell$ for every
query; we write $S_\gamma$. Scores below are functions of the query $(x,t)$ and its features, and comparisons are pointwise;
$J=J_\pi$ is the mean anomalous--normal gap.

The image score applies three operators to the patch map
$a=(S(x,t))_t$. $\Pi_{\mathrm{up}}$ is bilinear upsampling, in which every output value is a convex
combination of input values. $\Pi_{\mathrm{G}}$ is the $5\times5$ Gaussian filter with zero
padding, in which every output value is a combination of input values with
non-negative weights that sum to at most one. $\Pi_{\mathrm{top}}$ is the mean of the $q$
largest values ($q$ = 1\% of the pixels), which can be written as
$\Pi_{\mathrm{top}}(a)=\max_{|\mathcal{I}|=q}\frac1q\sum_{i\in\mathcal{I}}a_i$. Each of these operators is
\emph{monotone} ($a\le b$ entrywise implies that the outputs are ordered
likewise) and \emph{non-expansive in the sup norm}
(for an operator $\Pi'$, $\|\Pi' a-\Pi' b\|_\infty\le\|a-b\|_\infty$). For $\Pi_{\mathrm{up}}$ and $\Pi_{\mathrm{G}}$ this follows
from the non-negative weights summing to at most one, and for $\Pi_{\mathrm{top}}$ because
it is a maximum of averages, each of which has both properties. Hence the
image-score operator $\Pi=\Pi_{\mathrm{top}}\circ\Pi_{\mathrm{G}}\circ\Pi_{\mathrm{up}}$ has both properties, and
\begin{equation}
  \label{eq:pooling-nonexp}
  |\Pi a-\Pi b|\le\max_t|a_t-b_t|,
  \qquad
  a\le b\ \Rightarrow\ \Pi a\le\Pi b.
\end{equation}

\begin{lemma}[Multi-layer cosine score for fixed candidate sets]
\label{lem:deployed}
Fix the candidate sets $C=(C_\ell)_\ell$.
\begin{enumerate}[label=(\alph*),leftmargin=*,nosep]
\item $S_C\ge0$, and $S_C(z)=0$ whenever $z_\ell\in C_\ell$ for every $\ell$.
\item $|S_C(z)-S_C(z')|\le\sum_\ell w_\ell\|z_\ell-z'_\ell\|\le\max_\ell\|z_\ell-z'_\ell\|$. If two images are scored against the same candidate sets at every position, their image scores differ by at most $\max_{t,\ell}\|z_{t,\ell}-z'_{t,\ell}\|$.
\item Per layer, $s_{C_\ell}$ is strictly increasing in $d_{C_\ell}$, so patches scored against the same $C_\ell$ are ranked as by their distance to that set. Only in the unconditioned variant is each layer's ranking that of the maximal stable score $d_{\gamma_\ell}$.
\item If $C_\ell\subseteq C'_\ell$ for all $\ell$, then $S_{C'}\le S_C$.
\end{enumerate}
\end{lemma}

\paragraph{Proof of Lemma~\ref{lem:deployed}}
(a) For unit vectors, $\langle z_\ell,m\rangle\le\|z_\ell\|\|m\|=1$ by the
Cauchy--Schwarz inequality, with equality if and only if $z_\ell=m$. Hence
$s_{C_\ell}(z_\ell)\ge0$, with equality if $z_\ell\in C_\ell$, and
$S_C(z)\ge0$, with $S_C(z)=0$ whenever $z_\ell\in C_\ell$ for every $\ell$.
In particular, a stored patch scored against a candidate set that contains
it receives score zero, so statistics of unseen normal data must be
computed in a leave-one-out manner that excludes the query itself from its candidate memory.

(b) For a unit vector $m$, the map $z\mapsto\langle z,m\rangle$ is
1-Lipschitz, since $|\langle z,m\rangle-\langle z',m\rangle|\le\|z-z'\|\|m\|=\|z-z'\|$.
A maximum of finitely many 1-Lipschitz functions is 1-Lipschitz, because
$|\max_m f_m(z)-\max_m f_m(z')|\le\max_m|f_m(z)-f_m(z')|$. Therefore
$s_{C_\ell}=1-\max_{m\in C_\ell}\langle\cdot,m\rangle$ is 1-Lipschitz. Taking the convex
combination over layers,
\begin{equation}
  |S_C(z)-S_C(z')|
  \le\sum_\ell w_\ell\|z_\ell-z'_\ell\|
  \le\max_\ell\|z_\ell-z'_\ell\|.
\end{equation}
If two images $x,x'$ are scored against the same candidate sets at every
position, applying Eq.~\ref{eq:pooling-nonexp} to their patch maps shows that
their image scores differ by at most
$\max_{t,\ell}\|z_{t,\ell}-z'_{t,\ell}\|$. This bound applies to coordinates after feature normalization; the normalization map itself is not globally Lipschitz for feature vectors near the origin.

(c) For unit vectors, $\|z_\ell-m\|^2=2-2\langle z_\ell,m\rangle$, so
maximizing the inner product over $C_\ell$ is minimizing the distance, and
\begin{equation}
  s_{C_\ell}(z_\ell)=\tfrac12\,d_{C_\ell}(z_\ell)^2.
\end{equation}
The map $\xi\mapsto\xi^2/2$ is strictly increasing on $[0,\infty)$, so any two
patches scored against the same set $C_\ell$ are ordered by $s_{C_\ell}$
exactly as by $d_{C_\ell}$, and the two scores have the same ranking
metrics on such patches. In the unconditioned variant, $C_\ell=\gamma_\ell$
for every patch, so the ranking of each layer score is that of $d_{\gamma_\ell}$,
the pointwise maximal stable score of Proposition~\ref{prop:canonical-distance}
(with the Euclidean norm). In conditioned RAD-V2, different patches are scored
against different sets, and the fused score adds monotone transforms of
different per-layer distances; it is then neither a monotone transform of
$d_{\gamma_\ell}$ nor the maximal stable score. We note also that on the unit
sphere $s_{C_\ell}$ is itself non-negative, 1-Lipschitz and zero on
$C_\ell$, and that $s_{C_\ell}\le d_{C_\ell}$ because $d_{C_\ell}\le2$.

(d) If $C_\ell\subseteq C'_\ell$, then
$\max_{m\in C'_\ell}\langle z_\ell,m\rangle\ge\max_{m\in C_\ell}\langle z_\ell,m\rangle$,
so $s_{C'_\ell}\le s_{C_\ell}$; summing with non-negative weights gives
$S_{C'}\le S_C$. By Eq.~\ref{eq:pooling-nonexp}, the same order holds for
image scores. Appending references enlarges the candidate sets only if the
appended references are retrieved and no previously retrieved reference is
displaced; this is guaranteed when $K$ covers the entire memory, but need not hold when $K$ is smaller than the number of stored references. \hfill$\square$

\begin{lemma}[Slack]
\label{lem:slack}
Let $\mathcal{F}$ be a class of non-negative scores bounded pointwise by $U$, and let $T\ge U$. Assume $\mathbb{E}_\pi[T(A)+T(N)]<\infty$. Then $\sup_{S\in\mathcal{F}}J(S)-J(T)\le\mathbb{E}_\pi[T(N)]$. With $\mathcal{F}=\mathcal{F}_\gamma$ and $U=T=d_\gamma$, this is Eq.~\ref*{eq:coverage-slack}.
\end{lemma}

\paragraph{Proof of Lemma~\ref{lem:slack}}
Let $\mathcal{F}$ be a class of non-negative scores with $S\le U$ pointwise
for every $S\in\mathcal{F}$, let $T\ge U$ pointwise, and assume
$\mathbb{E}_\pi[T(A)+T(N)]<\infty$. For every $S\in\mathcal{F}$, using
$S(N)\ge0$,
\begin{equation}
  J(S)\le\mathbb{E}_\pi[S(A)]\le\mathbb{E}_\pi[U(A)]\le\mathbb{E}_\pi[T(A)]
  =J(T)+\mathbb{E}_\pi[T(N)].
\end{equation}
Taking the supremum over $S\in\mathcal{F}$ gives
$\sup_{S\in\mathcal{F}}J(S)-J(T)\le\mathbb{E}_\pi[T(N)]$. With
$\mathcal{F}=\mathcal{F}_\gamma$ and $U=T=d_\gamma$, the bound $S\le d_\gamma$
is Proposition~\ref{prop:canonical-distance}, and the resulting coverage bound is
precisely Theorem~\ref{thm:expected-separation}. \hfill$\square$

\begin{proposition}[Conditioning as a restricted set]
\label{prop:conditioning}
Keep features fixed, let $\mathcal{M}_\ell(x,t)\subseteq\gamma_\ell$ pointwise, and assume finite expectations. Let $\Delta=S_{\mathcal{M}}-S_\gamma$. Then $\Delta\ge0$ by Lemma~\ref{lem:deployed}(d), and the image-level increase is non-negative as well.
\begin{enumerate}[label=(\alph*),leftmargin=*,nosep]
\item $J(S_{\mathcal{M}})-J(S_\gamma)=\mathbb{E}[\Delta(A)]-\mathbb{E}[\Delta(N)]$.
\item $J(S_{\mathcal{M}})\ge J(S_\gamma)-\mathbb{E}[\Delta(N)]$.
\item For $\mathcal{F}=\{S:0\le S\le S_\gamma\}$, $\sup_{S\in\mathcal{F}}J(S)-J(S_{\mathcal{M}})\le\mathbb{E}[S_{\mathcal{M}}(N)]$.
\item At every input where $\Delta>0$, the score $S_{\mathcal{M}}$ strictly exceeds the value of every member of $\mathcal{F}$.
\end{enumerate}
\end{proposition}

\paragraph{Proof of Proposition~\ref{prop:conditioning}}
Since $\mathcal{M}_\ell(x,t)\subseteq\gamma_\ell$ for every query and layer,
Lemma~\ref{lem:deployed}(d) gives $S_{\mathcal{M}}\ge S_\gamma$ pointwise, so
$\Delta=S_{\mathcal{M}}-S_\gamma\ge0$. At image level we define
$\Delta=\Pi(S_{\mathcal{M}})-\Pi(S_\gamma)$, which is non-negative because
$\Pi$ is monotone (Eq.~\ref{eq:pooling-nonexp}); $\Pi$ is not linear, so this
is not $\Pi(\Delta)$. With finite expectations, parts (a)--(d) use only
$\Delta\ge0$ at both levels.

(a) By linearity of expectation,
$J(S_{\mathcal{M}})-J(S_\gamma)
=\mathbb{E}_\pi[S_{\mathcal{M}}(A)-S_\gamma(A)]-\mathbb{E}_\pi[S_{\mathcal{M}}(N)-S_\gamma(N)]
=\mathbb{E}_\pi[\Delta(A)]-\mathbb{E}_\pi[\Delta(N)]$. This identity expresses the change in the mean score gap as the difference between the two expected score increments.

(b) Since $\Delta(A)\ge0$, applying the identity in part (a) gives
$J(S_{\mathcal{M}})\ge J(S_\gamma)-\mathbb{E}_\pi[\Delta(N)]$.

(c) Apply Lemma~\ref{lem:slack} with
$\mathcal{F}=\{S:0\le S\le S_\gamma\}$, $U=S_\gamma$ and $T=S_{\mathcal{M}}\ge S_\gamma$.
This is an envelope class defined by the unconditioned multi-layer cosine score,
not the stable class $\mathcal{F}_\gamma$ of the distance theorem.
For a single layer (with $d$ for $s$), let $d_{\mathcal{M}}$ be the distance to the conditioned set and
$\Delta_d=d_{\mathcal{M}}-d_\gamma\ge0$. Lemma~\ref{lem:slack} with
$\mathcal{F}=\mathcal{F}_\gamma$, $U=d_\gamma$ and $T=d_{\mathcal{M}}$ gives
\begin{equation}
  \sup_{S\in\mathcal{F}_\gamma}J(S)-J(d_{\mathcal{M}})
  \le\mathbb{E}_\pi[d_\gamma(N)]+\mathbb{E}_\pi[\Delta_d(N)],
\end{equation}
the coverage gap of Theorem~\ref{thm:expected-separation} plus the normal-data
cost of conditioning; the theorem is the case $\Delta_d=0$.

(d) Wherever $\Delta>0$,
$S_{\mathcal{M}}=S_\gamma+\Delta>S_\gamma\ge S$ for every $S\in\mathcal{F}$.
The conditioned score therefore leaves the envelope class used in (c).
This does not establish departure from $\mathcal{F}_\gamma$ for the
multi-layer cosine score. In the single-layer distance formulation,
$d_{\mathcal{M}}>d_\gamma$ does exceed every member of $\mathcal{F}_\gamma$,
by pointwise maximality. By part (a), the mean gap improves if and only if the expected score increase is greater for anomalies than for normals, that is, $\mathbb{E}_\pi[\Delta(A)]>\mathbb{E}_\pi[\Delta(N)]$.
\hfill$\square$

The subset bound requires unchanged features and nested candidate sets. It applies to nested windows and top-$K$ versus all references at fixed preprocessing. Registration or candidate replacement can change the features or break nesting. A small normal-score increase also does not ensure preserved AUROC, since pairs with smaller margins may reverse.

\begin{proposition}[Stability across retrieval switches]
\label{prop:switch}
For finite non-empty sets $C_1,C_2$ of unit vectors and unit features $z,z'$, $|s_{C_1}(z)-s_{C_2}(z')|\le\|z-z'\|+d_H(C_1,C_2)$, where $d_H$ is the Hausdorff distance. Hence the image score moves by at most
\begin{equation}
\begin{aligned}
\max_t\Big[&\max_\ell\|z_{t,\ell}-z'_{t,\ell}\|\\
&+\max_\ell d_H(\mathcal{M}_\ell(x,t),\mathcal{M}_\ell(x',t))\Big].
\end{aligned}
\end{equation}
\end{proposition}

\paragraph{Proof of Proposition~\ref{prop:switch}}
For finite sets $C_1,C_2$ of unit vectors, the Hausdorff distance is
\begin{equation}
  d_H(C_1,C_2)=\max\Big\{\max_{m\in C_1}d_{C_2}(m),\ \max_{m\in C_2}d_{C_1}(m)\Big\}.
\end{equation}
Let $z$ be a unit vector and $m_1\in C_1$ attain
$\max_{m\in C_1}\langle z,m\rangle$. There is $m_2\in C_2$ with
$\|m_1-m_2\|\le d_H(C_1,C_2)$, so
\begin{equation}
  \max_{m\in C_2}\langle z,m\rangle
  \ge\langle z,m_2\rangle
  =\langle z,m_1\rangle-\langle z,m_1-m_2\rangle
  \ge\max_{m\in C_1}\langle z,m\rangle-d_H(C_1,C_2).
\end{equation}
Exchanging $C_1$ and $C_2$ gives
$|s_{C_1}(z)-s_{C_2}(z)|\le d_H(C_1,C_2)$. For unit $z,z'$, by the triangle
inequality and Lemma~\ref{lem:deployed}(b),
\begin{equation}
  |s_{C_1}(z)-s_{C_2}(z')|
  \le|s_{C_1}(z)-s_{C_1}(z')|+|s_{C_1}(z')-s_{C_2}(z')|
  \le\|z-z'\|+d_H(C_1,C_2).
\end{equation}
Summing over layers with weights $w_\ell$ bounds the change of the fused patch
score at position $t$ by
$\max_\ell\|z_{t,\ell}-z'_{t,\ell}\|+\max_\ell d_H(\mathcal{M}_\ell(x,t),\mathcal{M}_\ell(x',t))$,
and Eq.~\ref{eq:pooling-nonexp} bounds the change of the image score by the
maximum of this quantity over $t$. \hfill$\square$

\paragraph{Details for Remark~\ref{rem:calibration}}
For a fixed detector, let $u_1,\dots,u_n$ be the scores of the calibration normals, $u_{(k)}$ their
$k$-th smallest value, and $u_{n+1}$ the score of a test normal; a test sample is
flagged iff its score exceeds $u_{(k)}$.

\emph{Marginal level.} If $u_1,\dots,u_{n+1}$ are exchangeable, the rank of
$u_{n+1}$ among the $n+1$ scores is uniform on $\{1,\dots,n+1\}$ when there are
no ties, so $P(u_{n+1}>u_{(k)})=(n+1-k)/(n+1)$; with ties the probability can
only be smaller. For $k=\lceil(n+1)(1-\alpha)\rceil\ge(n+1)(1-\alpha)$, this is
at most $\alpha$. The guarantee holds on average over calibration sets, not for
the false-positive rate realized under one particular fixed calibration set.

\emph{Existence of a finite threshold.} The threshold exists only if $k\le n$, that
is, $(n+1)(1-\alpha)\le n$, or $n\ge1/\alpha-1$, which requires at least 99 normals at
$\alpha=1\%$ and 19 at $\alpha=5\%$. With 29 normals, $k=\lceil 30\times0.99\rceil=30>29$,
so a finite threshold of this marginal form cannot be set at 1\%, while at 5\% $k=\lceil28.5\rceil=29$ is the
largest calibration score (Appendix~\ref{sec:onboarding-details}).

\emph{Fixed calibration set.} Suppose instead that the normal scores are i.i.d.\ with
a continuous distribution function $F$. The realized false-positive rate of the
threshold $u_{(k)}$ is $1-F(u_{(k)})$, and the $F(u_i)$ are i.i.d.\ uniform. For
the largest calibration score, $P\big(1-F(u_{(n)})>\alpha\big)=P\big(\max_iF(u_i)<1-\alpha\big)=(1-\alpha)^n$.
Requiring this to be at most $\beta$ gives $n\ge\ln\beta/\ln(1-\alpha)$, that is,
$n\ge299$ at $\alpha=1\%$ and $n\ge59$ at $\alpha=5\%$ for $\beta=0.05$. Every
lower order statistic gives a lower threshold and hence a larger probability,
so these are the smallest calibration sets for which an observed
order-statistic threshold can reach 95\% confidence under these
assumptions. This uses the maximum threshold $u_{(n)}$, not necessarily
the marginal threshold $u_{(k)}$. For example, with $n=299$ and
$\alpha=0.01$, the marginal rule uses $k=297$; its probability of a true
FPR above 1\% is
$\sum_{j=0}^{2}\binom{299}{j}(0.01)^j(0.99)^{299-j}\approx0.4243$,
whereas the maximum threshold gives $(0.99)^{299}\approx0.0495$.
Consecutive video frames are generally neither i.i.d.\ nor exchangeable,
so these distributional guarantees need not apply. The empirical rates
in Appendix~\ref{sec:cable-normal-calibration} must be interpreted as observations on these correlated frames,
subject to the same distributional limitation.

\paragraph{Memory updates and operating points}
If an append only enlarges the candidate sets with all other scoring
operations fixed, the new score is pointwise no larger than the old one.
At an unchanged threshold and on the same test distribution, its FPR
therefore cannot increase, so a previously valid upper bound remains
valid. Recall can fall, however, and matching an intended operating
point can require recalibration. Candidate replacement at fixed $K$ or
re-estimated fusion statistics removes this monotonicity argument.
The operating point should therefore be validated after a memory update and recalibrated when needed.
The cable study separately measures the changes in false-positive rate and anomaly recall
(Appendix~\ref{sec:cable-retention}).

\FloatBarrier
\section{Additional 2D Evaluations, Ablations, and Onboarding}

\subsection{Additional Few-Shot and Data-Scaling Results}
\label{sec:few-shot}
\label{sec:visa_incremental_scaling}
\label{sec:visualization}
\label{sec:pre-category}
Per-category tables and further anomaly maps for the full-reference 2D benchmarks are given in the conference version~\cite{zhang2026task} and are not repeated here. In main-text Fig.~\ref*{fig:recent-sota-localisation}, the five MVTec-AD queries (a bottle break, a carpet hole, a pill crack, a bent-lead transistor, and a normal transistor) were fixed before any map was inspected, sharing support identities at one and four references and using one fixed color range per method across panels. Table~\ref{tab:mvtec_only} complements main-text Fig.~\ref*{fig:anyshot-performance}(a) under the multi-class few-shot MVTec-AD protocol of IIPAD~\cite{lvone}, with RAD results from~\cite{zhang2026task}. RAD exceeds IIPAD by 0.3--0.7\% in P-AUROC and by 2.1--2.8\% in AUPRO at one, two, and four shots, and its one-shot P-AUROC is 0.2\% above that of UniVAD, which uses a larger backbone. Table~\ref{tab:scaling_full} gives the complete MVTec-AD scaling results summarized in Table~\ref*{tab:scaling}. Full-data MVTec-AD AUPRO is 94.9\% in Table~\ref*{tab:muad_results} but 95.9\% in the multi-class scaling run, so AUPRO is not compared across these tables. Table~\ref{tab:visa_scaling_macaroni1} repeats incremental-class scaling on VisA, with \textit{chewinggum}, \textit{cashew}, and \textit{candle} fixed and \textit{macaroni1} added; both methods use DINOv3 features~\cite{zhang2026task}. RAD-V2 exceeds Dinomaly on all three metrics at every ratio, by 19.1\% in I-AUROC with 0.5\% of the target data and by 5.7\% in P-AP and 3.0\% in P-F1 with all of it.

\begin{table}[!htbp]
  \centering
\RADcompacttablestyle
  \caption{MVTec-AD multi-class few-shot P-AUROC/AUPRO (\%, $\dag$: few-shot-specific). RAD results from~\cite{zhang2026task}.}
  \label{tab:mvtec_only}
  \setlength{\tabcolsep}{4pt}
  \begin{tabular}{l l c ccc}
    \toprule
    \multicolumn{1}{c}{Method} & \multicolumn{1}{c}{Backbone (\#Params)} & Training-free & 1-shot & 2-shot & 4-shot \\
    \midrule
    SPADE~\cite{cohen2020sub} \RADvenue{arXiv'20} & WRN50-2 (69M) & \checkmark & 60.4/53.1 & 61.2/54.7 & 62.8/55.6 \\
    WinCLIP$^\dag$ \RADvenue{CVPR'23} & CLIP-B (188M) & \checkmark & 92.4/83.5 & 92.4/83.9 & 92.9/84.4 \\
    PromptAD$^\dag$ \RADvenue{CVPR'24} & CLIP-L (300M) & $\times$ & 91.8/83.6 & 92.2/84.3 & 92.4/84.6 \\
    IIPAD$^\dag$ \RADvenue{ICLR'25} & CLIP-L (300M) & $\times$ & 96.4/89.8 & 96.7/90.3 & 97.0/91.2 \\
    PatchCore \RADvenue{CVPR'22} & WRN50-2 (69M) & \checkmark & 83.9/72.7 & 89.6/74.2 & 92.6/80.8 \\
    UniVAD$^\dag$ \RADvenue{CVPR'25} & DINOv2-G (1.1B) + CLIP-L & \checkmark & 96.5/-- & --/-- & --/-- \\
    \rowcolor{radtablegray}
    \textbf{RAD}~\cite{zhang2026task} (Ours) & DINOv3-B (86M) & \checkmark & \textbf{96.7}/\textbf{91.9} & \textbf{97.3}/\textbf{93.0} & \textbf{97.7}/\textbf{94.0} \\
    \bottomrule
  \end{tabular}
\end{table}

\begin{table}[!htbp]
\centering
\RADcompacttablestyle
\caption{Full data scaling on MVTec-AD (\%, one seed; summarized in Table~\ref*{tab:scaling})~\cite{zhang2026task}. Incremental adds \textit{transistor} to four fixed classes.}
\label{tab:scaling_full}
\setlength{\tabcolsep}{3.5pt}
\resizebox{\linewidth}{!}{%
\begin{tabular}{lc|ccccccc|ccccccc}
\toprule
\multirow{2}{*}{Setting} & \multirow{2}{*}{$\tau$} & \multicolumn{7}{c|}{Dinomaly (I-AUC/I-AP/I-F1/P-AUC/P-AP/P-F1/AUPRO)} & \multicolumn{7}{c}{RAD-V2 (I-AUC/I-AP/I-F1/P-AUC/P-AP/P-F1/AUPRO)} \\
 & & I-A & I-P & I-F & P-A & P-P & P-F & PRO & I-A & I-P & I-F & P-A & P-P & P-F & PRO \\
\midrule
\multirow{5}{*}{Single} & 0.05 & 92.3 & 95.7 & 93.7 & 92.6 & 54.7 & 56.2 & 87.4 & 97.1 & 98.5 & 97.2 & 98.0 & 70.6 & 67.4 & 94.5 \\
 & 0.20 & 94.0 & 96.9 & 95.5 & 94.8 & 58.0 & 58.9 & 89.7 & 98.8 & 99.5 & 98.3 & 98.3 & 74.1 & 70.1 & 95.4 \\
 & 0.40 & 97.0 & 98.7 & 97.4 & 97.0 & 64.5 & 64.5 & 92.8 & 99.2 & 99.7 & 98.7 & 98.4 & 74.9 & 70.8 & 95.7 \\
 & 0.80 & 99.1 & 99.6 & 98.4 & 97.8 & 66.7 & 66.7 & 93.8 & 99.5 & 99.8 & 98.8 & 98.5 & 75.6 & 71.4 & 95.9 \\
 & 1.00 & 99.3 & 99.7 & 98.8 & 98.0 & 67.4 & 67.3 & 94.2 & 99.6 & 99.8 & 98.9 & 98.5 & 75.7 & 71.4 & 95.8 \\
\midrule
\multirow{6}{*}{Multi} & 0.05 & 90.5 & 94.8 & 93.4 & 93.0 & 51.1 & 52.1 & 87.0 & 95.4 & 97.5 & 96.6 & 97.7 & 67.9 & 64.7 & 93.9 \\
 & 0.10 & 95.3 & 97.9 & 96.2 & 96.3 & 61.7 & 61.5 & 92.0 & 97.7 & 98.8 & 97.5 & 98.2 & 71.7 & 68.1 & 95.1 \\
 & 0.20 & 98.6 & 99.5 & 98.3 & 97.8 & 67.4 & 66.8 & 94.0 & 98.6 & 99.4 & 98.3 & 98.3 & 73.7 & 69.9 & 95.5 \\
 & 0.40 & 99.1 & 99.6 & 98.7 & 98.1 & 69.1 & 68.5 & 94.4 & 99.3 & 99.7 & 98.6 & 98.4 & 74.7 & 70.7 & 95.7 \\
 & 0.80 & 99.5 & 99.8 & 99.1 & 98.3 & 69.2 & 69.0 & 94.5 & 99.6 & 99.8 & 98.9 & 98.5 & 75.5 & 71.3 & 95.9 \\
 & 1.00 & 99.6 & 99.8 & 99.0 & 98.3 & 69.0 & 68.9 & 94.5 & 99.6 & 99.8 & 99.0 & 98.5 & 75.6 & 71.3 & 95.9 \\
\midrule
\multirow{6}{*}{Incr.} & 0.01 & 79.8 & 76.4 & 71.0 & 78.7 & 33.1 & 35.0 & 57.7 & 82.3 & 79.2 & 70.9 & 93.0 & 53.7 & 51.9 & 74.9 \\
 & 0.02 & 78.8 & 74.8 & 68.7 & 81.1 & 35.5 & 36.4 & 60.8 & 96.3 & 96.1 & 92.3 & 95.3 & 75.1 & 68.6 & 88.0 \\
 & 0.10 & 95.9 & 92.7 & 90.0 & 88.6 & 48.7 & 45.9 & 69.5 & 99.0 & 98.7 & 94.0 & 96.9 & 79.3 & 71.5 & 90.3 \\
 & 0.20 & 98.1 & 96.2 & 94.0 & 90.4 & 53.3 & 50.6 & 71.6 & 98.8 & 98.2 & 94.0 & 96.9 & 78.1 & 70.7 & 90.9 \\
 & 0.80 & 99.0 & 98.0 & 96.3 & 93.2 & 60.7 & 58.2 & 76.1 & 99.5 & 99.2 & 96.3 & 97.4 & 80.6 & 72.4 & 92.6 \\
 & 1.00 & 98.8 & 97.6 & 96.3 & 93.5 & 61.6 & 59.1 & 76.2 & 99.5 & 99.3 & 96.3 & 97.4 & 80.7 & 72.4 & 92.5 \\
\bottomrule
\end{tabular}}
\end{table}

\begin{table}[!htbp]
\centering
\RADcompacttablestyle
\caption{VisA incremental-class scaling (\%, fixing \textit{chewinggum}, \textit{cashew}, \textit{candle} and scaling \textit{macaroni1}; both DINOv3)~\cite{zhang2026task}.}
\label{tab:visa_scaling_macaroni1}
\setlength{\tabcolsep}{4pt}
\begin{tabular}{lcccccc}
\toprule
\multicolumn{1}{c}{\multirow{2}{*}{Ratio (\%)}} & \multicolumn{3}{c}{Dinomaly (DINOv3)} & \multicolumn{3}{c}{RAD-V2} \\
 & I-AUROC & P-AP & P-F1 & I-AUROC & P-AP & P-F1 \\
\midrule
0.5 & 68.6 & 16.5 & 26.9 & \textbf{87.7} & \textbf{20.2} & \textbf{30.2} \\
5.0 & 90.9 & 26.4 & 34.7 & \textbf{92.6} & \textbf{28.6} & \textbf{35.2} \\
20.0 & 93.1 & 28.8 & 34.9 & \textbf{93.9} & \textbf{31.7} & \textbf{36.8} \\
100.0 & 95.9 & 31.7 & 37.2 & \textbf{96.5} & \textbf{37.4} & \textbf{40.2} \\
\bottomrule
\end{tabular}
\end{table}

\subsection{Results on RGB-Only 3D-ADAM}
\label{sec:adam}
3D-ADAM~\cite{mchard20253d} provides RGB images and unaligned 3D scans of additive-manufacturing parts with substantial viewpoint and appearance variation. Following~\cite{zhang2026task}, this evaluation uses only the RGB modality under background filtering so that pixel-level metrics focus on foreground objects rather than background regions, reporting unweighted macro averages over the 21 evaluated test categories (1,491 test images, 1,152 anomalous and 339 normal). RAD-V2 ($K=48$, $\rho=1$, layers $\{4,7,10,12\}$) and PatchCore~\cite{roth2022towards} (WideResNet-50, 1\% coreset) index the 1,348 normal reference images across 27 categories, and Dinomaly~\cite{guo2025dinomaly} is trained with the same DINOv3-B backbone on the 1,028 normal training images of the 21 evaluated categories.

\begin{table}[!htbp]
  \centering
\RADcompacttablestyle
  \caption{RGB-only 3D-ADAM under the background-filtered multi-class setting (\%)~\cite{zhang2026task}.}
  \label{tab:3dadam}
  \setlength{\tabcolsep}{4pt}
  \begin{tabular}{lccccccc}
    \toprule
    \multicolumn{1}{c}{Method} & I-AUROC & I-AP & I-F1 & P-AUROC & P-AP & P-F1 & AUPRO \\
    \midrule
    PatchCore~\cite{roth2022towards} (WRN50, 1\% coreset) & 84.4 & 91.2 & 91.9 & 95.7 & 23.5 & 29.1 & 78.8 \\
    Dinomaly~\cite{guo2025dinomaly} (DINOv3-B) & 88.4 & 94.5 & 93.6 & 98.8 & 39.8 & 44.0 & 93.7 \\
\rowcolor{radtablegray}
    RAD-V2 ($K=48$, $\rho=1$) & \textbf{94.9} & \textbf{97.8} & \textbf{96.4} & \textbf{98.9} & \textbf{42.1} & \textbf{46.4} & \textbf{94.2} \\
    \bottomrule
  \end{tabular}
\end{table}

RAD-V2 achieves the highest score on all seven metrics in Table~\ref{tab:3dadam}, exceeding Dinomaly with the same DINOv3-B backbone by 6.5\%/3.3\%/2.8\% in I-AUROC/I-AP/I-F1 and by 0.1\%/2.3\%/2.4\%/0.5\% in P-AUROC/P-AP/P-F1/AUPRO, and exceeding PatchCore by 10.5\% in I-AUROC, 18.6\% in P-AP, and 17.3\% in P-F1. Although P-AUROC reaches 98.9\%, absolute P-AP and P-F1 remain lower than on standard 2D benchmarks because anomalous pixels occupy well under 1\% of the evaluated grid, where a small normal-score tail lowers precision; in~\cite{zhang2026task}, normal and anomalous pixels remain well separated in mean score (0.0096 vs.\ 0.1156; normal 95th percentile 0.0445 vs.\ anomalous 5th percentile 0.0628; 4.6\% pixel FPR at 95\% TPR).

\subsection{Component Ablations and Backbone Controls}
\label{sec:ablation}
\label{sec:same-backbone}
Table~\ref{tab:ablation} gives the component ablation of~\cite{zhang2026task} on MVTec-AD, where the multi-layer memory adds 4.5--4.7\% P-AP, global context retrieval 1.0\%, and spatial conditioning 0.6--0.8\%. With the same DINOv3-B backbone (Table~\ref{tab:same_backbone}), RAD-V2 exceeds Dinomaly by 2.7\% P-AP on MVTec-AD and by 6.0\% on MVTec-AD2~\cite{heckler2026mvtec}, so its gain does not come from the encoder alone. Across eight frozen ViT-B encoders (Table~\ref{tab:encoder-compact}), six reach at least 70.0\% P-AP and all except MAE reach at least 91.3\% AUPRO. With DINOv2, RAD-V2 reaches 70.0\% P-AP and 95.6\% AUPRO.

\begin{table}[!htbp]
\centering
\RADcompacttablestyle
\caption{Component ablations on MVTec-AD (\%)~\cite{zhang2026task}.}
\label{tab:ablation}
\begin{tabular}{ccccc}
\toprule
Multi-layer & Global Retrieval & Spatial Window & P-AP & P-F1 \\
\midrule
 & \checkmark & & 70.3 & 66.2 \\
 & \checkmark & \checkmark & 71.1 & 66.8 \\
\checkmark & & & 74.0 & 70.0 \\
\checkmark & \checkmark & & 75.0 & 70.8 \\
\rowcolor{radtablegray}
\checkmark & \checkmark & \checkmark & \textbf{75.6} & \textbf{71.3} \\
\bottomrule
\end{tabular}
\end{table}

\begin{table}[!htbp]
  \centering
\RADcompacttablestyle
  \caption{Same-backbone comparison with Dinomaly using DINOv3-B (\%, one seed)~\cite{zhang2026task}.}
  \label{tab:same_backbone}
  \setlength{\tabcolsep}{4pt}
  \begin{tabular}{lcccccc}
    \toprule
    \multicolumn{1}{c}{\multirow{2}{*}{Method}} & \multicolumn{3}{c}{MVTec-AD} & \multicolumn{3}{c}{MVTec-AD2} \\
    \cmidrule(lr){2-4} \cmidrule(lr){5-7}
    & P-AP & P-F1 & AUPRO & P-AP & P-F1 & AUPRO \\
    \midrule
    Dinomaly (DINOv3-B) & 72.9 & 70.3 & 94.7 & 28.3 & 34.9 & 55.0 \\
    \rowcolor{radtablegray}
    RAD-V2 (DINOv3-B) & \textbf{75.6} & \textbf{71.3} & \textbf{94.9} & \textbf{34.3} & \textbf{39.6} & \textbf{57.2} \\
    \bottomrule
  \end{tabular}
\end{table}

\begin{table}[!htbp]
  \centering
\RADcompacttablestyle
  \caption{RAD-V2 with different frozen ViT-B encoders on MVTec-AD (\%, $512^2\to448^2$, patch size $14^2$ for DINOv2 and $16^2$ otherwise; CL: contrastive, MIM: masked modeling)~\cite{zhang2026task}.}
  \label{tab:encoder-compact}
  \setlength{\tabcolsep}{4pt}
  \begin{tabular}{llccccc}
    \toprule
    Encoder & Pre-training & I-AUROC & P-AUROC & P-AP & P-F1 & AUPRO \\
    \midrule
    DeiT & Supervised & 98.0 & 97.0 & 70.1 & 68.7 & 91.3 \\
    MAE & MIM & 88.8 & 93.4 & 54.5 & 53.2 & 82.3 \\
    D-iGPT & MIM & 99.1 & 97.9 & 67.7 & 67.5 & 92.7 \\
    MoCoV3 & CL & 99.1 & 97.9 & 72.9 & 71.1 & 93.3 \\
    DINO & CL & 99.1 & 97.9 & 73.8 & 71.0 & 94.0 \\
    iBOT & CL+MIM & 99.2 & 98.4 & 74.1 & \textbf{72.3} & 94.5 \\
    DINOv2 & CL+MIM & \textbf{99.7} & 98.1 & 70.0 & 68.7 & \textbf{95.6} \\
    \rowcolor{radtablegray}
    DINOv3 (default) & CL+MIM & 99.6 & \textbf{98.5} & \textbf{75.6} & 71.3 & 94.9 \\
    \bottomrule
  \end{tabular}
\end{table}

\subsection{Hyperparameter Sensitivity, Memory Accounting, and Unseen Normals}
\label{sec:sensitivity}
\label{sec:unseen-normal}
\paragraph{Sensitivity}
Table~\ref{tab:mvtec_sensitivity} varies $K$, $\rho$, and the layer weights $w_\ell$ on MVTec-AD. Across $K$ from 5 to 200, the largest changes in I-AUROC, I-F1, P-AP, and P-F1 are 1.0\%, 1.3\%, 2.7\%, and 2.0\%. Across $\rho$ from 0 to 10, they are at most 0.7--0.8\%. The uniform weights $[1,1,1,1]$ stay close to the best weighted combination, $[4,1,1,1]$, which reaches 76.0\% P-AP against 75.6\%. These sweeps describe sensitivity on the MVTec-AD test set rather than a selection on separate validation data.

\paragraph{Memory accounting}
At $448^2$ input, each of the four layers yields $28^2=784$ patch tokens of 768 dimensions. One reference therefore occupies 9.20~MiB in fp32 and 4.60~MiB in fp16 when four \texttt{[CLS]} tokens are stored, or 9.19~MiB in fp32 with one. By this rule, the 1,348-reference filtered 3D-ADAM memory of Table~\ref{tab:3dadam} occupies 12.1~GiB in fp32~\cite{zhang2026task}. Measured footprints are 32.60~GiB in fp32 and 16.30~GiB in fp16 for MVTec-AD with 3,629 references and four \texttt{[CLS]} tokens (32.57 and 16.29~GiB with one), where fp16 storage changes all seven full-reference metrics by less than 0.01\% on an RTX~5090 (at most 0.0013\%); 11.92~GiB for RGB and 23.85~GiB for RGB+normal in fp16 for MVTec 3D-AD with 2,656 references; and 89.78~GiB in fp16 for Eyecandies RGB+normal with 10,000 references. On an Apple M5~Max, MVTec 3D-AD RGB+normal scoring takes 61.6, 115.9, 244.5, 454.1, and 957.1~ms per image at $K=10$, 50, 150, 300, and 600.

\paragraph{Conference-version compression and unseen normals}
In~\cite{zhang2026task}, coreset compression reduced the MVTec-AD memory from 32.6~GiB to 0.37~GiB with a small localization loss, as P-AUROC fell from 98.50\% to 98.06\%, P-AP from 75.60\% to 73.86\%, P-F1 from 71.30\% to 70.24\%, and AUPRO from 94.90\% to 94.75\%. On the official MVTec-AD unseen-normal subset~\cite{zhang2026task}, RAD assigned lower scores to unseen normal images than Dinomaly (0.0596 against 0.1724), with anomaly scores of 0.2069 against 0.2837, and reached a lower FPR at 95\% TPR (3.5\% against 9.9\%). The two methods used different backbones in that comparison; Sec.~\ref*{sec:fpr-high-recall} reports FPR95 against training-free baselines on shared queries, references, and evaluation region.

\begin{table}[!htbp]
\centering
\RADcompacttablestyle
\caption{Hyperparameter sensitivity on MVTec-AD (\%)~\cite{zhang2026task}. Default in bold: $K=150$, $\rho=1$, $w_\ell=[1,1,1,1]$.}
\label{tab:mvtec_sensitivity}
\setlength{\tabcolsep}{3.5pt}
\begin{tabular}{lcccc|lcccc}
\toprule
Setting & I-AUC & I-F1 & P-AP & P-F1 & Setting & I-AUC & I-F1 & P-AP & P-F1 \\
\midrule
$K=5$ & 98.6 & 97.7 & 72.9 & 69.3 & $w_\ell=[1,0,0,0]$ & 96.6 & 96.5 & 65.5 & 64.1 \\
$K=10$ & 99.1 & 98.1 & 74.1 & 70.1 & $w_\ell=[0,1,0,0]$ & 99.2 & 98.4 & 71.0 & 68.6 \\
$K=20$ & 99.3 & 98.4 & 74.8 & 70.7 & $w_\ell=[0,0,1,0]$ & 99.4 & 98.8 & 72.3 & 68.9 \\
$K=50$ & 99.4 & 98.7 & 75.3 & 71.1 & $w_\ell=[0,0,0,1]$ & 99.5 & 99.0 & 71.2 & 66.9 \\
$K=100$ & 99.5 & 98.8 & 75.5 & 71.2 & $\bm{w_\ell=[1,1,1,1]}$ & 99.6 & 99.0 & 75.6 & 71.3 \\
$\mathbf{K=150}$ & 99.6 & 99.0 & 75.6 & 71.3 & $w_\ell=[4,1,1,1]$ & 99.4 & 98.6 & 76.0 & 71.7 \\
$K=200$ & 99.5 & 98.9 & 75.6 & 71.3 & $w_\ell=[1,4,1,1]$ & 99.4 & 98.7 & 74.4 & 70.8 \\
\cmidrule(lr){1-5}
$\rho=0$ & 98.9 & 98.3 & 74.9 & 70.5 & $w_\ell=[1,1,4,1]$ & 99.5 & 98.8 & 74.2 & 70.4 \\
$\mathbf{\rho=1}$ & 99.6 & 99.0 & 75.6 & 71.3 & $w_\ell=[1,1,1,4]$ & 99.6 & 99.0 & 75.2 & 70.5 \\
$\rho=2$ & 99.5 & 98.9 & 75.5 & 71.2 & $w_\ell=[4,4,1,1]$ & 99.4 & 98.6 & 74.7 & 71.1 \\
$\rho=3$ & 99.5 & 98.9 & 75.5 & 71.2 & $w_\ell=[1,4,4,1]$ & 99.5 & 98.8 & 74.0 & 70.5 \\
$\rho=4$ & 99.4 & 98.9 & 75.4 & 71.2 & $w_\ell=[1,1,4,4]$ & 99.5 & 98.9 & 75.2 & 70.7 \\
$\rho=6$ & 99.3 & 98.8 & 75.3 & 71.1 & $w_\ell=[1,2,3,4]$ & 99.5 & 98.9 & 75.4 & 70.9 \\
$\rho=8$ / $10$ & 99.2/98.9 & 98.7/98.4 & 75.2/74.9 & 70.9/70.6 & $w_\ell=[4,3,2,1]$ & 99.4 & 98.6 & 74.9 & 71.2 \\
\bottomrule
\end{tabular}
\end{table}

\subsection{Class-Incremental Onboarding and Forgetting Details}
\label{sec:onboarding-details}
This subsection gives the protocol of the onboarding study in Sec.~\ref*{sec:onboarding} (Table~\ref*{tab:onboard}). The base detector covers nine MVTec 3D-AD categories in RGB, with 2,446 references and 1,085 test images. The onboarded category is \textit{tire}, the alphabetically last one, with 210 training images, 29 validation normals, and 25 normal and 87 anomalous test images. RAD-V2 uses the frozen DINOv3-B encoder (layers 4, 7, 10, and 12; $448^2$ input; fp16 memory; $K=150$; $\rho=1$) and appends the 210 encoded images without weight updates. On the RTX~5090, encoding takes 1.99~s and appending 1.42~s including start-up; accuracy matches the Apple M5~Max run to within $4\times10^{-5}$, and the fp16 memory grows from 10.98 to 11.92~GiB. Dinomaly uses its official code (DINOv2-reg ViT-B/14, $392^2$ crop, batch 16, seed~1). The nine-class base model and the ten-class retrained model each run for 10,000 steps (160,000 images). The two fine-tuned models start from the base model and run for 1,000 steps (16,000 images) at a learning rate of $2\times10^{-4}$ with hard mining ($p=0.9$), on \textit{tire} only or on all ten classes. Global retrieval on MVTec 3D-AD is class-pure (top-1 and top-150 class agreement 1.000), so all 1,085 base test scores are identical before and after the append (largest difference 0.0). The base means are 93.95 I-AUROC, 98.43 I-AP, 94.93 I-F1, 98.98 P-AUROC, 66.32 P-AP, 63.74 P-F1, and 96.72 AUPRO@30\% (per-class I-AUROC, P-AP, and AUPRO in Table~\ref{tab:onboard_perclass}). With $n=29$ validation normals, $\alpha=5\%$ gives the threshold $u_{(29)}=0.0657$, which raises no false alarm on the 25 test normals and detects 53 of the 87 anomalies, whereas $\alpha=1\%$ would require $k=30>n$ and thus has no finite threshold (Remark~\ref{rem:calibration}).

\begin{table}[!htbp]
  \centering
\RADcompacttablestyle
  \caption{Per-class onboarding results (\%) on MVTec 3D-AD (RGB only): RAD-V2 before (nine classes) and after appending 210 \textit{tire} images (AUPRO@30\%). All nine base categories remain identical to full precision.}
  \label{tab:onboard_perclass}
  \setlength{\tabcolsep}{4pt}
  \begin{tabular}{lccc|lccc}
    \toprule
    Class (before = after) & I-AUROC & P-AP & AUPRO & Class & I-AUROC & P-AP & AUPRO \\
    \midrule
    bagel & 98.35 & 79.24 & 98.59 & peach (before = after) & 99.38 & 82.37 & 99.60 \\
    cable\_gland & 96.72 & 64.89 & 98.94 & potato (before = after) & 81.47 & 60.61 & 98.98 \\
    carrot & 96.97 & 63.83 & 99.13 & rope (before = after) & 98.87 & 60.99 & 98.20 \\
    cookie & 89.67 & 73.76 & 94.71 & \textbf{Base mean (9)} & \textbf{93.95} & \textbf{66.32} & \textbf{96.72} \\
    dowel & 96.86 & 64.70 & 98.04 & \textit{tire} (before) & 48.00 & 1.43 & 61.71 \\
    foam & 87.31 & 46.52 & 84.31 & \textbf{\textit{tire} (after)} & \textbf{93.24} & \textbf{61.16} & \textbf{98.41} \\
    \bottomrule
  \end{tabular}
\end{table}

\FloatBarrier
\section{Cross-Instance Evaluation Details on CableInspect-AD}
\label{sec:power-grid-details}
This appendix details the official CableInspect-AD folds and the held-out-cable study of Sec.~\ref*{sec:cable-inspection}, covering protocol, calibration, retention under fixed thresholds, and box-/mask-based localization.

\subsection{Implementation and Hardware}
\label{sec:power-grid-implementation}
The official folds were run with PyTorch~2.8.0 (Python~3.11) on Apple silicon (MPS). All held-out-cable baselines, operating points, retention results, mask-based localization, and timings were run on one NVIDIA RTX~5090 (CUDA~13.0, PyTorch~2.11.0, fp32, TF32 off). On fixed check queries, RAD-V2 scores agree across the two back ends to within $10^{-6}$. RAD-V2 uses the frozen DINOv3 ViT-B/16 encoder at $448^2$ input with layers 4, 7, 10, and 12, $\rho=1$, and $K=\min(150,N)$; maps are upsampled to $256^2$ and smoothed with a $5\times5$ Gaussian kernel ($\sigma=1$), and the image score averages the top 1\% of pixels. This implementation stores one \texttt{[CLS]} token per reference, or 9.19~MiB in fp32, against 9.20~MiB with the four tokens assumed in Sec.~\ref*{sec:efficiency}. PatchCore--DINOv3 uses the same four layers with $3\times3$ aggregation, 1,024-D embeddings, a 1\% greedy coreset (3.06--3.67~MiB), and the maximum squared-Euclidean patch distance as score. Enhanced-PatchCore keeps its WRN50 RACM weights, $224^2$ input, layers 2 and 3, a 10\% coreset (45.94--55.12~MiB), and nine-neighbor reweighting~\cite{arodi2024cableinspect}.

\subsection{Official CableInspect-AD Folds and Qualitative Comparison}
\label{sec:cable-visual-audit}
Across all 4,798 images and the 116 official 100-shot folds (Table~\ref{tab:cable-by-cable}), RAD-V2 reaches $85.01\pm0.55$\% AUROC and $87.02\pm2.32$\% trapezoidal AUPR (mean $\pm$ sample SD over the three cable means). These values exceed the published Enhanced-PatchCore means by about 7\% and 3\%, while zero-shot CogVLM2~\cite{arodi2024cableinspect} reports higher ones; backbones and reference budgets differ, so the gaps do not isolate the matching mechanism. Across folds, AUROC ranges over 51.06--95.43\% on C01, 77.23--94.25\% on C02, and 78.36--91.81\% on C03; test images recur across folds.

\begin{table}[!htbp]
  \centering
\RADcompacttablestyle
  \caption{CableInspect-AD counts and RAD-V2 results on the official 100-shot folds. Counts give unique images per cable; AUROC and AUPR are fold means (\%).}
  \label{tab:cable-by-cable}
  \setlength{\tabcolsep}{5pt}
  \begin{tabular}{lccccc}
    \toprule
    Cable & Folds & Normal images & Anomalous images & AUROC & AUPR \\
    \midrule
    C01 & 40 & 893 & 1,161 & 84.57 & 85.84 \\
    C02 & 46 & 743 & 824 & 84.84 & 85.53 \\
    C03 & 30 & 523 & 654 & 85.62 & 89.69 \\
    \midrule
    Total counts / macro mean & 116 & 2,159 & 2,639 & \textbf{85.01} & \textbf{87.02} \\
    \bottomrule
  \end{tabular}
\end{table}

\begin{figure}[!htbp]
  \centering
  \includegraphics[width=.78\textwidth]{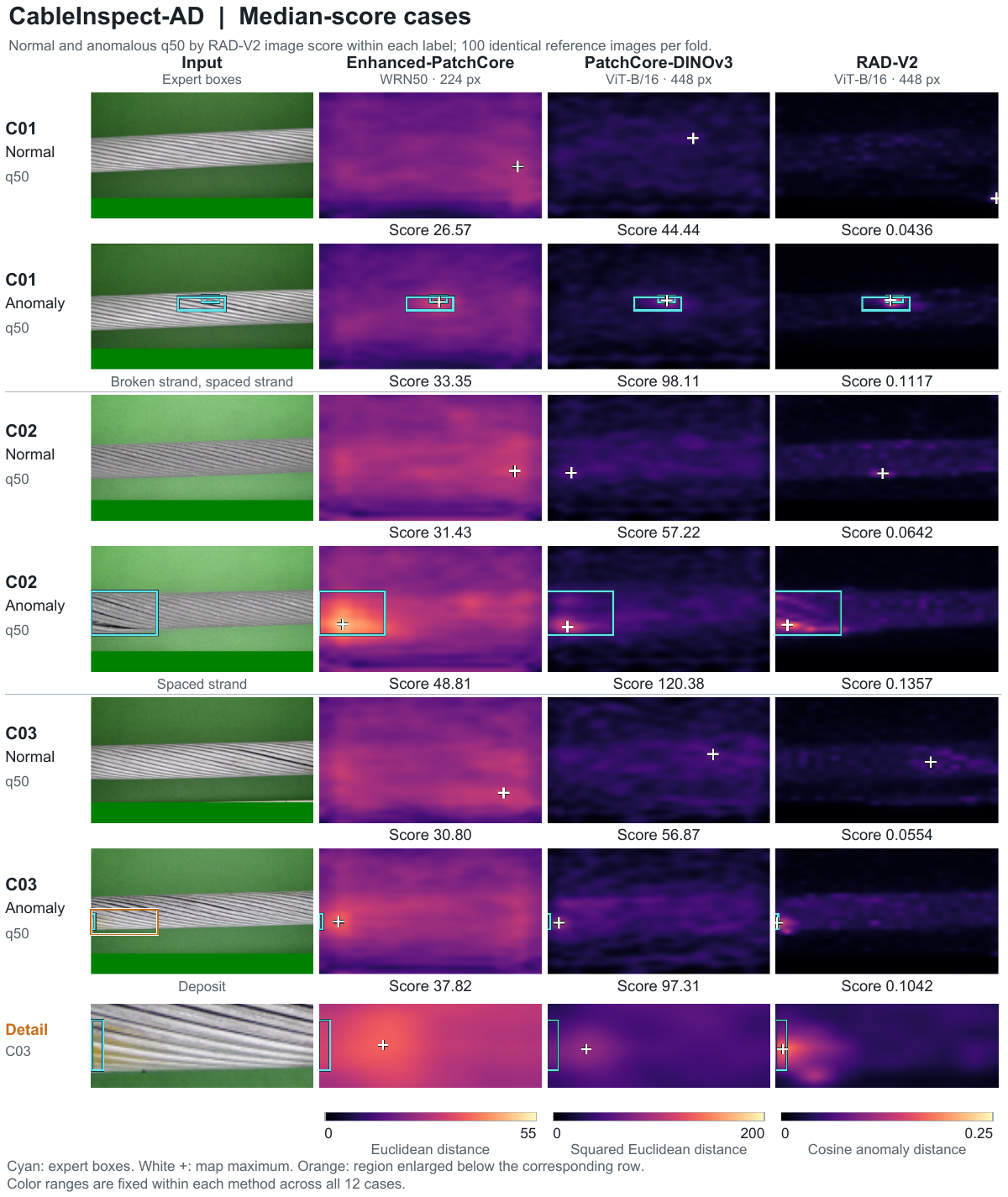}
  \caption{Matched-query comparison: one median-RAD-V2-score normal/anomalous pair per cable. Cyan outlines: expert boxes; white crosses: map maxima. Reference sets match and color scales are fixed per method. The in-figure count of 12 cases includes six difficult queries that are not shown.}
  \label{fig:cable-qualitative}
\end{figure}

Fig.~\ref{fig:cable-qualitative} compares Enhanced-PatchCore, PatchCore--DINOv3, and RAD-V2 on identical 100-image reference sets. For each cable, we take the middle fold in lexicographic order (anomaly IDs 27, 3, and 23) and show the normal and anomalous queries at the median RAD-V2 score ($q=0.5$). Raw-distance color ranges are fixed per method across all cases ($[0,55]$, $[0,200]$, and $[0,0.25]$). All three methods place the map maximum inside an expert box for the median C01 and C02 anomalies. For the C03 deposit at the image boundary, only RAD-V2's maximum does. On the difficult queries at the $q=0.9$ and $q=0.1$ quantiles (not shown), all three methods respond to a bright background line in a C01 normal image and miss a thin C02 scratch.

\subsection{Chronological Cross-Cable Protocol, Calibration, and Localization}
\label{sec:cable-transfer-protocol}
\label{sec:cable-normal-calibration}
\label{sec:cable-box-alignment}
\label{sec:cable-pixel}
\paragraph{Chronological split and baselines}
Each cable (C01--C03) is held out in turn. Within every cable, side, and recording pass, we sort images by frame index and assign the first 15\% to reference candidates, the next 35\% to calibration, and the final 50\% to testing, removing 5 frames on each side of every boundary. Reference and calibration images are normal only, and no file hash is shared across roles. This yields 107, 104, and 61 reference normals, 269, 201, and 148 calibration normals, and 2,314 unique test images, of which 1,195 are anomalous (normal/anomalous counts of 463/536 for C01, 393/362 for C02, and 263/297 for C03). Over five support seeds, 50 normal references per sibling cable stay fixed while 0, 1, 5, 10, or 20 nested target normals are appended. Table~\ref*{tab:cable-deploy} reports five-seed means for RAD-V2 and the PatchCore variants, averaged equally over cables and then over seeds, and a single run for Dinomaly (support seed~0, model seed~1). Dinomaly uses DINOv2-reg ViT-B/14 at $392^2$ input and is retrained from scratch for 10,000 steps at each budget, which takes 2,189.95--2,211.24~s; its model state occupies 564.61~MiB and its trainable checkpoint 234.35~MiB. At 1, 5, and 10 target references, RAD-V2 obtains $88.87\pm0.19$\%, $89.64\pm0.09$\%, and $90.22\pm0.15$\% AUROC, between the endpoints of 88.44\% and 90.69\% in Table~\ref{tab:cable-retention}. The corresponding values are $81.95\pm0.83$\%, $84.33\pm0.76$\%, and $85.36\pm0.89$\% for PatchCore--DINOv3 and $82.57\pm0.29$\%, $84.36\pm0.37$\%, and $85.20\pm0.26$\% for Enhanced-PatchCore. Across the five budgets, the mean trapezoidal AUPR rises from 91.09\% to 92.67\% for RAD-V2, from 75.08\% to 88.71\% for PatchCore--DINOv3, and from 84.36\% to 88.13\% for Enhanced-PatchCore. Video frames are correlated, and the three controlled specimens do not test transfer across sites.

\paragraph{Calibration and localization metrics}
For a nominal FPR $\alpha\in\{0.01,0.05\}$, the normal-only threshold is $u_{(k)}$ with $k=\lceil(n+1)(1-\alpha)\rceil$, and an image is flagged only if its score strictly exceeds it (Remark~\ref{rem:calibration}). A finite threshold needs $n\ge 99$ normals at 1\% and $n\ge 19$ at 5\%, which the target calibration sets (148--269 normals) and the pooled source sets (349--470) satisfy. At nominal 1\% with 20 target references, source calibration gives realized test FPR and recall of 3.24\% and 56.40\% for RAD-V2, 2.49\% and 41.21\% for PatchCore--DINOv3, and 1.96\% and 36.35\% for Enhanced-PatchCore; Table~\ref*{tab:cable-deploy}(b) gives the target-calibrated values. At nominal 5\% with target calibration, RAD-V2 has 4.22\% FPR and 64.14\% recall without target references and 6.55\% and 71.34\% with 20. PatchCore--DINOv3 has 3.31\% and 33.69\%, then 4.52\% and 56.75\%; Enhanced-PatchCore has 10.38\% and 52.65\%, then 7.27\% and 58.22\%. The box-peak hit rate in Table~\ref*{tab:cable-deploy}(a) is the share of the 1,195 anomalous test images whose smoothed-map maximum falls inside any rotated expert box. Pixel-level localization uses the 612 test images (292 anomalous, with 759 8-connected regions) whose segmentation masks match the box annotations, on masks area-resized to $256^2$ (Table~\ref{tab:cable-pixel}; Dinomaly appears in main-text Table~\ref*{tab:cable-deploy}). Without target references, RAD-V2 leads the memory-based methods on all four metrics. With 20 target references, it exceeds PatchCore--DINOv3 and Enhanced-PatchCore by 13.72\% and 18.41\% in AUPRO@5\% and by 10.33\% and 11.41\% in AUPRO@30\%, while its P-AP is comparable to that of PatchCore--DINOv3 (51.02\% against 51.21\%).

\begin{table}[!htbp]
  \centering
\RADcompacttablestyle
  \caption{Held-out-cable localization metrics (\%) on 612 expert-mask images (292 anomalous), $256\times256$ maps, five-seed means. Sample SDs are at most 1.34\%.}
  \label{tab:cable-pixel}
  \setlength{\tabcolsep}{4pt}
  \begin{tabular}{lcccccccc}
    \toprule
    \multicolumn{1}{c}{\multirow{2}{*}{Method}} & \multicolumn{4}{c}{0 target references} & \multicolumn{4}{c}{20 target references} \\
    \cmidrule(lr){2-5}\cmidrule(lr){6-9}
     & P-AUROC & P-AP & AUPRO@30\% & AUPRO@5\% & P-AUROC & P-AP & AUPRO@30\% & AUPRO@5\% \\
    \midrule
    \rowcolor{radtablegray}
    RAD-V2 & \textbf{96.07} & \textbf{44.74} & \textbf{87.86} & \textbf{62.26} & \textbf{97.36} & 51.02 & \textbf{89.36} & \textbf{66.02} \\
    PatchCore--DINOv3 & 82.46 & 31.45 & 50.38 & 26.27 & 95.08 & \textbf{51.21} & 79.03 & 52.30 \\
    Enhanced-PatchCore & 95.29 & 43.07 & 74.18 & 43.07 & 96.59 & 48.52 & 77.95 & 47.61 \\
    \bottomrule
  \end{tabular}
\end{table}

\subsection{Retention and Fixed Thresholds after Memory Updates}
\label{sec:cable-retention}
The two sibling cables keep their 50 references each while target normals are appended. RAD-V2 keeps every reference, whereas the PatchCore variants recompress their coresets at each update. Source ranking is preserved (Table~\ref{tab:cable-retention}), as RAD-V2's source AUROC changes by $+0.06\pm0.01$\%, decreasing in 16 of the 30 cable--seed pairs, with individual changes between $-0.27$\% and $+0.72$\%, against $-3.84$\% to $+2.51$\% for PatchCore--DINOv3. Because $K=150$ is at least the memory size of 120, every reference is retrieved, and appending never raised a RAD-V2 test score in any of the 225 combinations of target, seed, budget, and evaluated cable (Lemma~\ref{lem:deployed}(d)). Holding the zero-reference thresholds fixed therefore lowers both FPR and recall as scores fall (Table~\ref{tab:cable-frozen}). On the target cable at nominal 1\%, RAD-V2's FPR falls from 15.03\% to 2.89\% and its recall from 65.82\% to 55.17\%, and its source recall falls from 53.89\% to 53.11\%. Operating thresholds should thus be recalibrated on target normal data after every memory update (Remark~\ref{rem:calibration}).

\begin{table}[!htbp]
  \centering
\RADcompacttablestyle
  \caption{Target- and source-cable AUROC (\%) as target normals are appended; five-seed means. Final columns: paired 0$\to$20 change (mean $\pm$ SD) and decreased/increased counts across 30 source-cable--seed pairs.}
  \label{tab:cable-retention}
  \setlength{\tabcolsep}{4pt}
  \begin{tabular}{llccccccc}
    \toprule
    \multicolumn{1}{c}{Method} & \multicolumn{1}{c}{Evaluated} & 0 & 1 & 5 & 10 & 20 & Change & Pairs down/up \\
    \midrule
\rowcolor{radtablegray}
    RAD-V2 & Target & 88.44 & 88.87 & 89.64 & 90.22 & 90.69 & $+2.25\pm0.17$ & -- \\
\rowcolor{radtablegray}
        & Source & 91.13 & 91.13 & 91.14 & 91.17 & 91.19 & $+0.06\pm0.01$ & 16/14 \\
    \midrule
    PatchCore--DINOv3 & Target & 72.05 & 81.95 & 84.33 & 85.36 & 85.69 & $+13.64\pm1.77$ & -- \\
        & Source & 85.54 & 85.62 & 85.25 & 85.46 & 85.66 & $+0.12\pm0.61$ & 15/15 \\
    \midrule
    Enhanced-PatchCore & Target & 80.23 & 82.57 & 84.36 & 85.20 & 85.77 & $+5.54\pm0.88$ & -- \\
        & Source & 85.73 & 85.78 & 85.88 & 85.97 & 85.96 & $+0.23\pm0.06$ & 11/19 \\
    \bottomrule
  \end{tabular}
\end{table}

\begin{table}[!htbp]
  \centering
\RADcompacttablestyle
  \caption{Test FPR/recall (\%) after appending 0$\to$20 target references with source-calibrated thresholds frozen at zero references (five-seed means).}
  \label{tab:cable-frozen}
  \setlength{\tabcolsep}{4pt}
  \begin{tabular}{llcccc}
    \toprule
    \multicolumn{1}{c}{\multirow{2}{*}{Method}} & \multicolumn{1}{c}{\multirow{2}{*}{Evaluated}} & \multicolumn{2}{c}{Nominal 1\%} & \multicolumn{2}{c}{Nominal 5\%} \\
    \cmidrule(lr){3-4}\cmidrule(lr){5-6}
    & & FPR & Recall & FPR & Recall \\
    \midrule
\rowcolor{radtablegray}
    RAD-V2 & Source & 1.57$\to$1.43 & 53.89$\to$53.11 & 8.05$\to$7.46 & 75.18$\to$74.13 \\
\rowcolor{radtablegray}
        & Target & 15.03$\to$2.89 & 65.82$\to$55.17 & 46.86$\to$14.95 & 86.06$\to$75.82 \\
    \midrule
    PatchCore--DINOv3 & Source & 1.02$\to$0.97 & 36.03$\to$34.93 & 4.86$\to$4.85 & 56.76$\to$56.02 \\
        & Target & 33.73$\to$2.84 & 57.41$\to$40.45 & 50.89$\to$11.96 & 78.18$\to$58.01 \\
    \midrule
    Enhanced-PatchCore & Source & 0.32$\to$0.28 & 34.78$\to$34.31 & 7.29$\to$7.00 & 58.79$\to$58.45 \\
        & Target & 11.01$\to$1.61 & 41.68$\to$35.53 & 44.23$\to$24.31 & 74.71$\to$66.24 \\
    \bottomrule
  \end{tabular}
\end{table}

\FloatBarrier
\section{Multimodal and Geometric RAD-V2 Details}
\label{sec:rad3d-details}
This appendix details the RGB-D ablations and baselines, the point-cloud branches and ablations, frozen transfer, and stage timings that support Secs.~\ref*{sec:rad3d} and~\ref*{sec:modality-results}. For point clouds, O-AUROC and O-AP are object-level metrics and P-AUROC and P-AP (point AP in the main text) are point-level; elsewhere the P- prefix denotes pixel level.

\subsection{RGB-D Ablations}
\label{sec:rgbd-development-details}
\paragraph{Setting}
Table~\ref{tab:rgbd-ablation-full} reports the development ablations on MVTec 3D-AD with one unified memory, $K=150$, and $\rho=1$, on an Apple M5~Max. The modality and hyperparameter studies remove the supporting plane; the final setting keeps it and takes 238.4~ms per image with a 23.85~GiB fp16 memory. AUPRO@30\% in this table comes from RAD-V2's metric code.

\paragraph{Findings}
Among single geometric inputs, surface normals are best, with 94.05\% I-AUROC against 88.85\% for depth and 85.28\% for FPFH descriptors pooled onto the patch grid. Adding normals to RGB raises I-AUROC from 93.88\% to 97.32\%, and to 97.51\% with 71.87\% P-AP when the plane is kept. Both branches are cosine dissimilarities from one frozen encoder, and their anomaly-free score standard deviations are similar (0.0173 and 0.0143), so averaging raw scores matches z-scored fusion to within 0.03\% in I-AUROC and AUPRO. A foreground mask would miss 17.9\% of the defect pixels with the plane removed and 10.8\% with it kept, capping P-AUROC at 90.75\% and 91.60\%, so all RGB-D runs evaluate every pixel.

\paragraph{Encoder size and AUPRO implementations}
Table~\ref{tab:rgbd-encoders} varies the DINOv3 encoder in the final setting, with AUPRO from the official MVTec 3D-AD script used by BTF, M3DM~\cite{wang2023multimodal}, and CFM. ViT-S/16 reaches 96.12\% I-AUROC with half the memory (11.92~GiB), ViT-B/16 reaches 97.51\% I-AUROC and 71.87\% P-AP (23.85~GiB), and ViT-L/16 reaches 97.42\% and 72.69\% (31.79~GiB). Normals help every encoder, by 5.50\%, 3.63\%, and 3.23\% in I-AUROC. RAD-V2's AUPRO code gives higher values than the official script for the same maps (98.84\% against 97.72\% at 30\% FPR, and 79.91\% against 46.38\% at 1\%), so Table~\ref*{tab:rgbd} uses the official script for RAD-V2 and both reproductions.

\paragraph{Per-class results}
Table~\ref{tab:rgbd-perclass} lists per-class results under the frozen setting. On MVTec 3D-AD, normals raise I-AUROC most for \textit{foam} (87.31\% to 98.56\%), \textit{potato} (81.47\% to 94.81\%), and \textit{cookie} (89.67\% to 97.16\%). On Eyecandies they help most for \textit{CandyCane} (61.60\% to 85.28\%) but lower I-AUROC for five of the ten classes, including \textit{ChocolatePraline} (96.32\% to 90.56\%); \textit{HazelnutTruffle} is the weakest class with RGB+normal input (72.00\% I-AUROC, 66.08\% AUPRO@30\%).

\begin{table}[!htbp]
  \centering
\RADcompacttablestyle
  \caption{RGB-D ablations on MVTec 3D-AD (\%, unified memory, RAD-V2 AUPRO@30\%). Left: modalities/fusion ($K=150$, $\rho=1$, plane removed); right: RGB+normal raw mean.}
  \label{tab:rgbd-ablation-full}
  \setlength{\tabcolsep}{3.5pt}
  \begin{tabular}{llcccc|lcccc}
    \toprule
    Input & Setting & I-AUC & P-AUC & P-AP & AUPRO & RGB+normal (raw mean) & I-AUC & P-AUC & P-AP & AUPRO \\
    \midrule
    RGB & -- & 93.88 & 99.05 & 65.81 & 96.89 & $K=10$ & 94.98 & 99.46 & 64.55 & 98.26 \\
    normal & -- & 94.05 & 98.00 & 59.83 & 93.55 & $K=50$ & 96.97 & 99.53 & 69.40 & 98.53 \\
    depth & -- & 88.85 & 97.04 & 53.06 & 90.02 & $K=150,\rho=1$ (base) & 97.32 & 99.54 & 70.88 & 98.54 \\
    FPFH (grid) & -- & 85.28 & 97.26 & 42.44 & 67.66 & $K=300$ & 97.00 & 99.52 & 70.98 & 98.52 \\
    RGB+normal & raw & 97.32 & 99.54 & 70.88 & 98.54 & $K=600$ & 96.91 & 99.52 & 70.83 & 98.53 \\
    RGB+normal & z & 97.31 & 99.53 & 70.79 & 98.53 & $\rho=0$ & 92.30 & 99.39 & 58.36 & 97.85 \\
    RGB+normal & robust & 97.29 & 99.54 & 70.96 & 98.56 & $\rho=2$ & 97.44 & 99.53 & 71.67 & 98.57 \\
    RGB+depth & raw & 96.10 & 99.36 & 68.33 & 97.78 & all positions & 97.35 & 99.53 & 71.63 & 98.61 \\
    RGB+nrm+FPFH & raw & 96.31 & 99.55 & 67.86 & 98.48 & layer 12 only & 95.22 & 99.27 & 59.47 & 96.82 \\
    RGB+nrm+FPFH & z & 94.60 & 99.53 & 63.92 & 97.82 & layers 7, 10, 12 & 97.28 & 99.55 & 70.78 & 98.59 \\
    RGB+nrm+FPFH & robust & 94.15 & 99.52 & 62.87 & 97.63 & layers 3, 6, 9, 12 & 97.40 & 99.56 & 71.29 & 98.66 \\
    RGB+nrm+dep+FPFH & raw & 96.20 & 99.53 & 66.75 & 98.40 & $224\times224$ input & 95.15 & 99.15 & 51.13 & 96.44 \\
    RGB+nrm+dep+FPFH & z & 94.13 & 99.51 & 63.14 & 97.74 & plane kept (final) & \textbf{97.51} & \textbf{99.63} & \textbf{71.87} & \textbf{98.84} \\
    \bottomrule
  \end{tabular}
\end{table}

\begin{table}[!htbp]
  \centering
\RADcompacttablestyle
  \caption{Encoder size on MVTec 3D-AD (development set) with unified fp16 RGB+normal memory (final setting: $K=150$, $\rho=1$, raw mean fusion, supporting plane kept; official MVTec 3D-AD AUPRO script, \%). For ViT-L/16, layers 6, 12, 18, and 24 are fused.}
  \label{tab:rgbd-encoders}
  \setlength{\tabcolsep}{4pt}
  \begin{tabular}{llcccccc}
    \toprule
    Encoder & Input & I-AUROC & P-AUROC & P-AP & AUPRO@30\% & AUPRO@1\% & Memory (GiB) \\
    \midrule
    ViT-S/16 & RGB & 90.62 & 98.78 & 58.89 & 95.34 & 40.52 & \\
     & RGB+normal & 96.12 & 99.40 & 67.67 & 97.23 & 44.90 & 11.92 \\
    ViT-B/16 & RGB & 93.88 & 99.05 & 65.81 & 96.19 & 44.01 & \\
    \rowcolor{radtablegray}
     & RGB+normal & \textbf{97.51} & 99.63 & 71.87 & 97.72 & 46.38 & 23.85 \\
    ViT-L/16 & RGB & 94.19 & 99.31 & 67.40 & 96.76 & 44.94 & \\
     & RGB+normal & 97.42 & \textbf{99.73} & \textbf{72.69} & \textbf{97.93} & \textbf{47.17} & 31.79 \\
    \bottomrule
  \end{tabular}
\end{table}

\begin{table}[!htbp]
  \centering
\RADcompacttablestyle
  \caption{Per-class RGB-D results (\%) with one unified memory, final setting ($K=150$, $\rho=1$, supporting plane kept; official MVTec 3D-AD AUPRO script, Apple M5~Max). Unified and single-class memories give identical values on both datasets.}
  \label{tab:rgbd-perclass}
  \setlength{\tabcolsep}{3pt}
\resizebox{\textwidth}{!}{%
\begin{tabular}[t]{lccccc}
\toprule
\multicolumn{1}{c}{\multirow{2}{*}{MVTec 3D-AD (dev.)}} & RGB only & \multicolumn{4}{c}{RGB+normal (RAD-V2)} \\
\cmidrule(lr){2-2}\cmidrule(lr){3-6}
& I-AUROC & I-AUROC & P-AP & AUPRO@30\% & AUPRO@1\% \\
\midrule
bagel & 98.35 & 97.99 & 81.68 & 98.07 & 48.21 \\
cable\_gland & 96.72 & 97.26 & 64.73 & 97.64 & 45.59 \\
carrot & 96.97 & 99.02 & 74.63 & 98.27 & 48.76 \\
cookie & 89.67 & 97.16 & 78.13 & 95.78 & 42.40 \\
dowel & 96.86 & 97.23 & 62.29 & 97.44 & 42.39 \\
foam & 87.31 & 98.56 & 69.41 & 98.09 & 47.99 \\
peach & 99.38 & 99.71 & 87.59 & 98.33 & 50.01 \\
potato & 81.47 & 94.81 & 76.16 & 98.30 & 49.16 \\
rope & 98.87 & 99.73 & 63.19 & 97.84 & 44.90 \\
tire & 93.24 & 93.66 & 60.90 & 97.43 & 44.36 \\
\midrule
Mean & 93.88 & 97.51 & 71.87 & 97.72 & 46.38 \\
\bottomrule
\end{tabular}
\hspace{1.5em}%
\begin{tabular}[t]{lccccc}
\toprule
\multicolumn{1}{c}{\multirow{2}{*}{Eyecandies (frozen)}} & RGB only & \multicolumn{4}{c}{RGB+normal (RAD-V2)} \\
\cmidrule(lr){2-2}\cmidrule(lr){3-6}
& I-AUROC & I-AUROC & P-AP & AUPRO@30\% & AUPRO@1\% \\
\midrule
CandyCane & 61.60 & 85.28 & 42.58 & 95.93 & 37.27 \\
ChocolateCookie & 99.68 & 99.84 & 65.80 & 94.37 & 45.35 \\
ChocolatePraline & 96.32 & 90.56 & 63.55 & 87.90 & 38.98 \\
Confetto & 100.00 & 100.00 & 60.53 & 97.37 & 43.84 \\
GummyBear & 92.63 & 91.67 & 37.55 & 93.09 & 40.93 \\
HazelnutTruffle & 76.48 & 72.00 & 37.30 & 66.08 & 12.62 \\
LicoriceSandwich & 94.56 & 91.20 & 51.51 & 95.77 & 41.53 \\
Lollipop & 84.19 & 90.07 & 42.77 & 94.21 & 37.76 \\
Marshmallow & 100.00 & 100.00 & 64.82 & 98.02 & 46.63 \\
PeppermintCandy & 100.00 & 99.84 & 51.15 & 98.11 & 48.21 \\
\midrule
Mean & 90.55 & 92.05 & 51.76 & 92.09 & 39.31 \\
\bottomrule
\end{tabular}%
}
\end{table}

\subsection{RGB-D Baselines}
\label{sec:rgbd-baselines}
\paragraph{Setting}
BTF~\cite{horwitz2023back} and CFM~\cite{costanzino2024multimodal} were reproduced on an RTX~5090 with their official code and hyperparameters. MVTec 3D-AD uses the official plane removal, and Eyecandies uses CFM's conversion with the same 500 queries as RAD-V2. AUPRO uses the official MVTec 3D-AD script on each method's native $224^2$ maps.

\paragraph{Reproduction and unified variants}
On MVTec 3D-AD, the single-class checkpoints closely reproduce the published \mbox{I-AUROC}, with 95.82\% against 95.4\% for CFM and 87.44\% against 87.8\% for BTF (Table~\ref{tab:rgbd-other-access}). The unified runs pool all classes into one coreset of about 208,000 patches for BTF, or train one pair of mappings for CFM with the official schedules (250 epochs on MVTec 3D-AD and 50 on Eyecandies), which reaches 93.79\% on MVTec 3D-AD. On Eyecandies, for which no official checkpoints are released, our single-class CFM run with the official training script reaches 81.78\% \mbox{I-AUROC} against the published 88.1\%, with pixel-level metrics within 0.9\% of the published values. Table~\ref{tab:rgbd-crop} re-scores the BTF and CFM maps on RAD-V2's central $448/512$ crop at $256^2$. Cropping lowers their AUPRO and P-AUROC and changes P-AP by at most 0.54\%, so no comparison with RAD-V2 in Table~\ref*{tab:rgbd} changes.

\paragraph{Published multi-class and class-specific baselines}
In Table~\ref*{tab:rgbd}(a), UniMMAD~\cite{zhao2026unimmad} uses its per-dataset 10-category model (\textit{Ours/Speci.}), taking RGB and depth and averaging the top 0.1\% of full-frame $256^2$ pixel scores (vs.\ frozen RAD-V2's top 1\% on the central crop); its \mbox{P-F1} is 45.6\% on MVTec 3D-AD and 40.8\% on Eyecandies (vs.\ 68.34\% and 51.94\% for frozen RGB+normal RAD-V2, and 69.04\% and 59.30\% for row~$^\S$), and its cross-dataset model reports 95.9\% and 89.2\% AUPRO. On Eyecandies, the training lists of UniMMAD and CPMAD~\cite{zhao2026cpmad} contain 59 normal samples for \textit{Confetto}, 692 for \textit{ChocolateCookie}, and 1,000 for each other category (8,751 total), whereas RAD-V2 uses 1,000 per category (and M3DM~\cite{wang2023multimodal} uses a training subset); across the eight shared 1,000-reference categories, class-specific CPMAD averages 93.8\% \mbox{I-AUROC}, against 90.1\% for frozen RAD-V2 and 95.77\% for row~$^\S$. CPMAD takes full-frame $224^2$ inputs, reads the supplied Eyecandies surface normals directly (the frozen rows instead derive normals from depth after CFM's world-coordinate conversion, under which the sensor-facing sign rule of Sec.~\ref*{sec:rad3d-rgbd} flips normals across curved surfaces), and reports AUPRO@30\% to one decimal place (on MVTec 3D-AD, the 97.92\% of row~$^\S$ matches CPMAD's 97.9\% at one decimal). CFM+UCFB~\cite{long2026ucfb} trains one 10-category model per dataset, reporting 95.6\% and 84.0\% AUPRO with an unspecified FPR limit; its multi-class CFM baseline on Eyecandies (81.8\% \mbox{I-AUROC}) is close to our unified reproduction (81.13\%). With point clouds alone, class-specific CPMF~\cite{cao2024complementary} reports 95.15\% \mbox{I-AUROC} and 92.93\% AUPRO@30\% on MVTec 3D-AD.

\paragraph{Per-dataset protocol (row~$^\S$)}
Row~$^\S$ of Table~\ref*{tab:rgbd}(a) evaluates RAD-V2 under the baselines' per-dataset protocol without updating weights. Whereas the frozen rows keep the 2D pipeline ($448^2$ crop, top-1\% image score, depth-derived normals) to test transfer, every baseline is configured per dataset on full-frame inputs, UniMMAD averages the top 0.1\% of pixels, and CPMAD reads the supplied Eyecandies normals. On both datasets, row~$^\S$ keeps the frozen DINOv3 ViT-B/16 encoder, layers $\{4,7,10,12\}$, uniform layer weights $(1,1,1,1)$, $5\times 5$ Gaussian smoothing ($\sigma=1.0$), and raw equal-mean fusion ($w_{\mathrm{nrm}}=0.5$). It changes the input and readout conventions (native full-frame $512^2$ inputs with plane-kept depth-derived normals on MVTec 3D-AD and supplied normals on Eyecandies; maximum-pixel readout) and three inference settings ($\rho=2$; retrieval by RGB+normal \texttt{[CLS]} plus $0.5$-weighted $4\times 4$ pooled patches, 100.0\% same-category; $K=800$ instead of 150 on Eyecandies, with 10,000 references against 2,656). Because neither MVTec 3D-AD (normal-only validation) nor Eyecandies provides labeled anomalous validation data, a constraint shared by all per-dataset baselines, these settings were chosen on the 1,197 MVTec 3D-AD test images and 500 Eyecandies public test queries; row~$^\S$ is thus a protocol-matched reference, while all other comparisons use the frozen rows. Most of the gain over the frozen rows reflects protocol alignment and peak readout rather than fine-grained setting selection; switching the untouched frozen $448^2$ Eyecandies maps from top-1\% to peak readout alone raises \mbox{I-AUROC} from 92.05\% to 95.54\%. Five-value results follow the column order of Table~\ref*{tab:rgbd}(a). On MVTec 3D-AD, row~$^\S$ reaches 98.59\% \mbox{I-AUROC} (98.64\% top-0.1\%; fp32 agrees within 0.02\% at 98.60\%/99.73\%/72.95\%/97.92\%/47.32\%), and $\rho\in\{2,3,4,\text{all}\}$ stays flat (98.59--98.63\% \mbox{I-AUROC}, 98.64--98.65\% top-0.1\%, 99.73\% \mbox{P-AUROC}, 72.93--73.08\% \mbox{P-AP}, 97.92\% AUPRO@30\%, 47.32--47.38\% AUPRO@1\%; $\rho=3$ gives 98.63\%/72.98\%). On Eyecandies, row~$^\S$ ($K=800$) reaches 96.62\%/99.12\%/61.57\%/94.71\%/42.97\% (96.25\% top-0.1\%). Keeping MVTec 3D-AD's exact $K=150$ setting unchanged on Eyecandies (one identical configuration across both datasets) still yields 96.17\%/99.09\%/61.45\%/94.62\%/43.01\% (95.79\% top-0.1\%, matching or exceeding every baseline), and the baselines' 8,751-sample subset, dropping references more than 0.08 below the top-1 global similarity, gives 96.54\%/99.12\%/61.58\%/94.72\%/42.99\% (96.22\% top-0.1\%).

\begin{figure}[!htbp]
\centering
\includegraphics[width=0.78\linewidth]{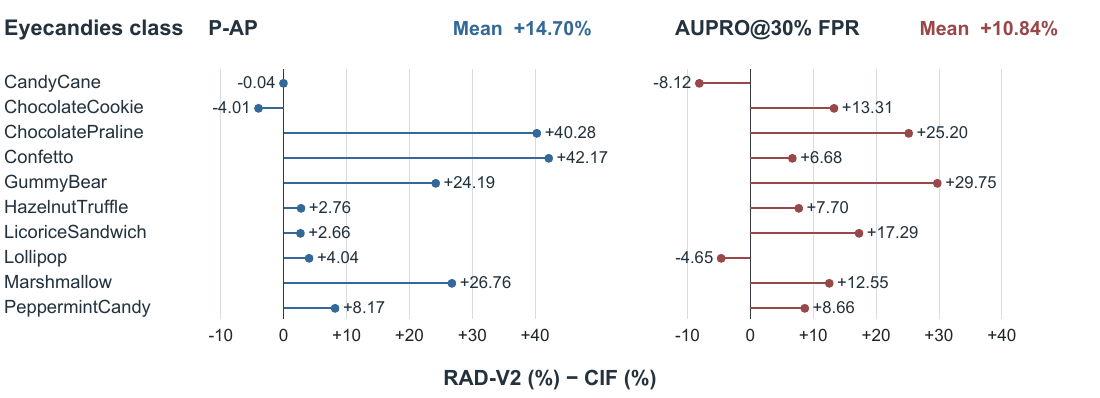}
\caption{Paired one-shot RGB-D localization on Eyecandies (RAD-V2 minus CIF, \%; positive favors RAD-V2; 10-class mean per panel).}
\label{fig:eyecandies-one-shot}
\end{figure}

\paragraph{MuSc-V2 and CIF}
MuSc-V2~\cite{li2025muscv2} scores each class's test pool transductively; we run it with seed~42 on the raw Eyecandies layout. Our runs give 88.16\% and 83.85\% I-AUROC on MVTec 3D-AD and Eyecandies, against the published 88.1\% and 83.9\% (Table~\ref{tab:rgbd-other-access}, which also lists its 3D-only variant). For the paired one-shot comparison on Eyecandies (Table~\ref*{tab:rgbd}(b)), RAD-V2 and CIF~\cite{lin2025cif} use the same single normal image per class, 500 queries, and central $256^2$ grid. In Fig.~\ref{fig:eyecandies-one-shot}, RAD-V2 is ahead in eight of the ten classes on each localization metric, by up to 42.17\% in P-AP on \textit{Confetto}.

\begin{table}[!htbp]
\centering
\RADcompacttablestyle
\caption{RGB-D comparisons with class-specific models (BTF/CFM single) or class-partitioned test-pool access (MuSc-V2, seed~42, RGB-D and 3D-only); official-code reproductions (\%, official MVTec 3D-AD AUPRO, native full-frame maps).}
\label{tab:rgbd-other-access}
\label{tab:server-musc-reference}
\setlength{\tabcolsep}{4pt}
\begin{tabular}{llccccc}
\toprule
\multicolumn{1}{c}{Dataset} & \multicolumn{1}{c}{Method} & I-AUROC & P-AUROC & P-AP & AUPRO@30\% & AUPRO@1\% \\
\midrule
MVTec 3D-AD & BTF, single & 87.44 & 99.20 & 40.47 & 96.01 & 38.54 \\
 & CFM, single & 95.82 & 99.29 & 58.09 & 97.07 & 45.45 \\
 & MuSc-V2, test pool & 88.16 & 99.03 & 54.65 & 96.12 & 41.33 \\
 & MuSc-V2 (3D only), test pool & 82.90 & 97.07 & 44.27 & 90.50 & 34.77 \\
\midrule
Eyecandies & BTF, single & 81.78 & 95.98 & 32.28 & 84.35 & 27.57 \\
 & CFM, single & 81.78 & 97.37 & 40.60 & 87.88 & 32.94 \\
 & MuSc-V2, test pool & 83.85 & 97.54 & 41.69 & 89.52 & 32.06 \\
 & MuSc-V2 (3D only), test pool & 69.26 & 89.82 & 21.40 & 69.19 & 16.69 \\
\bottomrule
\end{tabular}
\end{table}

\begin{table}[!htbp]
  \centering
\RADcompacttablestyle
  \caption{RGB-D baselines scored on the full frame / on RAD-V2's central $448/512$ crop (class means in \%; official MVTec 3D-AD AUPRO script). Cropping lowers baseline AUPRO/P-AUROC and shifts P-AP by at most 0.54\%.}
  \label{tab:rgbd-crop}
  \setlength{\tabcolsep}{5pt}
  \begin{tabular}{llcccc}
    \toprule
    Dataset & Method & P-AUROC & P-AP & AUPRO@30\% & AUPRO@1\% \\
    \midrule
    MVTec 3D-AD & BTF, unified & 98.99 / 98.78 & 39.62 / 40.15 & 95.61 / 94.90 & 38.30 / 35.88 \\
    MVTec 3D-AD & BTF, single & 99.20 / 98.98 & 40.47 / 41.01 & 96.01 / 95.26 & 38.54 / 36.06 \\
    MVTec 3D-AD & CFM, single & 99.29 / 99.06 & 58.09 / 57.93 & 97.07 / 96.67 & 45.45 / 44.34 \\
    MVTec 3D-AD & CFM, unified & 99.21 / 98.95 & 56.84 / 56.65 & 96.83 / 96.34 & 44.47 / 43.16 \\
    Eyecandies & BTF, single & 95.98 / 94.82 & 32.28 / 32.82 & 84.35 / 81.47 & 27.57 / 25.98 \\
    Eyecandies & CFM, unified & 97.37 / 96.57 & 40.22 / 40.38 & 88.07 / 85.75 & 32.86 / 31.75 \\
    \bottomrule
  \end{tabular}
\end{table}

\subsection{Point-Cloud Method Details}
\label{sec:pc-branches}
By default, each query $\mathcal{P}$ is registered to every reference $\mathcal{P}_i$ with RANSAC~\cite{fischler1981random} on 33-dimensional FPFH descriptors~\cite{rusu2009fast}, refined by point-to-plane ICP~\cite{besl1992method,chen1992object} (Sec.~\ref*{sec:rad3d-pc}). We use the deterministic single-threaded Open3D~\cite{zhou2018open3d} implementation with $10^5$ RANSAC iterations. Lengths are relative to the reference bounding-box diagonal $D$. The voxel size is $0.025D$ for registration and the global descriptor, $0.005D$ for the geo and fpfh branches, and $0.004D$ for rendering; the FPFH radius is 5 voxels, the fpfh matching radius $r$ is 1.5 voxels, and the crop distance is $\delta=0.03D$. We keep $K=3$ references and render $V=20$ orthographic normal views on a Fibonacci lattice, with $\rho=1$. An optional pose-invariant shortlist registers only the $M$ references with the highest cosine similarity of the global descriptor
\begin{equation}
\label{eq:pc-global}
g(\mathcal{P})=\frac{\mathbf{v}}{\|\mathbf{v}\|},
\qquad
\mathbf{v}=\Big[\operatorname*{mean}_{p\in\mathcal{P}} f(p);\ \operatorname*{std}_{p\in\mathcal{P}} f(p)\Big],
\end{equation}
where $f(p)$ is the FPFH descriptor of point $p$. With $M=3$ to 10 references on Real3D-AD, its best reference belongs to the query's class for only 44--76\% of the queries, so registering to every reference is the default. The optional geometric-distance and local-descriptor branches are
\begin{equation}
\label{eq:pc-geo}
S_{\mathrm{geo}}(p)=\min_{k\in\mathcal{N}_K(\mathcal{P})}\ \frac{1}{v_k}\min_{q\in\mathcal{P}_k}\big\|T_k\,p-q\big\|,
\end{equation}
\begin{equation}
\label{eq:pc-fpfh}
S_{\mathrm{fpfh}}(p)=\min_{k\in\mathcal{N}_K(\mathcal{P})}\Big(1-\max_{q\in\mathcal{Q}_r(T_k p;\,\mathcal{P}_k)}\big\langle \hat{f}(p),\hat{f}(q)\big\rangle\Big),
\end{equation}
where $v_k$ is the voxel size of $\mathcal{P}_k$, $\hat{f}$ is the $\ell_2$-normalized FPFH descriptor, and $\mathcal{Q}_r$ keeps up to 16 neighbors within $r$; the fpfh score is 1 if there is none. For the default rendering branch $S_{\mathrm{mv}}$ of~\textup{(\ref*{eq:pc-mv})}, references with fewer than 3 visible query points are skipped. The operator $\mathcal{H}_k$ fills the unseen points of $Q_k$ by inverse-distance interpolation over 3 neighbors, smooths over up to 8 neighbors, and interpolates back to the original points over 3 neighbors before the pointwise minimum is taken. Non-finite entries take the query's largest finite score, or 1.0 if there is none. Branch fusion is used only for geo+mv and the ablations. It standardizes each branch with leave-one-out statistics $\mu_b$ and $\sigma_b$ of its anomaly-free scores, computed over at most 200 references and recomputed after every append:
\begin{equation}
\label{eq:pc-fusion}
S(p)=\frac{1}{|\mathcal{B}|}\sum_{b\in\mathcal{B}}\frac{S_b(p)-\mu_b}{\sigma_b}.
\end{equation}
With transforms, crops, visibility, and interpolation held fixed, the cosine branches inherit Lemma~\ref{lem:deployed} and Proposition~\ref{prop:conditioning}, and~\eqref{eq:pc-geo} is Lipschitz with constant $1/\min_k v_k$. Occlusion breaks Lipschitz continuity in the raw point coordinates, and standardization rescales the Lipschitz constants by the factors $1/\sigma_b$.

\subsection{Point-Cloud Development Results}
\label{sec:pc-development-details}
On Real3D-AD~\cite{liu2023real3d} (12 classes, 48 360$^\circ$ normal references, 1,206 single-side test clouds, unified memory), Table~\ref{tab:pc-e5} evaluates the optional FPFH global-descriptor shortlist with geo+fpfh z-scored fusion on an Apple M5~Max. Small shortlists frequently miss the query's true class, as top-1 class agreement is only 0.442, 0.498, and 0.760 at $M=3, 5, 10$, whereas registering to all 48 references raises top-1 agreement to 0.998 and O-AUROC from 68.65\% to 79.55\%, matching the class-oracle memory (79.51\%) while increasing CPU cost from 3.91 to 18.10~s per sample; varying RANSAC iterations between $2\times10^4$ and $5\times10^5$ changes O-AUROC by at most 0.99\%. With the rendering branch, shortlist failure is concentrated in \textit{fish} and \textit{seahorse}, where exhaustive registration raises O-AUROC from 46.84\% to 100.00\% and from 50.84\% to 90.24\%.

\begin{table}[!htbp]
  \centering
\RADcompacttablestyle
  \caption{Real3D-AD shortlist/registration study: unified memory, geo+fpfh z-scored mean, $K=3$, voxel $0.008D$, $r=3$ voxels (single run with stochastic registration; CPU seconds per sample; AUROC and AP in \%). Top-1 is the fraction of best references from the correct class; the oracle registers only to the query class's four references.}
  \label{tab:pc-e5}
  \setlength{\tabcolsep}{5pt}
  \begin{tabular}{lcccccc}
    \toprule
    \multicolumn{1}{c}{Setting} & O-AUROC & O-AP & P-AUROC & P-AP & Top-1 & CPU (s) \\
    \midrule
    Shortlist $M=3$ & 61.58 & 60.95 & 69.96 & 15.09 & 0.442 & 4.07 \\
    Shortlist $M=5$ & 62.49 & 63.43 & 71.81 & 17.78 & 0.498 & 3.73 \\
    Shortlist $M=10$ & 68.65 & 69.14 & 82.38 & 27.55 & 0.760 & 3.91 \\
    All references ($M=48$, default) & 79.55 & 79.15 & 91.92 & 39.27 & 0.998 & 18.10 \\
    \midrule
    Class oracle (single-class memory) & 79.51 & 79.15 & 91.93 & 39.24 & 1.000 & 2.73 \\
    $M=10$, RANSAC $2\times10^4$ iterations & 68.63 & 69.23 & 81.80 & 27.76 & 0.761 & 3.73 \\
    $M=10$, RANSAC $5\times10^5$ iterations & 67.66 & 68.73 & 82.28 & 27.48 & 0.760 & 6.84 \\
    \bottomrule
  \end{tabular}
\end{table}

Table~\ref{tab:pc-e4} gives the complete branch, fusion, and component ablations with deterministic registration on an RTX~5090. The rendering branch (mv) has the highest development O-AUROC, 90.00\% at $V=20$ with 55.32\% point AP. Rendering normals rather than depth adds 19.54\%, cropping adds 6.12\%, and registering to every reference rather than an $M=10$ shortlist adds 13.41\%. Across the 12 classes, the frozen 20-view rendering branch ranges from 71.36\% O-AUROC (\textit{starfish}) to 100.00\% (\textit{diamond} and \textit{fish}). Relative to rendering alone at $V=12$, the geo+mv variant helps most on \textit{seahorse} (99.00\% against 90.24\%) and loses most on \textit{gemstone} (85.60\% against 93.44\%) and \textit{shell} (83.69\% against 90.22\%).

\begin{table}[!htbp]
  \centering
\RADcompacttablestyle
  \caption{Point-cloud branch, fusion, and component ablations on Real3D-AD (\%, unified memory). Base: all-ref registration, $K=3$, $V=12$ normal views with cropping, voxel $0.008D$, $r=3$ voxels. Frozen setting: $V=20$, voxels $0.004D$ (mv) and $0.005D$ (geo, fpfh), $r=1.5$.}
  \label{tab:pc-e4}
  \setlength{\tabcolsep}{3pt}
  \resizebox{\linewidth}{!}{%
  \begin{tabular}{llcccc|llcccc}
    \toprule
    Branches & Fusion/setting & O-AUC & O-AP & P-AUC & P-AP & Branches & Setting & O-AUC & O-AP & P-AUC & P-AP \\
    \midrule
    geo & -- & 82.61 & 79.85 & 88.12 & 38.55 & mv & shortlist $M=10$ & 75.91 & 75.74 & 86.60 & 32.92 \\
    fpfh & -- & 74.18 & 74.43 & 88.76 & 27.17 & mv & depth views & 69.78 & 71.65 & 90.56 & 36.67 \\
    mv (default) & -- & 89.32 & 89.37 & 96.41 & 54.75 & mv & no cropping & 83.20 & 84.67 & 95.17 & 50.45 \\
    geo+fpfh & z mean / max & 79.54/75.25 & 78.20/74.93 & 91.62/90.31 & 37.78/31.14 & mv & $V=6$ / $V=20$ & 88.75/90.00 & 88.77/89.79 & 95.94/96.49 & 52.23/55.32 \\
    geo+mv & z mean & 88.49 & 85.87 & 96.40 & 57.65 & mv & $K=1$ / $K=5$ & 89.24/89.48 & 88.99/89.53 & 96.20/96.46 & 53.58/55.26 \\
    geo+mv & z max / robust & 87.88/88.31 & 86.31/85.45 & 96.35/96.38 & 53.78/57.51 & geo+mv & $K=1$ / $K=5$ & 87.83/89.34 & 84.66/87.26 & 95.99/96.51 & 54.54/58.25 \\
    fpfh+mv & z mean / max & 86.17/87.23 & 84.57/85.69 & 95.58/96.23 & 50.86/52.06 & fpfh & $r=1.5$ / $r=6$ & 77.78/74.35 & 77.57/74.58 & 90.20/88.67 & 33.63/27.14 \\
    geo+fpfh+mv & z mean / max & 86.77/86.90 & 84.34/85.09 & 95.88/96.23 & 54.10/52.07 & geo & vox $0.005D$/$0.012D$ & 83.13/81.15 & 80.17/79.00 & 86.48/89.02 & 37.38/38.78 \\
    geo+fpfh+mv & robust mean & 86.18 & 83.83 & 95.71 & 52.74 & geo+fpfh & vox $0.005D$/$0.012D$ & 82.72/70.16 & 80.45/71.38 & 92.75/87.60 & 43.81/27.23 \\
    \midrule
    \multicolumn{6}{l|}{\emph{Frozen ($V=20$, vox $0.004D$ mv / $0.005D$ geo, fpfh, $r=1.5$):}} & \cellcolor{radtablegray}\textbf{mv (default)} & \cellcolor{radtablegray}-- & \cellcolor{radtablegray}\textbf{90.00} & \cellcolor{radtablegray}\textbf{89.79} & \cellcolor{radtablegray}\textbf{96.49} & \cellcolor{radtablegray}55.32 \\
    geo / fpfh & -- & 83.13/82.49 & 80.17/79.71 & 86.48/92.94 & 37.38/41.46 & \cellcolor{radtablegray}geo+mv & \cellcolor{radtablegray}z mean & \cellcolor{radtablegray}88.91 & \cellcolor{radtablegray}85.75 & \cellcolor{radtablegray}96.33 & \cellcolor{radtablegray}\textbf{57.88} \\
    \bottomrule
  \end{tabular}}
\end{table}

\subsection{Frozen Point-Cloud Transfer and Stage Timings}
\label{sec:white-server-results}

Table~\ref{tab:pc-frozen-transfer} evaluates the settings frozen on Real3D-AD (registration to every reference, $K=3$, $V=20$ normal views, voxels of $0.004D$ for rendering and $0.005D$ for the geo and fpfh branches, seed~1) on two further datasets that played no part in their selection. Anomaly-ShapeNet v2 has 40 classes, 160 references, and 1,312 test clouds. For MulSen-AD~\cite{li2025mulsen} we use the single-3D label protocol, with 15 classes, 1,391 references, and 644 test clouds, of which 342 have point-cloud anomalies. The unified (class-agnostic) and single (class-oracle) memories differ in O-AUROC by only 0.01\% on Anomaly-ShapeNet, where top-1 class agreement is 0.981, and by 1.23\% on MulSen-AD, where it is 0.854. Table~\ref{tab:pc-frozen-fewshot} reports frozen few-shot results on Real3D-AD over three support seeds, with $K=\min(3,\text{shots})$ and all 1,206 test clouds. The rendering branch reaches $81.73\pm0.69$\% O-AUROC with one reference per class, which already exceeds full-reference Reg3D-AD and MC3D-AD, and $87.45\pm0.93$\% with two.

\begin{table}[!htbp]
\centering
\RADcompacttablestyle
\caption{Frozen point-cloud transfer (class means \%, seed~1). Settings selected on Real3D-AD; mv is default, geo+mv the variant. Single uses query class labels; unified is class-agnostic.}
\label{tab:pc-frozen-transfer}
\setlength{\tabcolsep}{5pt}
\begin{tabular}{lllcccc}
\toprule
\multicolumn{1}{c}{Dataset} & \multicolumn{1}{c}{Memory} & \multicolumn{1}{c}{Score} & O-AUROC & O-AP & P-AUROC & P-AP \\
\midrule
Real3D-AD (dev.) & unified / single & mv & 90.00 / 89.98 & 89.79 / 89.83 & 96.49 / 96.54 & 55.32 / 54.92 \\
 & unified / single & geo+mv & 88.91 / 88.67 & 85.75 / 85.52 & 96.33 / 96.34 & 57.88 / 57.54 \\
\midrule
Anomaly-ShapeNet v2 (40 cls.) & unified / single & mv & 92.93 / 92.92 & 94.07 / 94.04 & 98.03 / 98.04 & 64.78 / 64.71 \\
 & unified / single & geo+mv & 97.05 / 97.23 & 98.12 / 98.40 & 98.39 / 98.41 & 81.34 / 81.61 \\
\midrule
MulSen-AD (point clouds) & unified / single & mv & 92.67 / 93.90 & 92.13 / 92.83 & 92.69 / 94.11 & 35.28 / 35.48 \\
 & unified / single & geo+mv & 94.29 / 95.38 & 93.11 / 93.39 & 91.38 / 92.52 & 27.78 / 29.48 \\
\bottomrule
\end{tabular}
\end{table}

\begin{table}[!htbp]
\centering
\RADcompacttablestyle
\caption{Real3D-AD frozen few-shot results: mean $\pm$ sample SD over support seeds 1, 2, and 3 (\%, unified memory, mv score, development dataset).}
\label{tab:pc-frozen-fewshot}
\setlength{\tabcolsep}{6pt}
\begin{tabular}{ccccc}
\toprule
Shots/class & O-AUROC & O-AP & P-AUROC & P-AP \\
\midrule
1 & $81.73\pm0.69$ & $78.81\pm0.41$ & $90.21\pm0.90$ & $28.45\pm3.08$ \\
2 & $87.45\pm0.93$ & $86.26\pm0.75$ & $95.67\pm0.79$ & $43.89\pm1.63$ \\
\bottomrule
\end{tabular}
\end{table}

\paragraph{Isolated stage timings}
Table~\ref{tab:server-costs} reports stage timings measured in isolation on the RTX~5090, with fp32 encoding and fp16 storage. The RGB-D timings sum the scoring loops of both modalities (encoding, patch matching, map projection, and transfer to the host) and exclude memory construction, precomputed retrieval, and data loading; the combined RGB+normal memory occupies 23.85~GiB at every $K$. The point-cloud timings disable registration caching and use 30 CPU registration workers and four multi-view rendering workers. They are per-job means over 1,206 test clouds and 48 calibration clouds, so concurrent jobs do not sum to a serial latency. The timing run reproduces the 90.00\% O-AUROC of the rendering branch.

\begin{table}[!htbp]
\centering
\RADcompacttablestyle
\caption{Isolated stage timings on one RTX~5090. RGB-D: MVTec 3D-AD loop time (ms/img) and official-script metrics (\%). Point clouds: Real3D-AD (48 references), registration cache disabled.}
\label{tab:server-costs}
\begin{tabular}{lcccc}
\toprule
\multicolumn{1}{c}{RGB-D $K$} & Loop ms/image & I-AUROC & P-AP & AUPRO@30\% \\
\midrule
50 & 46.66 & 97.35 & 70.40 & 97.69 \\
150 (frozen) & 71.12 & 97.51 & 71.87 & 97.72 \\
600 & 219.99 & 97.08 & 71.75 & 97.69 \\
\midrule
\multicolumn{5}{l}{Point-cloud stage measurements (seconds; 48 references)} \\
\multicolumn{3}{l}{Reference preparation (total elapsed) / CPU reg.+geo+fpfh (mean job) / MV render+score (mean job)} & \multicolumn{2}{r}{10.41 / 24.18 / 11.65} \\
\bottomrule
\end{tabular}
\end{table}

\subsection{Point-Cloud Memory and Trained Baselines}
\label{sec:pc-baselines}
\label{sec:mc3d-comparator}
\paragraph{Memory-based baselines}
Table~\ref{tab:pc-baselines} evaluates the PatchCore-FPFH, PatchCore-PMAE, and Reg3D-AD baselines of Real3D-AD~\cite{liu2023real3d}. Anomaly-ShapeNet v2 clouds are scaled by 36.73 to match the millimeter units of Real3D-AD, and all runs use the RTX~5090. \emph{Single} is the official per-class protocol; \emph{unified} and \emph{unified}-\allowbreak\emph{M10k} are class-agnostic, with one registration template and a pooled coreset of 10,000 points per class (\emph{unified}) or 10,000 points in total (\emph{M10k}). In the single protocol on Real3D-AD, our O-AUROC is within 2.4\% of the published values for the two PatchCore variants (57.57\% against 59.3\%, and 57.05\% against 59.4\%) and 4.1\% below the published value for Reg3D-AD (66.35\% against 70.4\%). Without class labels, Reg3D-AD and PatchCore-PMAE fall to chance (50--53\% O-AUROC), because registration to one template of the wrong class gives low fitness (0.33--0.60, against 0.74--1.0 for the query's own class), and PatchCore-FPFH loses 3.9\% and 18.3\% in O-AUROC on the two datasets. RAD-V2 instead ranks all references by registration fitness, avoiding this failure.

\begin{table}[!htbp]
  \centering
\RADcompacttablestyle
  \caption{Point-cloud memory baselines (\%, class means). Single uses class labels; unified/M10k are class-agnostic. Anomaly-ShapeNet v2 baselines use $36.73\times$ scaling; RAD-V2 uses frozen $V=20$ mv.}
  \label{tab:pc-baselines}
  \setlength{\tabcolsep}{3pt}
  \begin{tabular}{llcccccccc}
    \toprule
    \multicolumn{1}{c}{\multirow{2}{*}{Method}} & \multicolumn{1}{c}{\multirow{2}{*}{Protocol}} & \multicolumn{4}{c}{Real3D-AD (development)} & \multicolumn{4}{c}{Anomaly-ShapeNet v2 (frozen transfer)} \\
    \cmidrule(lr){3-6}\cmidrule(lr){7-10}
    & & O-AUROC & O-AP & P-AUROC & P-AP & O-AUROC & O-AP & P-AUROC & P-AP \\
    \midrule
    PatchCore-FPFH & single & 57.57 & 56.84 & 57.12 & 6.98 & 82.68 & 85.77 & 84.21 & 33.67 \\
    PatchCore-PMAE & single & 57.05 & 59.47 & 62.56 & 5.79 & 61.41 & 66.64 & 62.36 & 3.12 \\
    Reg3D-AD & single & 66.35 & 66.77 & 67.74 & 9.69 & 72.31 & 75.51 & 65.70 & 5.39 \\
    \midrule
    PatchCore-FPFH & unified/M10k & 53.66/54.68 & 52.55/53.14 & 65.62/57.09 & 5.93/4.10 & 64.36/65.05 & 70.31/70.75 & 73.83/69.49 & 11.06/5.83 \\
    PatchCore-PMAE & unified/M10k & 50.91/50.74 & 54.08/53.77 & 51.03/50.66 & 1.74/1.72 & 53.24/52.80 & 61.46/60.63 & 52.29/50.41 & 1.82/1.66 \\
    Reg3D-AD & unified/M10k & 49.98/50.00 & 53.35/52.89 & 50.49/50.11 & 1.68/1.66 & 52.76/52.26 & 61.08/60.24 & 52.32/50.59 & 1.92/1.76 \\
    \midrule
\rowcolor{radtablegray}
    RAD-V2 (Ours) & unified & \textbf{90.00} & \textbf{89.79} & \textbf{96.49} & \textbf{55.32} & \textbf{92.93} & \textbf{94.07} & \textbf{98.03} & \textbf{64.78} \\
    \bottomrule
  \end{tabular}
\end{table}

\paragraph{Trained MC3D-AD comparator}
Table~\ref*{tab:pc-transfer-main} includes our reproduction of MC3D-AD~\cite{cheng2025mc3d}. One model is trained per dataset with seed~42, for 1,000 epochs on Real3D-AD and Anomaly-ShapeNet v2 and for 786 epochs on MulSen-AD ($\approx 1.09\text{M}$ iterations, stopped under the compute budget), and the final weights are evaluated without selection on test performance. We keep its native components, namely a registration template chosen with the query's class, CUDA farthest-point sampling, nearest-center score propagation, and 511-point mean smoothing. Scores are evaluated against full-resolution point masks.

\FloatBarrier
\section{Normal-Only Calibration and High-Recall Tail Behavior}
\label{sec:extended-analyses}
\subsection{The Calibration Boundary}
\label{sec:calibration-details}
\begin{remark}[Calibration boundary]
\label{rem:calibration}
The score and mean-gap bounds do not locate the normal-score distribution of a new domain. For a fixed detector, take $n$ calibration-normal scores and the threshold $u_{(k)}$ with $k=\lceil(n+1)(1-\alpha)\rceil$; a sample is flagged iff its score exceeds $u_{(k)}$. If calibration and test scores are exchangeable, the false-positive probability is at most $\alpha$ marginally over calibration sets and test normals. A finite threshold of this form needs $k\le n$, i.e.\ $n\ge1/\alpha-1$, which means 99 normals at $\alpha=1\%$ and 19 at $5\%$. A different, more conservative threshold gives a confidence statement. For i.i.d.\ normal scores from a continuous distribution, using the maximum $u_{(n)}$ yields $P(\mathrm{FPR}>\alpha)=(1-\alpha)^n$. Thus 299 normals at $1\%$, or 59 at $5\%$, suffice for 95\% confidence when the maximum is used; these counts do not confer that confidence on the marginal threshold $u_{(k)}$. Temporal dependence in video data can invalidate either set of assumptions.
\end{remark}
Threshold transfer therefore needs validation on the target domain. Memory updates also warrant validation. When an append only enlarges the candidate sets with the scoring rule otherwise fixed (for instance, when every reference is retrieved), Lemma~\ref{lem:deployed}(d) implies that every anomaly score can only fall or stay fixed. On the same test distribution, a previously valid FPR upper bound then remains valid at the old threshold, but recall may fall. With $K<N$, candidate replacement gives no such monotonicity guarantee. Recalibration on representative target normals may be needed to restore the intended operating point. Sec.~\ref*{sec:cable-inspection} evaluates these operating-point effects in the held-out-cable study, including false-positive rates and recall.

\begingroup

\subsection{False-Positive Control at High Recall with Full Target-Category References}
\label{sec:fpr-complete}
This study complements the normal-only calibration of Sec.~\ref*{sec:calibration}. Table~\ref{tab:fpr-sensitivity} reports I-FPR, with normal images as negatives, and P-FPR, with the normal pixels of all images as negatives, at 90\%, 95\%, and 99\% TPR on all 15 \mbox{MVTec-AD} and 12 VisA categories with full target-category memories. Tied scores are grouped, and thresholds are not interpolated. AUPIMO~\cite{bertoldo2024aupimo}, reported in main-text Table~\ref*{tab:fpr-full}, integrates per-image recall over normal-image pixel FPRs from $10^{-5}$ to $10^{-4}$ on a logarithmic axis and is macro-averaged on a 0--100 scale. All methods share the queries, the references, and the physical region of the $224^2$ center crop, evaluated on a $256^2$ grid, and keep their native encoders and image scores, with WRN50 for PatchCore, DINOv2-S for AnomalyDINO, DINOv2-G for SubspaceAD, and DINOv3-B for RAD-V2. RAD-V2 keeps the full-reference settings of Table~\ref{tab:protocol-configurations} on each target category's memory.

\begin{table}[!htbp]
\centering
\RADcompacttablestyle
\caption{Sensitivity to target recall with full target-category references (FPR \%, $\downarrow$).}
\label{tab:fpr-sensitivity}
\setlength{\tabcolsep}{5pt}
\begin{tabular}{@{}llcccccc@{}}
\toprule
\multicolumn{1}{@{}c}{\multirow{2}{*}{Dataset}} & \multicolumn{1}{c}{\multirow{2}{*}{Method}} & \multicolumn{3}{c}{I-FPR $\downarrow$} & \multicolumn{3}{c}{P-FPR $\downarrow$} \\
 & & TPR90 & TPR95 & TPR99 & TPR90 & TPR95 & TPR99 \\
\midrule
MVTec-AD & PatchCore \RADvenue{CVPR 2022} & 1.56 & 5.06 & 22.37 & 4.23 & 6.73 & 17.19 \\
MVTec-AD & AnomalyDINO \RADvenue{WACV 2025} & 1.62 & 3.51 & 14.83 & 5.93 & 9.76 & 20.36 \\
MVTec-AD & SubspaceAD \RADvenue{CVPR 2026} & 1.91 & 5.19 & 13.51 & 5.61 & 8.24 & \textbf{16.18} \\
\rowcolor{radtablegray}
MVTec-AD & RAD-V2 \RADvenue{Ours} & \textbf{0.74} & \textbf{3.50} & \textbf{9.93} & \textbf{3.93} & \textbf{6.63} & 16.61 \\
VisA & PatchCore \RADvenue{CVPR 2022} & 14.11 & 20.16 & 34.98 & 4.10 & 6.38 & 15.96 \\
VisA & AnomalyDINO \RADvenue{WACV 2025} & 5.66 & 11.08 & 28.04 & 2.58 & 14.01 & 26.95 \\
VisA & SubspaceAD \RADvenue{CVPR 2026} & \textbf{4.52} & 7.98 & \textbf{19.45} & 2.39 & 6.13 & 14.71 \\
\rowcolor{radtablegray}
VisA & RAD-V2 \RADvenue{Ours} & 4.72 & \textbf{7.50} & 23.46 & \textbf{2.21} & \textbf{3.73} & \textbf{10.92} \\
\bottomrule
\end{tabular}
\end{table}

RAD-V2 achieves the lowest MVTec-AD I-FPR and VisA P-FPR at all three recall levels, including 9.93\% and 10.92\% at 99\% TPR, while SubspaceAD leads in MVTec-AD P-FPR at 99\% TPR and VisA I-FPR at 90\% and 99\% TPR.
\par\endgroup

\FloatBarrier
\section{Fixed-Auxiliary Any-Shot Results}
\label{sec:anyshot-diagnostics}
For each target category $c$, we fix the normal references of all other categories and vary the target budget $b$. Queries are scored independently, and at $b=0$ there are neither target calibration normals nor access to a test pool (Sec.~\ref*{sec:anyshot}).

\subsection{RGB-D and Point-Cloud Target Budgets}
\label{sec:anyshot-rgbd}
Each of the ten Eyecandies categories has 1,000 normal training images. For each target category, the memory holds the 9,000 references of the other categories plus $b\in\{0,1,5,1000\}$ target references, and we evaluate 50 test images per class with the frozen setting (layers 4, 7, 10, and 12; $K=150$; $\rho=1$). At $b=1$ and $b=5$, results are averaged over two support seeds. Table~\ref{tab:anyshot-rgbd} links these budgets to the full-coverage results of Table~\ref*{tab:rgbd}(a). Table~\ref{tab:anyshot-pc} gives the Anomaly-ShapeNet results over 40 classes with seed~1, where O-AUROC rises sharply from $b=0$ to $b=1$ and $b=2$.

\begin{table}[!htbp]
\centering
\RADcompacttablestyle
\caption{Eyecandies fixed-auxiliary any-shot results (\%, 10-class means; mean $\pm$ SD over two seeds at $b=1,5$). AUPRO: native / MVTec AUPRO@30\%.}
\label{tab:anyshot-rgbd}
\setlength{\tabcolsep}{3pt}
\resizebox{\linewidth}{!}{%
\begin{tabular}{lcccccccc}
\toprule
Input & $b$ & I-AUROC & I-AP & I-F1 & P-AUROC & P-AP & P-F1 & AUPRO (nat./MVTec) \\
\midrule
RGB & 0 & 56.04 & 59.28 & 67.70 & 92.63 & 10.67 & 14.05 & 73.30 / 73.59 \\
RGB & 1 & $69.46\pm0.01$ & $70.74\pm0.02$ & $73.54\pm0.02$ & $96.30\pm0.20$ & $29.13\pm0.76$ & $32.97\pm0.90$ & $84.86\pm0.49$ / $84.61\pm0.49$ \\
RGB & 5 & $77.47\pm0.48$ & $78.44\pm0.21$ & $78.59\pm0.08$ & $97.04\pm0.14$ & $42.95\pm1.42$ & $44.61\pm1.03$ & $87.46\pm0.37$ / $87.05\pm0.33$ \\
RGB & Full & 90.55 & 91.92 & 89.00 & 98.25 & 55.79 & 55.76 & 91.94 / 91.38 \\
\midrule
RGB+normal & 0 & 60.53 & 64.53 & 69.37 & 91.53 & 15.28 & 19.61 & 71.42 / 71.45 \\
RGB+normal & 1 & $69.63\pm0.91$ & $71.02\pm1.64$ & $72.19\pm0.42$ & $95.63\pm0.20$ & $26.96\pm2.08$ & $31.65\pm2.04$ & $82.94\pm0.44$ / $82.85\pm0.39$ \\
RGB+normal & 5 & $74.09\pm0.26$ & $75.86\pm0.95$ & $76.50\pm0.82$ & $96.71\pm0.18$ & $34.64\pm0.48$ & $36.84\pm0.45$ & $86.91\pm0.42$ / $86.66\pm0.32$ \\
RGB+normal & Full & 92.05 & 93.17 & 88.65 & 98.31 & 51.76 & 51.94 & 92.56 / 92.09 \\
\bottomrule
\end{tabular}}
\end{table}

\begin{table}[!htbp]
\centering
\RADcompacttablestyle
\caption{Anomaly-ShapeNet fixed-auxiliary any-shot results (\%, 40-class macro average, seed~1; P denotes points).}
\label{tab:anyshot-pc}
\begin{tabular}{ccccc}
\toprule
Target references & O-AUROC & O-AP & P-AUROC & P-AP \\
\midrule
0 & 66.16 & 71.76 & 83.64 & 20.51 \\
1 & 87.15 & 88.02 & 96.85 & 51.74 \\
2 & 90.90 & 91.71 & 97.71 & 59.85 \\
\bottomrule
\end{tabular}
\end{table}

\subsection{Fixed-Auxiliary 2D Method Comparison}
\label{sec:fixed-auxiliary-2d-comparison}
RAD-V2 and Dinomaly~\cite{guo2025dinomaly} use the same nested target references, full auxiliary memories, and individual test queries at each budget, and both are evaluated on the central $448^2$ crop resampled to the $256^2$ grid. RAD-V2 fuses layers 7, 10, and 12 and searches all patch positions in up to $K=150$ references on MVTec-AD and $K=900$ on VisA. Dinomaly trains for 10,000 steps with batch size 16 for each category and budget. PatchCore keeps its native WRN50 configuration with a $224^2$ crop and a 10\% coreset. The first target reference improves RAD-V2's P-AP in all 27 categories. The mean gains on MVTec-AD and VisA are similar for RAD-V2 (32.01\% and 22.16\%) and Dinomaly (31.95\% and 22.60\%). On MVTec-AD, RAD-V2 with two target references already exceeds Dinomaly with sixteen (64.81\% against 64.18\% P-AP; Table~\ref{tab:native-fewshot}). On VisA, RAD-V2 leads in P-AP in seven of the twelve categories at sixteen references, and Dinomaly leads in zero-target I-AUROC by 3.22\%. Table~\ref{tab:fixedaux-layer-ablation} isolates the shallowest feature layer under all-position matching. Adding layer~4 changes P-AP by less than 1\% in all four settings and slightly lowers I-AUROC in each of them.

\begin{table}[!htbp]
\centering
\RADcompacttablestyle
\caption{I-AUROC / P-AP (\%) with fixed auxiliary references (unweighted category means; dashes: not evaluated). The RAD-V2--Dinomaly comparison uses the common $256^2$ grid; PatchCore retains its native $224^2$ crop.}
\label{tab:native-fewshot}
\setlength{\tabcolsep}{3pt}
\begin{tabular*}{\textwidth}{@{\extracolsep{\fill}}ccccccc@{}}
\toprule
\multirow{2}{*}{Target refs.} & \multicolumn{3}{c}{MVTec-AD $\uparrow$} & \multicolumn{3}{c}{VisA $\uparrow$} \\
\cmidrule(lr){2-4}\cmidrule(l){5-7}
 & Dinomaly & PatchCore & RAD-V2 & Dinomaly & PatchCore & RAD-V2 \\
\midrule
0 & 65.14/15.69 & 59.52/13.56 & 71.97/30.56 & 63.34/10.43 & 57.40/9.62 & 60.12/18.79 \\
1 & 88.14/47.64 & 82.27/38.33 & 92.93/62.57 & 82.36/33.03 & --- & 88.65/40.95 \\
2 & 91.26/53.45 & --- & 94.33/64.81 & 85.01/37.45 & --- & 90.70/42.76 \\
4 & 92.88/56.35 & --- & 95.44/67.96 & 88.75/42.25 & --- & 93.44/50.33 \\
8 & 94.41/59.45 & --- & 96.42/69.30 & 91.43/45.77 & --- & 94.84/51.33 \\
16 & 97.29/64.18 & --- & 98.68/73.09 & 94.19/48.27 & --- & 95.17/51.94 \\
\bottomrule
\end{tabular*}
\end{table}

\begin{table}[!htbp]
  \centering
\RADcompacttablestyle
  \caption{Layer selection under fixed auxiliary memory and all-position patch matching (category means, \%).}
  \label{tab:fixedaux-layer-ablation}
  \setlength{\tabcolsep}{5pt}
  \begin{tabular}{lccccc}
    \toprule
    & & \multicolumn{2}{c}{I-AUROC} & \multicolumn{2}{c}{P-AP} \\
    \cmidrule(lr){3-4}\cmidrule(lr){5-6}
    Dataset & Target refs. & 7/10/12 & 4/7/10/12 & 7/10/12 & 4/7/10/12 \\
    \midrule
    MVTec-AD & 1 & \textbf{92.93} & 92.72 & \textbf{62.57} & 61.91 \\
     & 4 & \textbf{95.44} & 95.43 & 67.96 & \textbf{68.12} \\
    VisA & 1 & \textbf{88.65} & 88.34 & \textbf{40.95} & 40.21 \\
     & 4 & \textbf{93.44} & 92.89 & \textbf{50.33} & 49.80 \\
    \bottomrule
  \end{tabular}
\end{table}

\FloatBarrier
\begingroup

\endgroup